\documentclass[lettersize,journal]{IEEEtran}
\usepackage{amsmath,amsfonts}
\usepackage{algorithmic}
\usepackage{array}
\usepackage[caption=false,font=normalsize,labelfont=sf,textfont=sf]{subfig}
\usepackage{textcomp}
\usepackage{stfloats}
\usepackage{url}
\usepackage{verbatim}
\usepackage{graphicx}
\usepackage{adjustbox}
\usepackage{xcolor}
\newcommand{\blue}[1]{\textcolor{black}{#1}}

\def\BibTeX{{\rm B\kern-.05em{\sc i\kern-.025em b}\kern-.08em
    T\kern-.1667em\lower.7ex\hbox{E}\kern-.125emX}}
\usepackage{balance}
\usepackage{spconf,epsfig}
\usepackage{xcolor}
\usepackage{soul}
\usepackage{hyperref}
\usepackage{multirow}
\usepackage{amssymb}

\usepackage{booktabs}
\usepackage{makecell}
\usepackage{tabularx}
\usepackage{makecell}
\usepackage[table]{xcolor}
\definecolor{BestBlue}{RGB}{221,235,247}
\definecolor{SecondGreen}{RGB}{226,239,218}

\newcolumntype{Y}{>{\raggedright\arraybackslash}X}

\usepackage[switch,columnwise]{lineno}
\begin{document}
\title{Multimodal Foundation Models for Natural Hazard Monitoring and Forecasting: Methods, Benchmarks, and Perspectives}
\author{Qingsong Xu, Yao Li, Jonathan L. Bamber, Xiao Xiang Zhu~\IEEEmembership{Fellow,~IEEE}

\thanks{
This work has been accepted for publication in IEEE Geoscience and Remote Sensing Magazine.
\par
Qingsong Xu, Yao Li, Jonathan L. Bamber, and Xiao Xiang Zhu are with the Data Science in Earth Observation, Technical University of Munich, 80333 Munich, Germany. (email: qingsong.xu@tum.de; xiaoxiang.zhu@tum.de).
\par
Qingsong Xu and Xiao Xiang Zhu are also with the Munich Center for Machine Learning, 80333 Munich, Germany.
\par
Yao Li is also with the China University of Mining and Technology, Xuzhou 221116, China. (email: liyao0719@cumt.edu.cn)
\par
Jonathan L. Bamber is also with the School of Geographical Sciences, University of Bristol, Bristol BS8 1SS, U.K. (email: J.Bamber@bristol.ac.uk)
}}



\maketitle

\begin{abstract}
As climate change intensifies and human exposure expands, effective monitoring and forecasting of natural hazards are increasingly important for disaster risk reduction. Earth observation (EO), in situ sensing, meteorological and hydrological data, and physics-based simulations provide rapidly growing sources of information for data-driven hazard intelligence. Yet monitoring and forecasting have largely developed as separate research streams: monitoring focuses on extracting observed hazard states from EO data, whereas forecasting seeks to predict their subsequent spatiotemporal evolution. This fragmentation limits systematic comparison across hazards and modelling paradigms and constrains the development of transferable multimodal foundation models.

Here, we introduce HazardX, a unified framework for multimodal foundation models in natural hazard monitoring and forecasting. \blue{This study focuses on floods, landslides, and wildfires as representative natural hazards.} Specifically, HazardX-Monitoring systematically reviews representative monitoring datasets and methods and organizes heterogeneous spatial, spectral, temporal, and cross-sensor EO information within a common multimodal representation paradigm. HazardX-Forecasting reviews natural hazard forecasting datasets and modelling approaches and establishes a multimodal spatiotemporal formulation that integrates evolving hazard states and dynamic forcings with static environmental attributes. Building on these formulations, \blue{HazardX-Bench independently evaluates monitoring and forecasting capabilities across the three selected hazard types, benchmarking 20 methods on six monitoring datasets and 11 methods on four forecasting datasets.} The results show that no single architecture or model scale is consistently optimal; performance instead depends on hazard characteristics, sensing configuration, temporal context, pretraining domain, and downstream adaptation. These findings motivate HazardX-Agent as \blue{a perspective on} modular hazard intelligence, in which multimodal foundation models \blue{could serve as reusable components for integrated monitoring, forecasting, and decision support}. \textcolor{red}{The HazardX community and associated resources are publicly available at~\url{https://github.com/HydroPML/HazardX}.}
\end{abstract}


\begin{figure*}[t]
    \centering
    \includegraphics[width=0.98\textwidth]{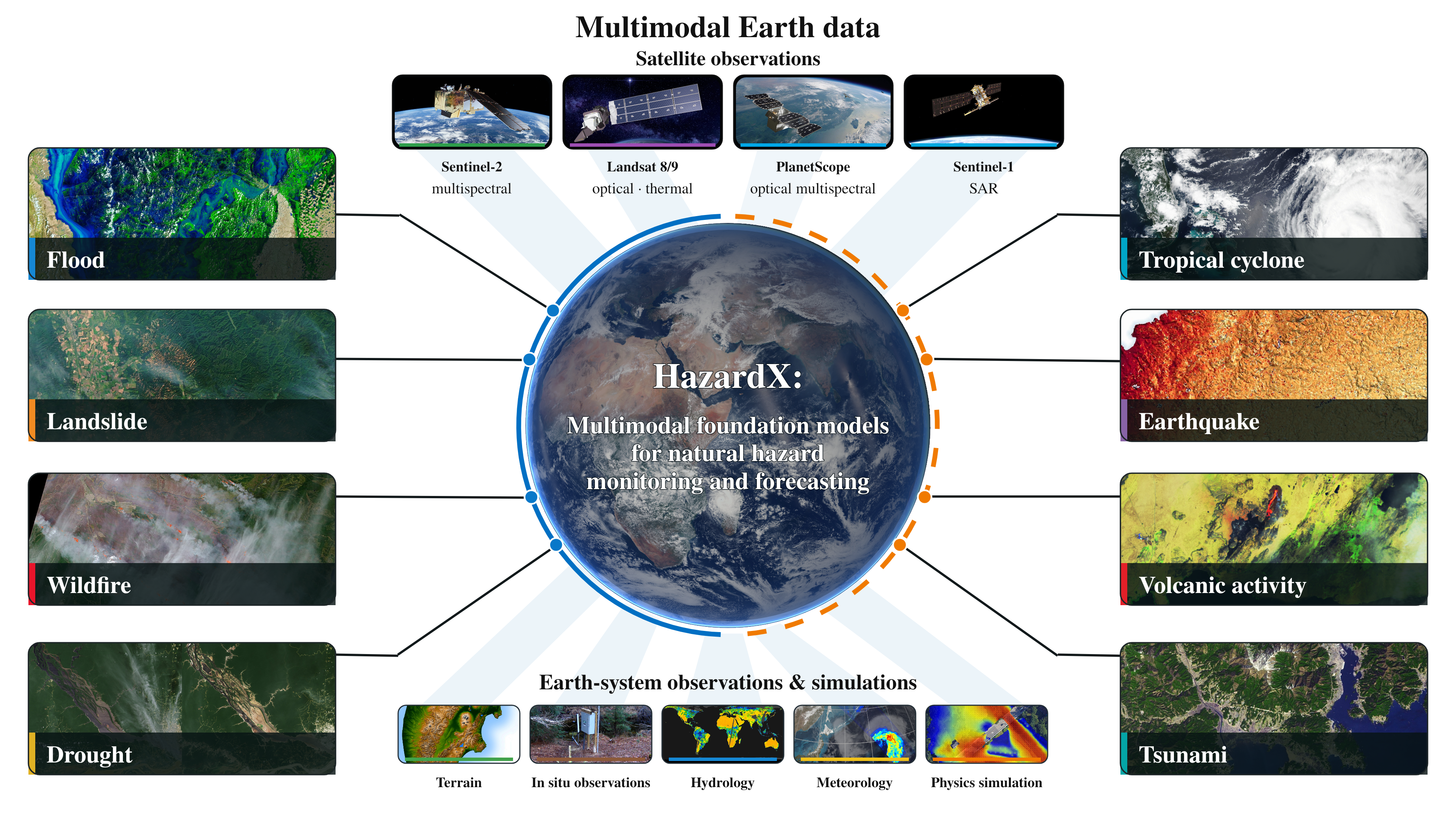}
    \caption{Overview of HazardX. Multimodal Earth data, including satellite observations, terrain information, in situ measurements, hydrological and meteorological data, and physics-based simulations, can be integrated to support the monitoring and forecasting of diverse natural hazards, such as floods, landslides, wildfires, droughts, tropical cyclones, earthquakes, volcanic activity, and tsunamis. \blue{This work focuses on floods, landslides, and wildfires, while the other hazards illustrate potential future extensions.}}
    \label{fig:multimodal_foundation_models}
\end{figure*}
\section{Introduction}

The importance of disaster monitoring and forecasting is widely recognized by the United
Nations (UN) and the World Meteorological Organization, as exemplified by the
Early-Warnings-for-All initiative launched in 2022, which aligns with Target G of the
UN Sendai Framework 2015-2030~\cite{reichstein2025early}. Accurate spatiotemporal detection and prediction
of natural hazards enable the timely dissemination of essential information to government agencies, emergency responders, and vulnerable communities, thereby enhancing
preparedness and substantially mitigating disaster-related risks~\cite{carsell2004quantifying}.

Monitoring and forecasting therefore form a continuous information chain for disaster risk reduction. Monitoring characterizes observed hazard states through event detection, extent mapping, change analysis, and damage assessment, whereas forecasting anticipates their unobserved future evolution, including onset, intensity, spatial extent, and propagation~\cite{merz2021causes,tellman2021satellite,casagli2023landslide,camps2025artificial}. Despite their close operational relationship, the two fields have largely evolved along separate methodological trajectories.
In monitoring, the increasing availability of optical, multispectral, synthetic aperture radar (SAR), thermal, elevation, and multitemporal observations has shifted disaster mapping from manual interpretation and handcrafted indices towards learning-based segmentation, change detection, and damage assessment~\cite{zhao2024urban,chen2026earth}. Convolutional networks such as U-Net~\cite{ronneberger2015u} and DeepLab~\cite{chen2018encoder}, Transformers such as SegFormer~\cite{xie2021segformer}, and general-purpose vision models including Segment Anything Model (SAM)~\cite{kirillov2023segment} and DINOv2~\cite{oquab2024dinov2} have been widely adapted to map floods, landslides, burned areas, and damaged infrastructure. More recently, Earth observation (EO) foundation models, including Prithvi-EO-2.0~\cite{szwarcman2026prithvi}, DOFA~\cite{xiong2024dofa}, SkySense~\cite{guo2024skysense}, AnySat~\cite{astruc2025anysat}, and TerraMind~\cite{jakubik2025terramind}, have extended this progression towards transferable spatial, spectral, temporal, and cross-modal representations across heterogeneous sensors and observation conditions~\cite{zhu2026foundations}.
In parallel, machine learning-based forecasting has progressed from task-specific convolutional and recurrent predictors towards neural operators~\cite{azizzadenesheli2024neural}, spatiotemporal Transformers such as EarthFormer~\cite{gao2022earthformer}, and foundation models pretrained on diverse physical trajectories, including DPOT~\cite{hao2024dpot} and Poseidon~\cite{herde2024poseidon}. At broader Earth-system scales, Pangu-Weather~\cite{bi2023accurate}, GraphCast~\cite{lam2023learning}, and Aurora~\cite{bodnar2025foundation} have demonstrated the potential of large-scale learned models for rapid and skilful prediction of evolving atmospheric and environmental states. Hazard-specific resources, including FloodCastBench~\cite{xu2025floodcastbench}, LandslideCast~\cite{chen2024fno_landslide}, and WildfireSpreadTS~\cite{Gerard2023WildfireSpreadTS}, are now extending these developments to flood, landslide, and wildfire processes. Collectively, these advances mark a broader shift from task-specific models towards transferable representations of heterogeneous observations and evolving physical processes.

Despite recent advances, the field still lacks a systematic review linking natural hazard monitoring to forecasting. Existing monitoring benchmarks~\cite{chen2026earth,wang2026obshazard} primarily evaluate semantic segmentation, change detection, and event mapping from EO data, with limited consideration of the physical dynamics governing hazard evolution. By contrast, process-based forecasting benchmarks~\cite{xu2025physics,zhao2025exebench} typically assess predictive accuracy for dynamical variables, such as flood depth, discharge, or fire spread, but seldom integrate EO and multimodal information within a common framework. More fundamentally, the field lacks a unified multimodal formulation that connects the observed hazard state with the dynamic forcings and static environmental attributes required to predict its subsequent evolution. To our knowledge, \blue{no existing review systematically examines natural hazard monitoring and forecasting as complementary components within a multimodal foundation model framework across multiple hazards.} This separation is increasingly inadequate for operational disaster risk reduction, where monitoring and forecasting are consecutive and mutually informative components of the same decision-making chain.
Natural hazard intelligence further spans interconnected tasks, from event detection and footprint delineation to damage assessment, forecasting, and decision support. Maintaining separate models and data pipelines for these tasks is operationally burdensome and hinders transfer across sensors, regions, hazards, and forecast horizons. Foundation models offer a potential alternative by learning transferable representations from large-scale heterogeneous data, but current approaches remain fragmented. EO foundation models are evaluated predominantly on observation-driven interpretation and mapping tasks, whereas dynamics-based foundation models are typically assessed on numerical simulations or broader Earth-system forecasting. Their relative suitability for natural hazard forecasting therefore remains poorly understood. Furthermore, process-based forecasting models often rely on handcrafted inputs or hazard-specific state variables and rarely exploit multimodal pretrained representations or observation-derived hazard states for forecast initialization.
This gap motivates the central thesis of this work: \emph{the next generation of natural hazard foundation models should \blue{advance multimodal monitoring and forecasting as complementary capabilities within frameworks that connect EO-based representation learning, process-based modelling, systematic benchmarking, and decision support}}.

Here, we introduce \textbf{HazardX}, an open community framework for multimodal foundation models in natural hazard monitoring and forecasting (Fig.~\ref{fig:multimodal_foundation_models}). Beyond existing surveys, HazardX integrates unified formulations of monitoring (\textbf{HazardX-Monitoring}) and forecasting (\textbf{HazardX-Forecasting}) with a common experimental benchmark (\textbf{HazardX-Bench}) and a perspective on agentic hazard intelligence (\textbf{HazardX-Agent}). HazardX-Bench establishes a multi-hazard, multi-task, multi-scale, and multimodal evaluation framework across landslides, floods, and wildfires, benchmarking 20 methods on six monitoring datasets and 11 methods on four forecasting datasets \blue{through separate evaluation tracks}. 
Insights from this benchmark motivate HazardX-Agent, which \blue{could use} multimodal foundation models as reusable capabilities for integrated monitoring, forecasting, verification, uncertainty assessment, and decision support. 

This work makes the following contributions:
\begin{itemize}
    \item We define natural hazard intelligence around two complementary pillars: natural hazard monitoring, which characterizes observed hazard states, and natural hazard forecasting, which predicts their subsequent evolution.

    \item We develop \textbf{HazardX-Monitoring}, which systematically organizes representative methods for natural hazard monitoring, together with datasets spanning landslides, floods, and wildfires, within a unified multimodal EO paradigm integrating spatial, spectral, temporal, and cross-sensor information.

    \item We formulate \textbf{HazardX-Forecasting}, which systematically reviews representative methods for natural hazard forecasting, organizes datasets spanning landslides, floods, and wildfires, and establishes a unified multimodal formulation that integrates evolving hazard states and dynamic forcings with static environmental attributes.

    \item We introduce \textbf{HazardX-Bench}, \blue{a benchmark comprising two complementary tracks that independently evaluate natural hazard monitoring and forecasting across diverse hazards, tasks, spatial scales, temporal regimes, and input modalities.}
    \item We \blue{outline \textbf{HazardX-Agent} as a perspective on modular natural hazard intelligence, highlighting the potential of multimodal foundation models and scientific tools to serve as reusable capabilities, while identifying physical consistency, uncertainty awareness, and trustworthiness as open challenges for future development and evaluation}.
\end{itemize}



\section{Scope of Natural Hazard Monitoring and Forecasting}

This work focuses on natural hazards, defined as physical processes or phenomena predominantly associated with natural systems that can cause human, environmental or economic harm. They encompass geological, hydrological and hydrometeorological processes, including earthquakes, tsunamis, floods, landslides, wildfires, droughts, severe storms, and volcanic activity~\cite {kumar2021overview,undrrisc2025hazard}. When these processes interact with exposed and vulnerable communities, they may develop into disasters. Effective disaster-risk reduction therefore depends on both monitoring the current state of a hazard and forecasting its subsequent evolution.

We distinguish monitoring from forecasting according to the temporal position of the target relative to the available observations. \textit{Natural hazard monitoring} characterizes a hazard state at or before the observation time, including event detection, extent mapping, change detection and physical damage mapping. \textit{Natural hazard forecasting} predicts states that have not yet been observed, including the future onset, intensity, spatial extent and propagation of a hazardous process. Forecasting therefore requires recent hazard states together with the dynamic forcings, static environmental attributes, and initial and boundary conditions that govern their evolution. Monitoring and forecasting are consecutive and mutually informative components of multi-hazard early-warning systems~\cite{camps2025artificial,yanites2025cascading}: monitoring provides observations for state estimation and forecast initialization, while forecasting extends these observations into future hazard trajectories.

Although the framework is applicable to a broad range of natural hazards, this work focuses on floods, landslides and wildfires. These hazards represent complementary Earth-surface processes, spanning hydrodynamic inundation, gravity-driven mass movement and fire propagation, and are supported by comparatively well-developed data and modelling resources for both EO-based monitoring and process forecasting. These hazards are selected primarily because of the availability of relevant data and modelling resources and the feasibility of consistent methodological comparison.

\blue{Our literature survey  primarily covers peer-reviewed journal articles and major conference proceedings on natural hazard monitoring and forecasting published between 2005 and 2026, supplemented by earlier foundational studies and selected recent preprints. The resulting literature spans remote sensing, computer vision, machine learning, hydrology and natural-hazard research. We combined search terms for hazard-specific tasks (e.g., ``flood mapping'', ``flood forecasting'', ``landslide mapping'', ``landslide runout'', ``wildfire mapping'', and ``wildfire spread'') with terms related to observations and methods (e.g., ``Earth observation'', ``change detection'', ``foundation model'', and ``neural operator'').  Studies concerning methods, datasets, or benchmarks relevant to natural hazard monitoring and forecasting were considered for inclusion, with particular attention to machine learning and foundation model approaches.}
Anthropogenic hazards, including armed conflicts, large-scale explosions and industrial accidents, fall outside this scope. We also exclude tasks that do not directly characterize the physical state or evolution of a hazard. These include standalone susceptibility modelling, exposure and vulnerability assessment, long-term risk estimation, and downstream analyses of economic loss, population displacement or infrastructure accessibility.




\section{Natural Hazard Monitoring}
\label{sec:monitoring}


Natural hazard monitoring uses EO data to quantify the spatial impacts of hazardous events and generate spatially explicit products for rapid response and post-disaster assessment \cite{11643276,xu2023disasternets}. Advances in EO systems have expanded observations beyond conventional optical imagery to multispectral data, SAR \cite{10642802}, thermal infrared data \cite{10244099}, digital elevation models (DEMs) \cite{10271390}, \blue{light detection and ranging (LiDAR)} \cite{10282963}, and airborne and unmanned aerial vehicle (UAV) imagery \cite{10980532}. These modalities capture disaster impacts through complementary physical properties, including spectral reflectance, microwave scattering, thermal emission, and three-dimensional geometry, enabling robust monitoring under complex environmental conditions.

Computationally, EO-based disaster monitoring can be broadly divided into disaster extent mapping and infrastructure damage mapping \cite{chen2026earth}. Disaster extent mapping delineates continuous hazard footprints, such as flood inundation \cite{10283297}, wildfire burn scars \cite{11084700}, and landslide deposits \cite{11076263}, and is typically formulated as pixel-wise semantic segmentation. Infrastructure damage mapping targets discrete assets, such as buildings, roads, and bridges, and generally involves object detection \cite{10641228}, localization \cite{10640928}, and multi-level damage classification \cite{11140704}. Despite differences in physical mechanisms and remote-sensing signatures, both tasks share a common computational objective: transforming heterogeneous EO observations into spatially explicit representations of disaster states.
\begin{equation}
\mathcal{M} =
\mathcal{F}_{\theta}\left(
\blue{\mathbf{X}_{1:T_1}^{(1)},\ldots,
\mathbf{X}_{1:T_K}^{(K)}},\mathbf{A}
\right),
\label{eq:monitoring}
\end{equation}
where \blue{$\mathbf{X}_{1:T_k}^{(k)}$ denotes a sequence of $T_k$ observations from the $k$-th EO modality, and $K$ denotes the total number of input modalities}. $\mathbf{A}$ represents ancillary priors such as DEM, slope, land-cover, or hydrological information, $\mathcal{F}_{\theta}$ denotes the disaster monitoring model, and $\mathcal{M}$ is the resulting disaster extent or damage-state map. This formulation jointly captures two fundamental dimensions of EO-based disaster monitoring: multimodal information fusion and multitemporal change modelling.

EO-based disaster monitoring covers a wide range of natural hazards, including floods \cite{10824773}, wildfires \cite{10963518}, landslides \cite{11242481}, earthquakes \cite{11570431}, tsunamis \cite{10947407}, severe storms \cite{10899543}, volcanic eruptions \cite{10957023}, and avalanches \cite{11646101}. Existing public datasets and methodological studies primarily focus on floods, wildfires, and landslides, the latter representing surface-material displacement and terrain change. Accordingly, this study focuses on landslides, wildfires, and floods, and reviews their EO-based monitoring tasks, data characteristics, and methodological developments.

\subsection{Semantic Segmentation and Change Detection Models}


Semantic segmentation and change monitoring should be viewed as complementary rather than competing paradigms. Semantic segmentation characterizes disaster states at a given time and is effective when post-event signatures are clearly distinguishable from the background. In contrast, change monitoring models temporal transitions and is preferable when disaster impacts must be interpreted relative to pre-event conditions. Large-scale floods, burned areas, and distinct landslide deposits can often be delineated from a single post-event observation or early-fused multitemporal data. Infrastructure damage and other subtle changes, however, often require comparison with pre-event conditions to derive discriminative representations. Accordingly, spatial semantic and temporal change modelling should be selected or integrated based on hazard characteristics, temporal data availability, and monitoring objectives.

\subsubsection{Semantic Segmentation Models}
Semantic segmentation is a fundamental task in EO-based disaster monitoring that identifies affected regions and delineates their boundaries at the pixel level \cite{11421400}. It provides fine-grained spatial information for mapping floods, landslide deposits, burn scars, and infrastructure damage. Early methods primarily relied on convolutional neural networks (CNNs) for local feature extraction \cite{11564437}. U-Net \cite{ronneberger2015u} and its variants \cite{9686686} remain strong baselines because their encoder–decoder structures and skip connections effectively integrate high-level semantics with fine spatial details. \blue{The fully convolutional network (FCN)}~\cite{long2015fully}, DeepLab \cite{chen2018encoder}, PSPNet \cite{zhao2017pyramid}, and HRNet \cite{10704727} further enhance multiscale feature representation through fully convolutional prediction, atrous convolution, pyramid pooling, and high-resolution representations, respectively. More recently, Transformer-based architectures, such as Swin Transformer \cite{liu2021swin}, SegFormer \cite{xie2021segformer}, and Mask2Former \cite{cheng2022mask2former}, have been adopted for disaster segmentation to capture long-range dependencies and improve the representation of large affected regions and complex boundaries. Advances in large-scale self-supervised learning and vision foundation models have further broadened the methodological landscape of disaster segmentation. DINO \cite{caron2021emerging} learns transferable semantic representations through self-distillation on unlabeled data, providing pretrained features for downstream disaster segmentation. The SAM \cite{kirillov2023segment} provides strong zero-shot generalization through large-scale training and promptable segmentation, offering new opportunities for few-shot annotation, interactive disaster-region extraction, and cross-scene segmentation. Visual state-space models, such as Vision Mamba~\cite{zhu2024visionmamba}, employ selective state-space mechanisms for long-sequence modelling, offering an efficient alternative for capturing global dependencies in high-resolution remote sensing imagery.

The suitability of segmentation architectures depends largely on the spatial characteristics of disaster targets. For spatially continuous hazards, such as floods, burn scars, and large landslide deposits, segmentation models typically generate binary or multiclass masks to delineate their extent. For discrete infrastructure, particularly buildings, segmentation can be combined with multitask decoding, instance segmentation, or object-level classification for joint localization and damage assessment. Multiscale feature aggregation, skip connections, attention mechanisms, and boundary-aware modules are commonly used to improve the delineation of small regions and complex boundaries. Dice loss \cite{milletari2016vnet}, focal loss \cite{lin2017focal}, and Lovász-based losses \cite{berman2018lovasz} are also widely used to mitigate class imbalance between affected and background pixels. Consequently, disaster segmentation now encompasses CNNs, Transformers, state-space models, and multitask learning frameworks.

\subsubsection{Change Detection Models}
Unlike semantic segmentation, which characterizes disaster states at a given time, change monitoring focuses on event-induced temporal changes. It identifies significant surface changes from multitemporal EO data, typically by comparing pre- and post-event observations \cite{singh1989digital,xu2023ucdformer}. For many hazards, changes relative to pre-event conditions are more discriminative than the absolute appearance of the post-event scene \cite{hussain2013change}. For example, floods alter surface-water extent and SAR backscatter or coherence \cite{zhang2021flood}; landslides modify vegetation cover, surface texture, and topography \cite{mondini2011landslides,scaioni2014landslide}; and wildfires cause pronounced changes in near- and shortwave-infrared reflectance \cite{miller2007burn}. Incorporating a pre-event reference can therefore reduce ambiguities that cannot be resolved reliably from post-event imagery alone \cite{singh1989digital,hussain2013change}.

Traditional change monitoring relies primarily on predefined physical or spectral differences. In optical imagery, changes in spectral indices such as the normalized difference vegetation index (NDVI) \cite{tucker1979vegetation}, normalized difference water index (NDWI) \cite{mcfeeters1996ndwi}, normalized burn ratio (NBR), and differenced NBR (dNBR) \cite{key2006landscape,miller2007burn} are widely used to characterize surface changes. For SAR data, intensity differences or ratios, coherence variations, and polarimetric changes provide complementary evidence of flooding, surface disturbance, and structural damage \cite{rignot1993sar,plank2014rapid,park2013polarimetric}. Although physically interpretable, these approaches are sensitive to threshold selection, registration errors, and acquisition variability \cite{rignot1993sar,cheng2024change}. Deep learning has shifted change detection from handcrafted differencing to end-to-end temporal representation learning \cite{daudt2018fully,khelifi2020deep}.

Siamese networks are among the most widely used architectures for bi-temporal change monitoring \cite{daudt2018fully}. They use shared or partially shared encoders to extract pre- and post-event features, which are compared through differencing, concatenation, correlation, or attention. Representative models include deeply supervised image fusion network (DSIFN), which combines two-stream encoding with deeply supervised feature fusion \cite{zhang2020dsifn}; BIT-CD, which models spatiotemporal context through compact semantic tokens and Transformer interactions \cite{chen2022bit}; ChangeOS, which integrates deep learning with object-based semantic change analysis for building damage assessment \cite{zheng2021changeos}; and ChangeMamba, which employs spatiotemporal state-space modelling for binary and semantic change detection and building damage assessment \cite{chen2024changemamba}.

For longer temporal sequences, \blue{recurrent neural networks (RNNs)} and \blue{long short-term memory (LSTM) networks} can accumulate information across successive observations \cite{mou2019recurrent}. \blue{Convolutional LSTM models (ConvLSTMs)} incorporate spatial convolution into recurrent transitions to model spatiotemporal dependencies \cite{shi2015convlstm}. Temporal self-attention and Transformers provide an alternative for capturing long-range dependencies in EO time series \cite{russwurm2020selfattention,garnot2020temporal}. Mamba-based architectures offer efficient state-space modelling of long-range dependencies \cite{chen2024changemamba}, whereas graph neural networks propagate information among spatially or semantically related regions to improve relational consistency in change detection \cite{wu2021multiscale,long2024hginet}.

Despite these advances, single-modality observations may not fully capture complex disaster processes. Disaster impacts arise from diverse physical processes whose observable signatures are distributed across sensors and auxiliary data sources. Multimodal EO fusion can therefore improve the accuracy, robustness, and operational reliability of disaster monitoring. Optical and multispectral imagery provide rich spectral and textural information but are affected by clouds, smoke, and illumination variability. SAR provides all-weather, day-and-night observations and captures information related to surface roughness, moisture, and structural geometry. DEMs and LiDAR provide topographic and three-dimensional structural information useful for landslide, flood, and infrastructure damage assessment. Auxiliary data, including meteorological variables, land-cover maps, nighttime lights, and geographic priors, can further characterize environmental context and hazard dynamics.

\begin{table*}[!t]
\centering
\caption{Comparison of task-specific baselines, general-purpose vision models,
and EO \blue{foundation models (FMs)} considered for multimodal disaster mapping.}
\label{tab:model_comparison}
\scriptsize
\setlength{\tabcolsep}{3.0pt}
\renewcommand{\arraystretch}{1.15}

\resizebox{\textwidth}{!}{
\begin{tabular}{
    l
    l
    p{3.2cm}
    p{3.4cm}
    p{3.2cm}
    p{3.8cm}
    p{4.6cm}
}
\toprule
\textbf{Category} &
\textbf{Model} &
\textbf{Variant / Backbone} &
\textbf{Pretraining Strategy} &
\textbf{Input Modalities} &
\textbf{Pretraining Data / Domain} &
\textbf{Relevance to Disaster Mapping} \\
\midrule


\multirow{2}{*}{\makecell[l]{Task-specific\\baseline}}
& U-Net~\cite{ronneberger2015u}
& CNN encoder--decoder (U-Net)
& Supervised learning from scratch
& Task-defined raster bands
& No external pretraining by default
& Strong spatial localization and a simple, reproducible baseline
for pixel-wise delineation of floods, landslides, burned areas,
and other disaster-affected regions
\\

& SegFormer~\cite{xie2021segformer}
& \makecell[l]{MiT-B0/B1/B2/\\B3/B4/B5}
& ImageNet supervised pretraining followed by task-specific fine-tuning
& RGB or adapted multispectral inputs
& ImageNet-1K
& Hierarchical Transformer features capture long-range spatial
dependencies and provide multiple scales for evaluating
accuracy--efficiency trade-offs in disaster segmentation
\\

\midrule


\multirow{2}{*}{\makecell[l]{General-purpose\\vision FM}}
& SAM2$^{b}$
& \makecell[l]{Hiera-T / Hiera-S /\\Hiera-B+ / Hiera-L}
& Promptable image/video segmentation pretraining with
memory-based temporal modelling
& RGB
& SA-V and associated SAM2 training data
& Provides a strong promptable segmentation prior for interactive
annotation, zero-shot-assisted mapping, and fine-tuned delineation
of disaster-affected regions
\\

& DINOv3$^{b}$
& \makecell[l]{ViT-B/16,\\ViT-L/16}
& Self-supervised visual representation learning
& RGB; satellite-specific weights available for selected variants
& \makecell[l]{LVD-1689M;\\SAT-493M$^{a}$}
& Provides transferable visual features for downstream disaster
segmentation, classification, and representation-based mapping
\\

\midrule


\multirow{4}{*}{\makecell[l]{Spatial--spectral /\\scale-aware\\EO FM}}
& RingMo~\cite{sun2023ringmo}
& ViT / Swin Transformer
& Large-scale masked image modelling for remote-sensing
representation learning
& Optical remote-sensing imagery
& Large-scale remote-sensing image corpus
& EO-native spatial representations provide transferable features
for segmentation, recognition, and disaster-related mapping tasks
\\

& Scale-MAE~\cite{reed2023scalemae}
& ViT-Large/16
& Masked autoencoding with physical ground-scale-aware
positional encoding
& Optical EO imagery at varying spatial resolutions
& Multi-resolution remote-sensing imagery
& Explicit scale awareness improves transfer across sensors and
ground sampling distances encountered in heterogeneous disaster observations
\\

& SpectralGPT~\cite{hong2024spectralgpt}
& ViT-Base/8
& 3D masked modelling and multi-target spectral reconstruction
& Sentinel-2 multispectral imagery
& fMoW-S2 and BigEarthNet-S2
& Spatial--spectral representation is advantageous for multispectral
flood, wildfire, vegetation-disturbance, and landslide mapping
\\

& Clay~\cite{clay2024foundation}
& \makecell[l]{v1.5\\(ViT-based ClayMAE)}
& Masked autoencoding with dynamic band embedding and
DINOv2 representation distillation
& \makecell[l]{S1, S2, Landsat, NAIP,\\LINZ, MODIS + metadata}
& Approximately 70M globally distributed EO chips
& Flexible spectral configurations together with geographic,
temporal, and spatial metadata support multisensor disaster mapping
\\

\midrule


\multirow{2}{*}{\makecell[l]{Temporal /\\spatiotemporal\\EO FM}}
& SatMAE~\cite{cong2022satmae}
& ViT-Large/16
& Masked autoencoding with temporal embeddings and
spectral positional encoding
& Temporal RGB and multispectral imagery
& fMoW / fMoW-Sentinel-style satellite imagery
& Explicit spectral--temporal modelling provides transferable
representations for disaster segmentation, pre/post-event comparison,
and change analysis
\\

& Prithvi-EO-2.0~\cite{szwarcman2026prithvi}
& \makecell[l]{300M variant\\(ViT, 24L, $d=1024$)}
& Masked autoencoding with spatiotemporal and optional
location/time embeddings
& 6-band HLS optical time series
& NASA HLS V2; approximately 4.2M samples
& EO-specific spatiotemporal representation supports segmentation,
classification, change detection, and temporally contextualized
disaster monitoring
\\

\midrule


\multirow{9}{*}{\makecell[l]{Multi-sensor /\\multimodal\\EO FM}}
& USat~\cite{irvin2023usat}
& ViT-based unified encoder
& Sensor-aware representation learning with modified patch projection
and positional encoding
& Multispectral imagery from heterogeneous sensors
& Multi-sensor EO imagery with varying spectral and spatial configurations
& A unified encoder reduces dependence on sensor-specific backbones
when disaster observations originate from different multispectral sensors
\\

& CROMA~\cite{fuller2023croma}
& \makecell[l]{CROMA-Base / Large\\(ViT, patch 8)}
& Cross-modal contrastive learning combined with masked reconstruction
& Sentinel-1 SAR and Sentinel-2 optical imagery
& Paired radar--optical EO imagery
& Joint optical--SAR representations are particularly useful when
cloud, smoke, or illumination limits optical-only disaster monitoring
\\

& DOFA+~\cite{xiong2024dofa}
& ViT-Base (e150)
& Wavelength-conditioned masked modelling with hierarchical
feature distillation
& \makecell[l]{SAR, multispectral, RGB,\\hyperspectral imagery}
& Sentinel-1/2, NAIP, Gaofen, and EnMAP
& Dynamic channel and wavelength adaptation enables transfer across
heterogeneous disaster-observation sensors
\\

& SkySense~\cite{guo2024skysense}
& \makecell[l]{Swin Transformer (HR) +\\ViT (MS/SAR)}
& Multimodal spatiotemporal pretraining with multi-granularity
contrastive learning and geographic-context modelling
& Optical and SAR time series
& Large-scale multimodal remote-sensing imagery
& Joint optical--SAR and temporal representations support
multimodal disaster mapping under varying sensing conditions
\\

& SkySense V2~\cite{zhang2025skysensev2}
& \makecell[l]{Unified hierarchical\\Transformer + MoE}
& Unified multimodal pretraining with modality prompts,
adaptive patch merging, and mixture-of-experts mechanisms
& Heterogeneous remote-sensing modalities
& Large-scale multimodal EO data
& Flexible multimodal processing improves transfer across
heterogeneous sensors and disaster scenarios
\\

& AnySat~\cite{astruc2025anysat}
& \makecell[l]{Base\\(scale-adaptive Transformer)}
& Self-supervised JEPA with modality-specific projectors and
resolution-adaptive Transformer fusion
& \makecell[l]{Optical, SAR, aerial,\\multiresolution EO imagery}
& GeoPlex multi-dataset pretraining with 11 sensor configurations
& Supports heterogeneous modalities, spatial resolutions, and
geographic scales for segmentation and change detection
\\

& Galileo~\cite{tseng2025galileo}
& \makecell[l]{ViT-Nano\\(4L, $d=128$, 8 heads)}
& Self-supervised masked representation learning of global and local
spatiotemporal features
& \makecell[l]{S1/S2 time series, terrain,\\land-cover and auxiliary EO data}
& Global multimodal EO observations including S1/S2, SRTM,
Dynamic World, and WorldCereal
& Compact multimodal representation captures phenomena across
different spatial and temporal scales and is suitable for
resource-efficient disaster monitoring
\\

& TerraMind~\cite{jakubik2025terramind}
& \makecell[l]{TerraMind 1.0 Base\\(dual-scale Transformer)}
& Masked token reconstruction and any-to-any multimodal
generative pretraining
& \makecell[l]{S1, S2, DEM, RGB,\\coordinates, LULC/NDVI}
& TerraMesh; approximately 9M aligned multimodal samples
and 500B tokens
& Flexible cross-modal fusion and missing-modality inference are
well suited to real disaster scenarios with incomplete sensor coverage
\\

& RingMoE~\cite{bi2026ringmoe}
& \makecell[l]{SwinV2-Giant +\\hierarchical MoE}
& Hierarchical mixture-of-modality-experts pretraining
& Multiple heterogeneous EO modalities
& Large-scale multimodal EO observations
& Modality-specialized, collaborative, and shared experts preserve
sensor-specific physics while learning common disaster representations
\\

\midrule


\multirow{2}{*}{\makecell[l]{Earth embedding\\foundation model}}
& AlphaEarth Foundations~\cite{brown2025alphaearth}
& Embedding-field model
& Foundation representation learning and annual embedding generation
& \makecell[l]{Multi-source optical, radar,\\3D and geospatial variables}
& Petabyte-scale multi-source Earth observations
& Provides globally consistent 64-D annual embeddings at 10-m
resolution for long-term environmental context, pre-event baselines,
and downstream change analysis
\\

& TESSERA~\cite{feng2026tessera}
& \makecell[l]{Dual Transformer encoders\\(S1/S2) + MLP fusion}
& Multimodal Earth representation learning and annual embedding generation
& Sentinel-2 multispectral time series and Sentinel-1 SAR backscatter
& Global multimodal Earth observations
& Provides annual pixel-level EO embeddings that can serve as
pre-event context or auxiliary priors, although annual temporal
resolution limits rapid event-specific monitoring
\\

\bottomrule
\end{tabular}
}

\vspace{1mm}
\parbox{\textwidth}{
\scriptsize
\textit{Note:}
$^{a}$ For DINOv3, the pretraining domain depends on the selected checkpoint.
Among the backbone variants listed here, LVD-1689M provides generic
vision-pretrained ViT-B/16 and ViT-L/16 checkpoints, whereas the
satellite-domain SAT-493M checkpoint applies to ViT-L/16.
$^{b}$ SAM2 and DINOv3 denote the specific model versions or checkpoints
used in the experiments. \blue{S1 and S2 denote Sentinel-1 and Sentinel-2, respectively, while HR and MS refer to high-resolution and multispectral imagery. ViT, JEPA, and MLP stand for Vision Transformer, joint-embedding predictive architecture, and multilayer perceptron, respectively. LULC denotes land use and land cover. HLS refers to Harmonized Landsat and Sentinel-2, NAIP to the National Agriculture Imagery Program, and LINZ to Land Information New Zealand. MODIS and SRTM denote the Moderate Resolution Imaging Spectroradiometer and Shuttle Radar Topography Mission, respectively.}
}

\end{table*}

\subsection{Foundation Models for Hazard Monitoring}



As EO data grow in scale and heterogeneity, developing separate networks for individual hazards and fixed sensor configurations becomes increasingly impractical. EO foundation models offer a scalable alternative by learning unified representations from large-scale, geographically diverse, multitemporal, and multisensor observations. Rather than being trained independently for each downstream task, EO foundation models are pretrained on large EO corpora to learn transferable spatial, spectral, temporal, and cross-modal representations~\cite{hong2026foundation}. These representations can then be adapted to diverse disaster-monitoring tasks with less reliance on dense task-specific annotations.

Accordingly, the models considered in this study are grouped into three categories: task-specific baselines, general-purpose vision foundation models, and EO foundation models. Task-specific baselines provide reference models optimized for specific segmentation or change-detection tasks, whereas the two foundation-model categories emphasize transferable representations learned through large-scale pretraining. Table~\ref{tab:model_comparison} summarizes representative models in these categories and compares their pretraining strategies, supported modalities, adaptation mechanisms, and suitability for multimodal disaster mapping.

Among pretrained models, the key distinction is between general-purpose vision foundation models and native EO foundation models. General-purpose vision foundation models offer complementary capabilities: SAM \cite{kirillov2023segment} supports promptable, category-agnostic segmentation, whereas DINOv2 \cite{oquab2024dinov2} provides transferable visual representations. These models can be adapted to disaster-mapping tasks through prompting, adapters, low-rank adaptation, or lightweight fine-tuning \cite{jia2022vpt,chen2022adaptformer,hu2022lora}. However, because these models are pretrained primarily on natural RGB imagery, transferring them to multispectral, SAR, LiDAR, or multitemporal EO data introduces substantial domain and modality gaps \cite{astruc2025anysat}.

In contrast, native EO foundation models are pretrained on large-scale remote-sensing datasets \cite{cong2022satmae,jakubik2023prithvi,fuller2023croma} and are designed to capture EO-specific properties, including spectral diversity \cite{cong2022satmae}, scale variation \cite{reed2023scalemae}, temporal dynamics \cite{cong2022satmae,szwarcman2026prithvi}, sensor heterogeneity \cite{fuller2023croma,astruc2025anysat}, and geographic context \cite{szwarcman2026prithvi}. This closer alignment with EO data makes them better suited to learning representations that transfer across regions, sensors, modalities, and disaster types \cite{jakubik2023prithvi,astruc2025anysat}.

\subsubsection{Spatial--Spectral and Scale-Aware Foundation Models} 
Native EO foundation models are broadly organized into four categories according to their pretraining data and primary representation objectives \cite{xiao2024foundation}. The first category comprises spatial--spectral and scale-aware models that learn transferable representations from the spatial, spectral, and scale characteristics of remote sensing imagery. Representative models include RingMo \cite{sun2023ringmo}, Scale-MAE \cite{reed2023scalemae}, SpectralGPT \cite{hong2024spectralgpt}, and Clay \cite{clay2024foundation}. Scale-MAE incorporates ground scale into positional encoding to learn representations that remain consistent across ground sampling distances and spatial resolutions \cite{reed2023scalemae}. SpectralGPT models spectral dependencies through three-dimensional spatial--spectral tokenization and reconstruction, improving representation learning for multispectral and hyperspectral imagery \cite{hong2024spectralgpt}. Clay extends masked autoencoding by incorporating geographic location, acquisition time, ground sampling distance, and variable spectral configurations, enabling a single model to process EO observations with different resolutions, image sizes, and band combinations \cite{clay2024foundation}. Collectively, these models address limitations of natural-image foundation models in representing EO-specific spectral structure and scale variation and provide transferable features for semantic segmentation, object recognition, and change detection \cite{sun2023ringmo,reed2023scalemae,hong2024spectralgpt}.

\subsubsection{Temporal and Spatiotemporal Foundation Models} 
The second category comprises temporal and spatiotemporal EO foundation models that exploit repeated observations to model land-surface dynamics \cite{cong2022satmae,szwarcman2026prithvi}. SatMAE extends masked autoencoding to multispectral and multitemporal satellite imagery using temporal embeddings, independently masked temporal observations, and spectral positional encoding \cite{cong2022satmae}. Prithvi-EO-2.0 advances this paradigm through large-scale pretraining on Harmonized Landsat--Sentinel-2 time series and incorporates temporal and geographic embeddings to improve transferability across regions and acquisition periods \cite{szwarcman2026prithvi}. These models are particularly relevant to disaster monitoring because flood expansion, wildfire propagation, vegetation disturbance, and post-disaster recovery are inherently temporal processes \cite{zhang2021flood,miller2007burn}. By jointly representing pre-event baselines, event-time changes, and post-event conditions, spatiotemporal EO foundation models provide temporally contextualized representations for change detection and continuous disaster monitoring \cite{hussain2013change,plank2014rapid}.

\subsubsection{Multi-Sensor and Multimodal Foundation Models} The third category comprises multi-sensor and multimodal EO foundation models, which accommodate variable sensor and band configurations while learning shared representations across heterogeneous EO modalities. USat adapts patch projection and positional encoding so that a single encoder can process multispectral imagery from different sensors and spatial scales \cite{irvin2023usat}. CROMA combines radar--optical contrastive learning with masked reconstruction to preserve modality-specific information while establishing cross-modal correspondence \cite{fuller2023croma}. DOFA and DOFA+ introduce wavelength-aware dynamic parameter generation, allowing a unified Transformer to adapt to different sensors and spectral configurations \cite{xiong2024dofa}. SkySense jointly models optical and SAR time series through multimodal spatiotemporal encoding, multi-granularity contrastive learning, and geographic-context modelling \cite{guo2024skysense}, while SkySense V2 further incorporates modality prompts, adaptive patch merging, and mixture-of-experts mechanisms within a unified Transformer backbone \cite{zhang2025skysensev2}. AnySat combines a joint embedding predictive architecture with a resolution-adaptive encoder to process observations with different spatial resolutions, geographic scales, and sensor configurations \cite{astruc2025anysat}. Galileo similarly supports heterogeneous EO inputs across sensing modalities and spatial and temporal dimensions while learning representations ranging from local objects to large-scale land-surface patterns \cite{tseng2025galileo}. TerraMind extends multimodal EO foundation modelling toward multimodal generation and any-to-any learning through joint pretraining across geospatial modalities and token- and pixel-level representations \cite{jakubik2025terramind}. RingMoE uses a hierarchical mixture-of-modality-experts architecture to preserve sensor-specific characteristics while learning shared and cross-modal representations \cite{bi2026ringmoe}.

These multimodal capabilities are particularly important for disaster monitoring because sensor availability is rarely fixed across events. One disaster may provide pre-event optical imagery and post-event SAR, whereas another may provide Sentinel-1, Sentinel-2, DEM, and meteorological observations simultaneously \cite{astruc2025anysat}. Multimodal EO foundation models therefore offer a potential transition from networks designed for fixed modality combinations toward models that dynamically construct disaster representations from available observations.

\subsubsection{Earth Embedding Foundation Models} 
The fourth category comprises Earth embedding or embedding-field foundation models. Unlike conventional foundation models that primarily provide pretrained weights for downstream adaptation, these models generate spatially and temporally indexed high-dimensional Earth representations as analysis-ready geospatial features~\cite{klemmer2026earth}. AlphaEarth Foundations integrates spatial, temporal, and measurement contexts from heterogeneous observations to produce globally consistent annual embedding fields \cite{brown2025alphaearth}. TESSERA combines Sentinel-2 multispectral time series with Sentinel-1 SAR backscatter to generate global annual 10-m remote sensing embeddings at the pixel level \cite{feng2026tessera}. This ``embeddings-as-data'' paradigm can reduce the computational and engineering burden of repeatedly collecting, preprocessing, and modelling heterogeneous EO data \cite{brown2025alphaearth,feng2026tessera}. Such embeddings can serve as pre-event references or contextual priors for disaster monitoring. However, the annual temporal resolution of currently released global embedding products such as AlphaEarth Foundations and TESSERA is insufficient for hour-scale or event-specific monitoring of sudden disasters \cite{brown2025alphaearth,feng2026tessera,plank2014rapid,hussain2013change}. They are therefore better suited to long-term environmental context, pre-event baselines, and auxiliary priors than to replacing event-specific pre- and post-disaster observations.

Orthogonal to this model taxonomy, the pretraining strategies of native EO foundation models can be summarized into four technical directions: masked modelling, contrastive or predictive representation learning, cross-modal alignment, and generative multimodal learning \cite{xiao2024foundation}. Masked modelling reconstructs missing spatial regions, spectral bands, or temporal observations to learn the intrinsic spatial--spectral--temporal structure of EO data. SatMAE \cite{cong2022satmae}, Scale-MAE \cite{reed2023scalemae}, SpectralGPT \cite{hong2024spectralgpt}, and Prithvi \cite{jakubik2023prithvi} exemplify this paradigm. Contrastive and predictive learning emphasize representation consistency across temporal observations, spatial scales, and acquisition conditions. CROMA combines radar--optical contrastive learning with masked reconstruction \cite{fuller2023croma}, whereas AnySat employs a joint embedding predictive architecture to learn shared representations across heterogeneous EO observations \cite{astruc2025anysat}. Cross-modal pretraining maps optical, SAR, elevation, meteorological, and other geospatial information into shared representation spaces, enabling adaptation to heterogeneous sensor configurations and incomplete modality availability \cite{tseng2025galileo,guo2024skysense,zhang2025skysensev2}. Generative multimodal models such as TerraMind extend this paradigm toward cross-modal generation, allowing observed modalities to support the inference or synthesis of missing and complementary information \cite{jakubik2025terramind}.

For disaster monitoring, the primary value of EO foundation models lies not merely in model scale but in their ability to learn sensor-aware yet modality-flexible representations. An effective disaster-oriented EO foundation model should preserve the distinct physical information encoded by optical reflectance, SAR scattering, terrain, and meteorological variables while mapping these heterogeneous observations into a shared representation space that captures common disaster semantics \cite{fuller2023croma,tseng2025galileo,bi2026ringmoe}. When observations are missing because of cloud cover, smoke, revisit constraints, or data-access limitations, the model should remain capable of robust prediction using the available modalities and geographic context \cite{astruc2025anysat,jakubik2025terramind}.

\begin{figure*}
    \centering
    \includegraphics[width=\linewidth]{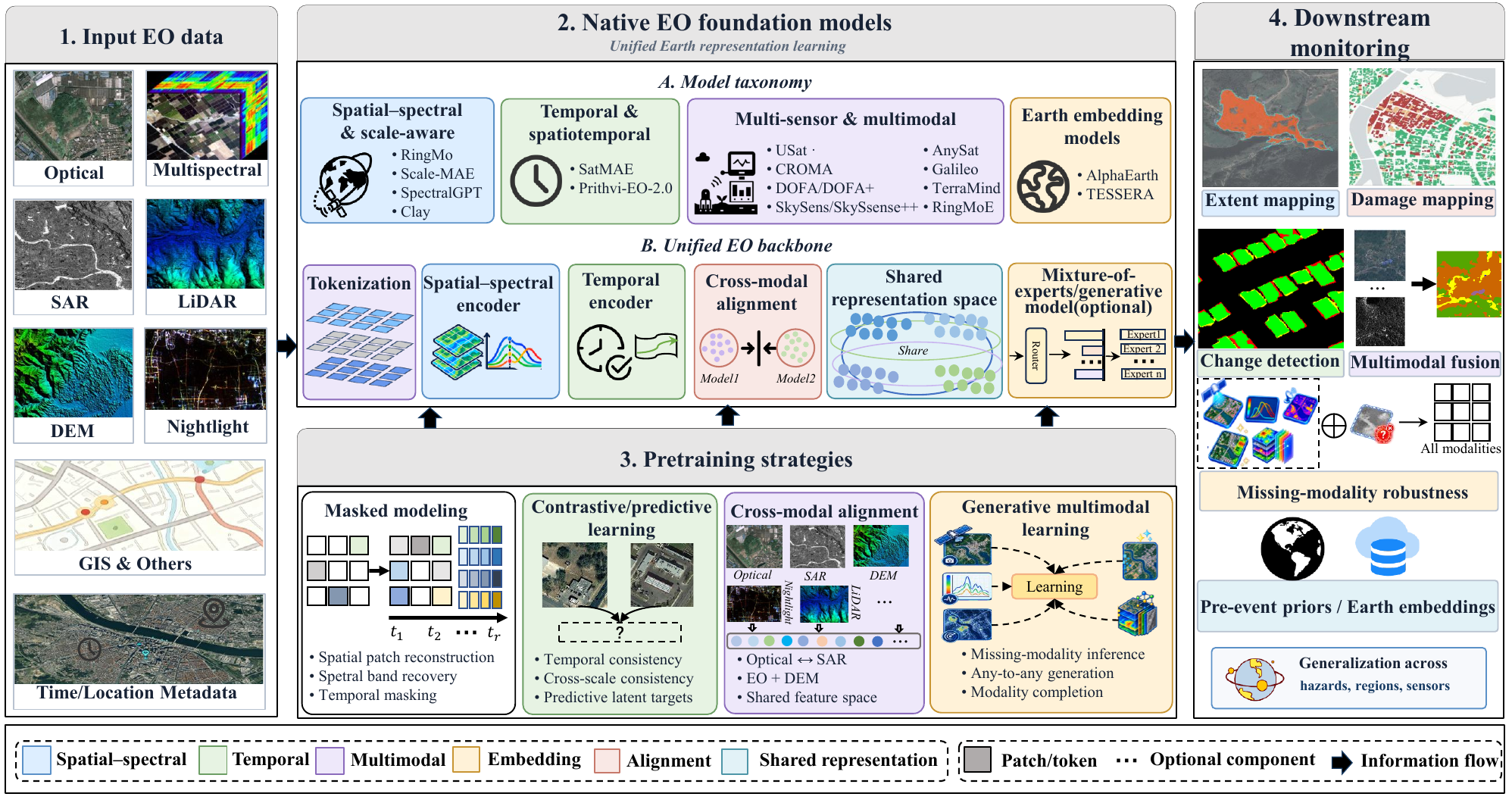}
    \caption{Unified paradigm for multimodal EO foundation model-based disaster monitoring. Heterogeneous EO observations are encoded through spatial--spectral, temporal, and cross-modal representation learning and pretrained using masked modelling, contrastive/predictive learning, cross-modal alignment, or generative multimodal objectives. The resulting shared Earth representations support downstream tasks including disaster-extent mapping, damage assessment, change detection, multimodal fusion, missing-modality-robust inference, and the integration of pre-event priors and Earth embeddings.}
    \label{fig:enter-label}
\end{figure*}

Overall, EO foundation models have evolved from models emphasizing spatial--spectral or temporal representation learning, such as SatMAE, SpectralGPT, and Prithvi \cite{cong2022satmae,hong2024spectralgpt,jakubik2023prithvi}, toward unified multi-sensor and multimodal systems, including CROMA, DOFA, SkySense, AnySat, Galileo, TerraMind, and RingMoE \cite{fuller2023croma,xiong2024dofa,guo2024skysense,astruc2025anysat,tseng2025galileo,jakubik2025terramind,bi2026ringmoe}, and more recently toward global Earth embeddings represented by AlphaEarth Foundations and TESSERA \cite{brown2025alphaearth,feng2026tessera}. This evolution reflects a broader transition from sensor-specific representation learning toward multimodal, multitemporal, and sensor-flexible Earth representations. For disaster monitoring, this transition provides a foundation for unified frameworks that generalize across hazard types, geographic regions, and incomplete observation conditions. Building on this evolution, Fig.~\ref{fig:enter-label} presents the overall framework for multimodal EO-based disaster monitoring, integrating heterogeneous Earth observations, foundation-model representations, and downstream disaster mapping within a unified pipeline.

\subsection{Multimodal Datasets for Natural Hazard Monitoring}

With the increasing availability of Sentinel and Landsat observations, \blue{MODIS and Visible Infrared Imaging Radiometer Suite (VIIRS) products, very-high-resolution (VHR) commercial imagery}, as well as UAV data \cite{Torres2012Sentinel1,Drusch2012Sentinel2,Roy2014Landsat8,Schroeder2014VIIRS,Giglio2016MODIS,Rahnemoonfar2023RescueNet}, disaster-mapping benchmarks are shifting from single-event, single-sensor, and single-date imagery toward multi-event, multi-source, multimodal, and temporally indexed datasets \cite{Gupta2019xBD,Hansch2022SpaceNet8,PortalesJulia2025FloodBenchmarks}. Multimodal observations combine complementary information from spectral reflectance, microwave scattering, thermal emission, and terrain structure, reducing ambiguities caused by clouds, smoke, complex surfaces, and incomplete single-sensor observations \cite{Schmitt2019SEN12MS,Rudner2019Multi3Net,PortalesJulia2025FloodBenchmarks}.

For this review, disaster-monitoring datasets are further organized as static or dynamic according to their temporal structure. Static datasets typically contain single post-event or near-event observations, often with ancillary information, and mainly support disaster extent mapping and semantic segmentation. Dynamic datasets include bi-temporal pre-/post-event pairs and multitemporal sequences, enabling change detection, event-evolution analysis, and short-term prediction. Temporally indexed multimodal data explicitly characterize transitions from normal to disturbed surface states and are particularly valuable for flood dynamics, wildfire progression, and geomorphic change.

\subsubsection{Flood Monitoring Datasets}
Flood monitoring aims to delineate transient inundation while distinguishing it from permanent or seasonal water and, in complex environments, from water-like responses in urban and vegetated areas. Optical and SAR observations provide complementary information: open water strongly absorbs near-infrared (NIR) and short-wave infrared (SWIR) radiation, supporting indices such as NDWI and modified NDWI \cite{mcfeeters1996ndwi,Xu2006}, whereas smooth water surfaces generally exhibit low SAR backscatter because of specular reflection \cite{SchumannMoller2015,Twele2016}. This SAR response is less reliable in urban and vegetated areas because of shadow, layover, double-bounce scattering, and vegetation structure \cite{Mason2014}. Combining optical and SAR data can therefore improve flood delineation, while DEM, hydrographic, land-cover, and long-term water-occurrence information can further constrain physically plausible inundation patterns \cite{Bonafilia2020,Bai2021}.

Flood benchmarks have evolved from relatively homogeneous sensor-specific datasets toward multi-event, cross-modal, multiresolution, and geographically diverse resources. SEN12-FLOOD provides co-registered Sentinel-1 and Sentinel-2 time series for flood detection \cite{Rambour2020}, while OMBRIA extends this design to multiple flood events \cite{Drakonakis2022}. GF-FloodNet broadens sensor diversity by combining GF-3 SAR and GF-2 optical imagery with pixel-level flood annotations \cite{Zhang2023GFFloodNet}, whereas CAU-Flood formulates flood extraction as cross-modal change detection using pre-event Sentinel-2 and post-event Sentinel-1 observations \cite{He2023}. FloodPlanet and STURM-Flood further emphasize high spatial resolution, geographic diversity, and cross-event generalization \cite{Zhang2025FloodPlanet,Notarangelo2025STURMFlood}.

Other flood benchmarks increasingly incorporate physically meaningful auxiliary information. MMFlood combines Sentinel-1 observations with DEM and hydrographic information \cite{Montello2022}; Kuro Siwo integrates multitemporal Sentinel-1 data with elevation and explicitly distinguishes floods from permanent water \cite{Bountos2024}; and DFC2024 combines SAR and optical observations with terrain, land-cover, and long-term surface-water information \cite{Persello2024}. DeepFlood further extends this trend to very-high-resolution aerial imagery and fine-grained semantic classes, including inundated vegetation, dry vegetation, and open water \cite{Fawakherji2025DeepFlood}. Collectively, these datasets increasingly frame flood mapping as multimodal inference constrained by spectral, microwave, topographic, hydrographic, and land-surface information.

\subsubsection{Landslide Monitoring Datasets}
Landslide monitoring aims to rapidly identify affected areas and delineate boundaries for post-event inventory construction and updating. Unlike floods or active fires, landslides lack a distinctive and temporally stable spectral signature because exposed soil, rock, and debris may resemble roads, bare surfaces, river sediments, or other disturbed land covers \cite{Zhong2020,Guzzetti2012}. Reliable mapping therefore requires joint consideration of spectral change, texture, morphology, and topographic context. Multispectral imagery captures land-cover and surface-composition changes, DEM-derived terrain attributes constrain geomorphic plausibility, and SAR provides complementary scattering and coherence information, particularly when pre- and post-event observations are available \cite{Plank2016,Orynbaikyzy2025LANDREF}. For longer-term monitoring, multitemporal \blue{interferometric synthetic aperture radar (InSAR)} can measure subtle slope deformation, whereas airborne or terrestrial LiDAR provides detailed three-dimensional morphology \cite{WasowskiBovenga2014,Jaboyedoff2012}.

Landslide benchmarks have expanded from medium-resolution optical--topographic datasets toward geographically diverse, very-high-resolution, multisensor, and bi-temporal resources. Landslide4Sense combines Sentinel-2 imagery with DEM and slope information \cite{Ghorbanzadeh2022Landslide4Sense}, while MRGSLD extends this spectral--terrain formulation across 21 regions to emphasize cross-region generalization \cite{Emani2025MRGSLD}. HR-GLDD provides high-resolution PlanetScope imagery from globally distributed rainfall- and earthquake-triggered events \cite{Meena2023HRGLDD}; GVLM provides bi-temporal very-high-resolution imagery for change detection and cross-domain evaluation \cite{Zhang2023GVLM}; and CAS Landslide increases sensor and spatial diversity using multi-platform satellite and UAV observations \cite{Xu2024CASLandslide}. LANDREF adds globally distributed pre- and post-event Sentinel-1 and Sentinel-2 observations, supporting systematic analysis of temporal change and radar--optical fusion \cite{Orynbaikyzy2025LANDREF}. Together, these benchmarks reflect a progression toward multi-region, multiresolution, multisensor, and temporally explicit landslide mapping.

\subsubsection{Wildfire Monitoring Datasets}
Wildfire monitoring differs from flood and landslide mapping because its observable signatures and data requirements vary strongly across event phases. During active burning, thermal emission provides the most direct signature, making high-revisit MODIS and VIIRS observations important for active-fire detection \cite{Schroeder2014VIIRS,Giglio2016MODIS}. Higher-resolution datasets complement these products: the Landsat-8 Active Fire dataset supports multispectral active-fire detection \cite{Pereira2021ActiveFire}, while FLAME provides UAV-based visible and thermal imagery for fine-scale detection and segmentation \cite{Shamsoshoara2021FLAME}. After burning, the task shifts toward burned-area and severity mapping. Changes in NIR and SWIR reflectance support indices such as NBR and dNBR \cite{key2006landscape}. Recent benchmarks increasingly formulate post-fire mapping as multispectral, multisensor, or bi-temporal change detection. SBAD combines Sentinel-1 and Sentinel-2 for burned-area delineation and severity estimation \cite{Colomba2022SBAD}; FLOGA provides pre- and post-fire Sentinel-2 and MODIS observations \cite{Sdraka2024FLOGA}; and S2-WCD provides bi-temporal Sentinel-2 pairs with pixel-level burned-area labels \cite{Valsamis2024S2WCD}.

Temporal wildfire monitoring and progression analysis represent a distinct dynamic setting in which evolving fire observations are jointly modeled with environmental controls. WildfireDB combines VIIRS-derived fire activity with weather, vegetation, fuel, and topographic variables, providing a large-scale multimodal basis for characterizing wildfire occurrence and its environmental context \cite{Singla2021WildfireDB}. At a coarser spatiotemporal scale, SeasFire integrates climate, vegetation, fire activity, oceanic variability, atmospheric conditions, and anthropogenic factors into an Earth-system data cube, supporting the characterization of wildfire dynamics from sub-seasonal to seasonal timescales \cite{Karasante2025SeasFire}. Collectively, these datasets illustrate a shift from static multisource observations toward temporally indexed multimodal representations, enabling wildfire monitoring to move beyond single-date mapping toward the characterization of evolving fire extent, environmental interactions, and progression dynamics.

Across flood, landslide, and wildfire monitoring, the optimal sensing configuration depends on the physical manifestation of each hazard. Floods are characterized primarily by water-related spectral absorption and microwave scattering; active fires by thermal emission; burned areas by reflectance and vegetation changes; and landslides by geomorphic, textural, structural, and topographic disturbance. No single EO modality is therefore optimal across all hazards, motivating hazard-specific selection and fusion of complementary observations.

Despite these differences, the three hazards can be represented within a common computational framework that transforms multimodal and multitemporal EO observations into spatially explicit disaster-state maps. Single post-event observations support mapping of anomalous surface states, whereas pre-/post-event pairs enable change detection of transitions such as dry-to-inundated, vegetated-to-burned, and stable-to-disturbed surfaces. A unified framework should therefore exploit spatial, spectral, temporal, and cross-modal information to support semantic segmentation, change detection, and transferable foundation-model-based analysis across hazard types.

\begin{figure*}
    \centering
    \includegraphics[width=\linewidth]{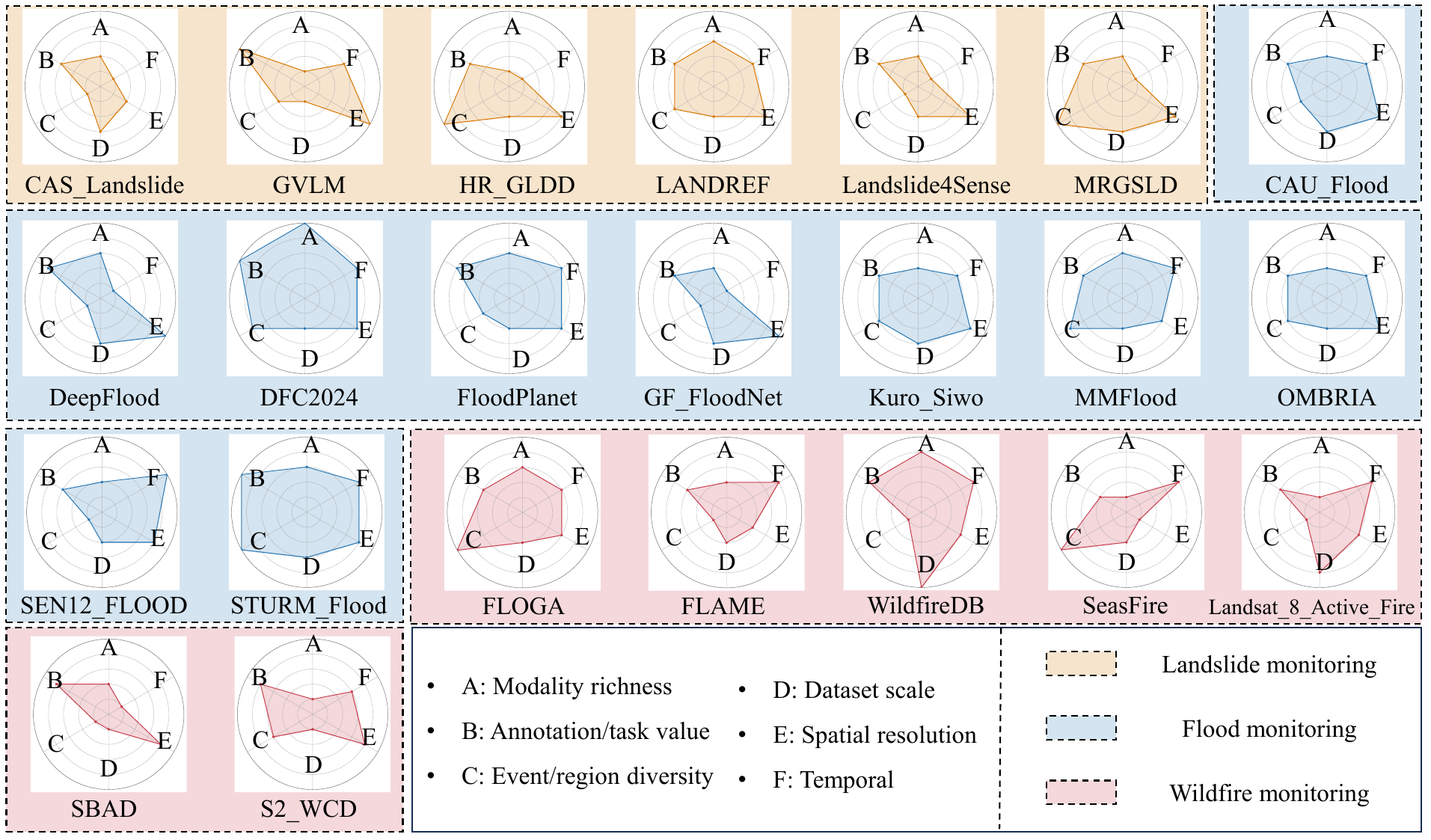}
    \caption{Radar-chart comparison of representative landslide, flood, and wildfire datasets across six dimensions: (A) modality richness, (B) annotation/task value, (C) event/region diversity, (D) dataset scale, (E) spatial resolution, and (F) temporal information. Background colors distinguish the three disaster categories, and larger radial values indicate stronger relative characteristics.}
    \label{fig:disaster_radar}
\end{figure*}

Table~\ref{tab:disaster_datasets} summarizes representative flood, landslide, and wildfire datasets in terms of sensing modalities, auxiliary information, temporal configurations, spatial resolution, and target tasks. Fig.~\ref{fig:disaster_radar} compares these datasets across six dimensions: modality richness, annotation/task value, event/region diversity, dataset scale, spatial resolution, and temporal information capability. The unified relative scoring scheme facilitates comparison of dataset content, annotation quality, coverage, and spatiotemporal characteristics, while background colors distinguish the three hazard categories. Overall, the datasets exhibit complementary strengths: some emphasize modality richness and spatial resolution, whereas others provide greater scale, event diversity, or temporal coverage. Dataset selection should therefore be tailored to the requirements of specific downstream tasks.

\begin{table*}[!t]
\centering
\caption{Representative multimodal and multitemporal datasets for
flood, landslide, and wildfire monitoring.}
\label{tab:disaster_datasets}

\scriptsize
\setlength{\tabcolsep}{2.1pt}
\renewcommand{\arraystretch}{1.08}

\begin{tabularx}{\textwidth}{
@{}
p{0.052\textwidth}
p{0.118\textwidth}
Y
p{0.090\textwidth}
p{0.068\textwidth}
p{0.155\textwidth}
Y
@{}
}
\toprule
\textbf{Hazard} &
\textbf{Dataset} &
\textbf{Inputs / data sources} &
\textbf{Temporal} &
\textbf{GSD} &
\textbf{Scale} &
\textbf{Main task / relevance} \\
\midrule


\multirow[t]{10}{*}{Flood}
& SEN12-FLOOD \cite{Rambour2020}
& Sentinel-1 SAR; Sentinel-2 MSI
& Time series
& 10--60 m
& 336 sequences
& Co-registered optical--SAR temporal flood detection \\

& OMBRIA \cite{Drakonakis2022}
& Sentinel-1 SAR; Sentinel-2 MSI
& Pre/post
& 10 m
& 23 events; 3,376 images
& Multimodal change-based flood mapping \\

& GF-FloodNet \cite{Zhang2023GFFloodNet}
& GF-3 SAR; GF-2 multispectral
& Static / multi-source
& up to 1.5 m
& 13,388 samples
& High-resolution multi-source flood extraction \\

& CAU-Flood \cite{He2023}
& Pre-event Sentinel-2; post-event Sentinel-1
& Cross-modal pre/post
& 10 m
& 18 events; 18,302 patches
& Cross-modal flood change detection \\

& FloodPlanet \cite{Zhang2025FloodPlanet}
& PlanetScope; Sentinel-1; Sentinel-2
& Near-event / cross-sensor
& 3--20 m
& 19 events; 366 labels
& VHR manual labels and cross-sensor evaluation \\

& STURM-Flood \cite{Notarangelo2025STURMFlood}
& Sentinel-1; Sentinel-2; CEMS water masks
& Event-based
& 10 m
& 60 events; 24,277 tiles
& Global cross-event and cross-sensor flood mapping \\

& MMFlood \cite{Montello2022}
& Sentinel-1 SAR; DEM; OSM hydrography
& Post/near-event
& 20 m
& 95 events; 1,748 acquisitions
& SAR flood delineation with terrain/hydrological priors \\

& Kuro Siwo \cite{Bountos2024}
& Sentinel-1 GRD/SLC; DEM
& 2 pre + 1 post
& 10 m
& 43 events; 67,490 labeled patches
& Multitemporal SAR mapping with permanent-water separation \\

& DFC2024 \cite{Persello2024}
& Sentinel-1; HLS optical; DEM; LULC; water occurrence
& Event-based
& 10--90 m
& T1: 20 sites/2,331; T2: 72 events/891
& Multi-source rapid flood mapping with physical priors \\

& DeepFlood \cite{Fawakherji2025DeepFlood}
& Manned/UAV RGB; Sentinel-1 SAR; DEM
& Post-event / cross-platform
& cm-scale--10 m
& 20,593 images
& Fine-grained mapping of open water and inundated vegetation \\

\midrule


\multirow[t]{6}{*}{Landslide}
& Landslide4Sense \cite{Ghorbanzadeh2022Landslide4Sense}
& Sentinel-2 MSI; ALOS PALSAR DEM and slope
& Post-event
& 10 m
& 4 regions; 4,844 patches
& Optical--topographic landslide segmentation \\

& CAS Landslide \cite{Xu2024CASLandslide}
& Multi-sensor satellite RGB; UAV RGB
& Post-event
& Variable
& 9 regions; 20,865 images
& Cross-platform and multi-resolution landslide mapping \\

& MRGSLD \cite{Emani2025MRGSLD}
& Sentinel-2 MSI; ALOS-derived terrain
& Post-event
& 10 m
& 21 regions; 5,995 tiles
& Cross-region landslide segmentation and generalization \\

& HR-GLDD \cite{Meena2023HRGLDD}
& PlanetScope RGB + NIR
& Post-event
& 3 m
& 10 regions; 1,756 patches
& High-resolution global/event-diverse landslide mapping \\

& GVLM \cite{Zhang2023GVLM}
& Bi-temporal VHR optical imagery
& Pre/post
& 0.59 m
& 17 pairs; 163.77 km$^2$
& VHR change detection and cross-domain evaluation \\

& LANDREF \cite{Orynbaikyzy2025LANDREF}
& Sentinel-1 SAR; Sentinel-2 MSI; slope/elevation
& Pre/post; multi-SAR
& 10 m
& 28 landslides; 563 unique patches
& Optical--SAR temporal feature fusion for landslide mapping \\

\midrule


\multirow[t]{7}{*}{Wildfire}
& Landsat-8 Active Fire \cite{Pereira2021ActiveFire}
& Landsat-8 reflective and thermal bands
& During-event
& 30--100 m
& 146,214 automatic + 9,044 manual patches
& Pixel-level active-fire detection and spatial localization \\

& FLAME \cite{Shamsoshoara2021FLAME}
& UAV RGB; \blue{thermal infrared imagery}
& During-event
& --
& 1 burn; 2,003 segmentation masks
& Fine-scale active-fire detection and semantic segmentation \\

& SBAD \cite{Colomba2022SBAD}
& Sentinel-1 SAR; Sentinel-2 MSI
& Post-event
& $\sim$10 m
& 73 acquisitions
& Burned-area delineation and burn-severity mapping \\

& FLOGA \cite{Sdraka2024FLOGA}
& Sentinel-2 MSI; MODIS; expert burn masks
& Pre/post
& 20 m
& 326 events
& Multisensor bi-temporal burned-area mapping and change analysis \\

& S2-WCD \cite{Valsamis2024S2WCD}
& Sentinel-2 multispectral imagery
& Pre/post
& 10--20 m
& 26 events; 41 pairs
& Pixel-level wildfire change detection and burned-area mapping \\

& WildfireDB \cite{Singla2021WildfireDB}
& VIIRS fire; weather; vegetation; topography
& Daily
& 30/375 m
& $>$17 million records
& Multimodal characterization of wildfire activity and environmental conditions \\

& SeasFire \cite{Karasante2025SeasFire}
& 59 climate, vegetation, fire, atmospheric and human variables
& 8-day data cube
& $0.25^{\circ}$
& Global; 2001--2021
& Global multimodal monitoring of wildfire activity and its environmental context \\

\bottomrule

\end{tabularx}
\par\vspace{1mm}
\noindent\parbox{\linewidth}{%
    \scriptsize
    \raggedright
    \textit{Note:}\enspace
    \blue{ALOS and PALSAR denote the Advanced Land Observing Satellite and Phased Array type L-band Synthetic Aperture Radar, respectively. CEMS refers to the Copernicus Emergency Management Service. GRD and SLC denote ground range detected and single-look complex products, respectively. GSD, MSI, and OSM stand for ground sampling distance, Multispectral Instrument, and OpenStreetMap, respectively.}
}
\end{table*}

Collectively, existing benchmarks show a broader convergence toward multimodal and temporally structured disaster mapping. Flood datasets increasingly combine optical--SAR complementarity with topographic and hydrological constraints; landslide datasets integrate spectral, microwave, geomorphic, and terrain information; and wildfire datasets combine optical, thermal, meteorological, vegetation, and terrain observations across time. This evolution marks a transition from static, single-sensor imagery toward multi-event, multiresolution, multimodal, and temporally indexed data cubes. These data structures provide a stronger basis for disaster-mapping models that generalize across sensing conditions, geographic regions, hazards, and environmental contexts.

\section{Natural Hazard Forecasting}
\label{sec:forecasting}

Natural hazard forecasting refers to the prediction of the future evolution of hazardous processes, including their onset, intensity, spatial extent, propagation and duration, from observations of the current and preceding system states together with relevant environmental forcing and physical constraints. In contrast to hazard monitoring, forecasting seeks to anticipate how a hazardous process will evolve over subsequent time steps and where its impacts are likely to emerge. Such predictive capability is central to early warning and risk-informed decision-making, as the timing, location and magnitude of future hazards determine the lead time available for evacuation, emergency response and infrastructure protection. Many natural hazards are governed by strongly coupled spatiotemporal dynamics and well-established physical principles. Flood evolution, for example, is commonly represented by two-dimensional hydrodynamic models that solve the shallow water equations (SWEs). Landslide initiation and runout depend on slope geometry, material properties, pore-water conditions and external triggering, and are frequently described using depth-integrated continuum formulations~\cite{chen2024fno_landslide}. Wildfire spread is similarly controlled by the interaction between the evolving fire front and atmospheric forcing, fuel availability and moisture, terrain, and local suppression activities, giving rise to highly nonlinear propagation patterns over space and time. Across these hazard types, reliable forecasting therefore requires not only an accurate representation of the current system state, but also a description of the external forcings, environmental properties and boundary conditions that govern its subsequent evolution. A general $H$-step forecast can be written as
\begin{equation}
\widehat{\mathbf{X}}_{t+1:t+H} =
\mathcal{F}_{\theta}\!\left(
\mathbf{X}_{t-L+1:t},\,
\blue{\mathbf{U}},\,
\mathbf{S},\,
\mathbf{B}
\right),
\label{eq:spatiotemporal_forecast}
\end{equation}
\blue{where $\mathbf{X}_{t-L+1:t}$ denotes the evolving  hazard-state fields over $L$ time steps, including the current state and, where available, preceding states that provide temporal context. The input $\mathbf{U}$ represents time-varying external forcings acting within the domain,  $\mathbf{S}$ contains static or slowly varying environmental attributes, and $\mathbf{B}$ specifies any additional initial conditions or spatial boundary conditions, such as a prescribed inflow discharge or water level at an open boundary. The forecasting operator $\mathcal{F}_{\theta}$ maps these conditioning variables to the future hazard trajectory $\widehat{\mathbf{X}}$.} 

\blue{For instance,  for flood forecasting, the objective is to predict the spatiotemporal evolution of inundation under rainfall forcing and terrain constraints. In the tasks considered here, $\mathbf{X}$ contains the current water-depth field or a sequence of recent water-depth fields, and $\widehat{\mathbf{X}}$ contains the predicted water-depth fields. Rainfall provides the distributed forcing $\mathbf{U}$, and terrain elevation is the static attribute $\mathbf{S}$.
Post-failure landslide forecasting aims to predict the gravity-driven propagation of displaced material. In this setting, $\mathbf{X}$ is the initial flow-depth field, and $\widehat{\mathbf{X}}$ contains the predicted flow-depth and velocity fields. The static attributes $\mathbf{S}$ include terrain elevation and the basal friction angle, while $\mathbf{U}$ is omitted in this setting.
Wildfire forecasting aims to predict the spread of active fires under evolving meteorological and environmental conditions. Here, $\mathbf{X}$ comprises recent active-fire masks, and $\widehat{\mathbf{X}}$ represents the predicted active-fire extent. The time-varying inputs $\mathbf{U}$ include meteorological variables and  weather forecasts, and the static attributes $\mathbf{S}$ include topography and land cover.}

The predictive state and conditioning variables are hazard-specific, reflecting the distinct dynamics and observational constraints of each process, but they can be broadly organized into two complementary modalities: dynamic variables, which characterize the evolving hazard state and time-varying external forcings, and static variables, which encode the persistent spatial and physical context governing that evolution. This distinction provides a common multimodal formulation for natural hazard forecasting across different hazard types.

This multimodal formulation can also describe other evolving hazards, including tropical cyclones~\cite{alet2026operational}, tsunamis~\cite{makinoshima2021early}, volcanic/lava flows~\cite{roman2025resolution}, and debris flows~\cite{liu2025debris}. However, public spatiotemporal datasets and learning-based forecasting studies remain concentrated on floods, landslides, and wildfires. We therefore focus on these three representative hazards and summarize their task formulations, datasets and forecasting methods.

\begin{figure*}[t]
    \centering
    \includegraphics[width=\textwidth]
    {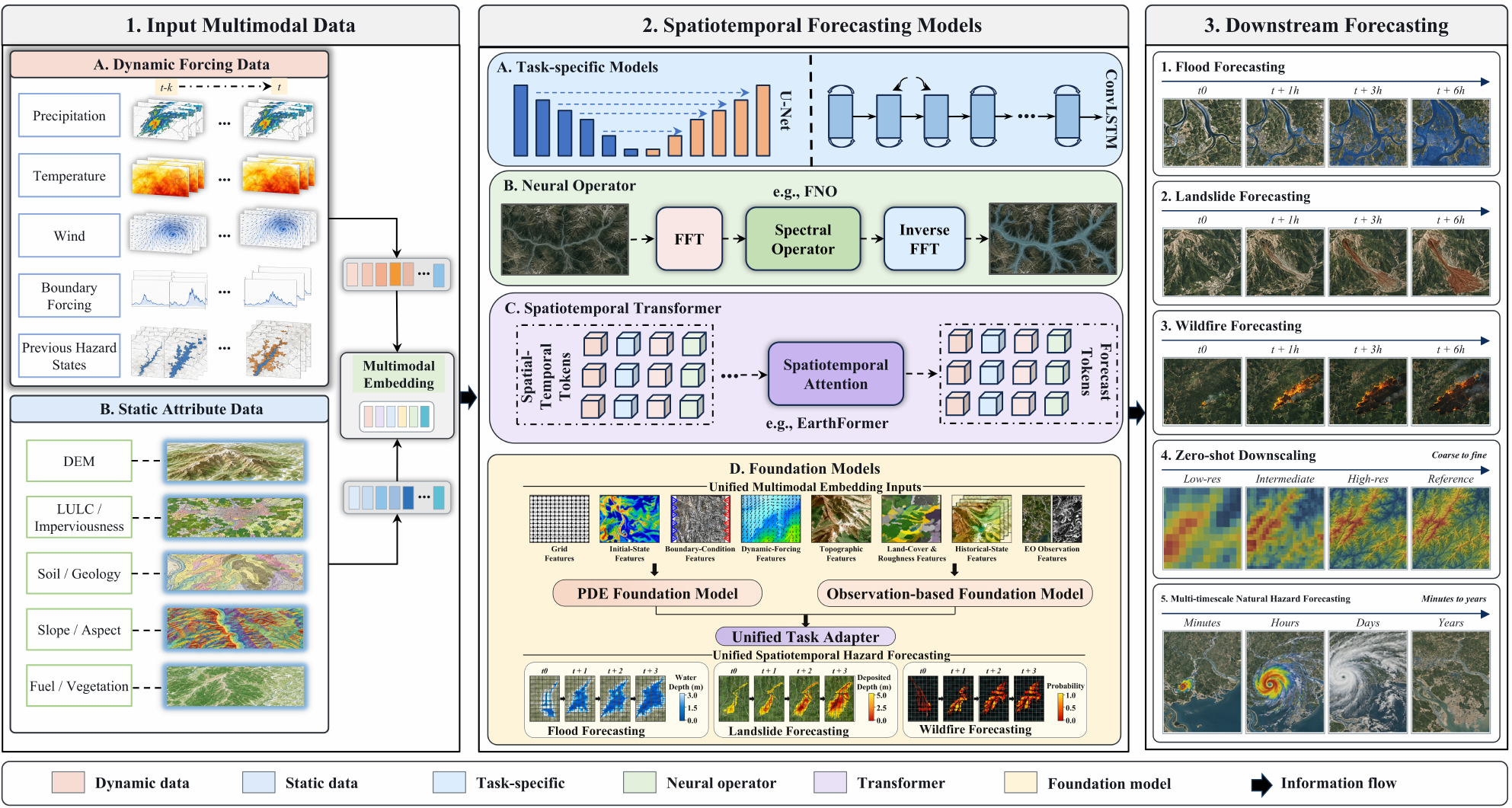}
    \caption{
    A general paradigm for spatiotemporal natural hazard forecasting.
    Dynamic forcing data and static attribute data are integrated into a
    unified multimodal embedding. Representative task-specific models,
    neural operators, spatiotemporal Transformers, partial differential equation (PDE) foundation models,
    and observation-based foundation models are employed for unified
    spatiotemporal rollout. The framework supports flood, landslide, and
    wildfire forecasting, as well as zero-shot downscaling and
    multi-timescale natural hazard forecasting.
    }
    \label{fig:forecasting}
\end{figure*}

\subsection{Machine Learning Models for Process-based Forecasting}
Physics-based numerical modelling has long formed the basis of natural-hazard simulation and forecasting. These approaches typically solve process-based equations using numerical discretization schemes, including finite-difference, finite-volume and finite-element methods~\cite{ferziger2002computational,de2013applicability,zienkiewicz2013finite}. Their explicit representation of physical processes provides strong interpretability and robust predictive skill. However, resolving rapidly evolving and multiscale hazard dynamics often requires fine spatial and temporal discretization, repeated numerical integration and careful specification of initial and boundary conditions, material properties and external forcings. The associated computational burden can become substantial for high-resolution simulations, ensemble prediction and rapid forecast updating, while uncertainties in forcing, parameters and process representation can further propagate into predictions of extreme events. These constraints are particularly consequential for operational early warning, where forecasts must often be produced repeatedly and at substantially shorter timescales than the physical processes being simulated~\cite{xu2024floodcast}.

The increasing availability of numerical simulations, Earth observations and large-scale benchmark datasets, together with advances in high-performance computing, has consequently accelerated the development of machine learning approaches for spatiotemporal hazard forecasting. Rather than repeatedly solving the governing equations from first principles, these approaches learn mappings from historical system states and multimodal conditioning variables to future system states, providing computationally efficient alternatives or complements to conventional numerical solvers. Their broader objective is to achieve accurate and stable spatiotemporal prediction while enabling rapid inference, long-term rollout, and transfer across regions and spatial resolutions.

We group existing machine learning approaches into four broad categories according to their dominant modelling and training paradigms: \textit{task-specific models}, \textit{neural operators}, \textit{spatiotemporal Transformers} and \textit{foundation models} (Fig.~\ref{fig:forecasting}). Task-specific models are trained for a particular hazard, domain or forecasting configuration and have traditionally been dominated by convolutional and recurrent architectures~\cite{alzubaidi2021review,lipton2015critical}. Neural operators instead learn mappings between function spaces and are designed to approximate families of PDE solution operators rather than individual discretized solutions~\cite{lu2021deeponet,li2021fno,kovachki2023neural}. This formulation provides a natural framework for constructing efficient surrogate models of physical dynamics and facilitates transfer across discretizations and resolutions.

Spatiotemporal Transformers exploit attention mechanisms to represent long-range spatial and temporal interactions and have emerged as an increasingly important alternative to convolutional and recurrent architectures for Earth-system and PDE forecasting~\cite{gao2022earthformer}. Foundation models represent a further shift in training paradigm: rather than being optimized independently for a single task, they are pretrained on broad and heterogeneous datasets and subsequently adapted to multiple downstream applications~\cite{zhu2026foundations}. For natural hazard applications, these models can be broadly distinguished by the source of their pretraining data. Simulation-based or PDE foundation models learn transferable representations of physical dynamics from large collections of numerical trajectories. In parallel, observation-based foundation models, particularly EO models, learn general spatiotemporal representations from large archives of satellite and other observational data~\cite{szwarcman2026prithvi}. Together, these developments are progressively shifting natural-hazard forecasting from isolated, task-specific predictors towards transferable models that integrate multimodal information. Table~\ref{table3} summarizes representative architectures in each category, together with their model backbones, input modalities, parameter scales, and relevance to natural hazard forecasting.

\begin{table*}[!t]
\centering
\caption{Representative machine learning models for process-based natural hazard forecasting.}
\label{tab:process_models}
\scriptsize
\setlength{\tabcolsep}{3.0pt}
\renewcommand{\arraystretch}{1.15}

\resizebox{\textwidth}{!}{
\begin{tabular}{
    l
    l
    p{3.0cm}
    p{3.4cm}
    p{4.2cm}
    p{4.5cm}
    p{6.0cm}
}
\toprule
\textbf{Category} &
\textbf{Model} &
\textbf{Backbone} &
\textbf{Pretraining Strategy} &
\textbf{Input Modalities} &
\textbf{Pretraining Data / Domain} &
\textbf{Relevance to Natural Hazard Forecasting} \\
\midrule


\multirow{3}{*}{Task-specific}
& U-Net~\cite{ronneberger2015u}
& U-Net
& Supervised learning
& Task-specific input
& Task-specific hazard data
& Strong multiscale baseline for natural-hazard forecasting.
\\

& ConvLSTM~\cite{shi2015convlstm}
& Stacked convolutional-LSTM
& Supervised learning
& Task-specific input
& Moving-MNIST and Hong Kong radar; hazard-specific retraining
& Captures local spatiotemporal evolution through recurrent convolutional memory for sequential hazard forecasting.
\\

& U-TAE~\cite{garnot2021utae}
& U-Net with temporal-attention encoders
& Supervised learning
& Five-day active-fire and environmental-feature sequences
& WildfireSpreadTS (WSTS); WSTS+ for subsequent evaluation
& Efficiently fuses multi-temporal observations through temporal attention for observation-driven hazard forecasting.
\\

\midrule


\multirow{3}{*}{Neural operator}
& FNO~\cite{li2021fno}
& Fourier spectral layers
& Supervised operator learning
& Gridded coefficient, initial-state, state-history, or forcing fields
& Equation- or hazard-specific simulations
& Enables fast and resolution-invariant prediction of PDE-governed hazard dynamics through operator learning.
\\

& DNO~\cite{xu2025dno}
& Deep encoder--decoder with enhanced Fourier blocks
& Supervised operator learning
& Spatial domain,
time domain,
Initial conditions,
Terrain (DEM),
Rainfall
& Two Berlin areas, 125 simulated storms per area
& Enables fast, resolution-invariant, and cross-scenario urban flood forecasting through deep neural operator learning.
\\

& GeoPINS~\cite{xu2024floodcast}
& FNO layers
& Physics-residual optimization
& Coordinates, time domain, and initial water state, rainfall, terrain, friction, and inflow or boundary conditions
& 2022 Pakistan flood
& Combines governing physics with geometry and resolution flexibility for large-scale flood modelling and forecasting.
\\

\midrule


\multirow{2}{*}{\makecell[l]{Spatiotemporal\\Transformer}}
& EarthFormer~\cite{gao2022earthformer}
& Cuboid-attention Transformer
& Supervised sequence prediction
& Past space--time tensors, including radar/VIL fields or climate variables, with task-specific channels
& Moving-MNIST, N-body-MNIST, SEVIR, and ICAR-ENSO
& Captures long-range spatiotemporal dependencies for forecasting evolving hazard fields over multiple time steps.
\\

& Transolver~\cite{wu2024transolver}
& Physics-Attention Transformer 
& Supervised operator learning
& Mesh/point coordinates, geometry or design variables, and node-wise physical features
& Six task-specific PDE and engineering benchmarks
& Models complex physical interactions on irregular geometries, supporting hazard dynamics over complex terrain and meshes.
\\

\midrule


\multirow{9}{*}{\makecell[l]{Foundation model}}
& PDE-Transformer~\cite{holzschuh2025pdetransformer}
& DiT-derived PDE-Transformer
& Joint multi-PDE pretraining; supervised or diffusion adaptation
& Regular-grid state trajectories; channel type and time are conditioned, while PDE parameters are inferred
& Sixteen regular-grid PDE dynamics
& Learns transferable dynamics across multiple PDEs, providing strong physical priors for data-limited hazard forecasting.
\\

& DPOT~\cite{hao2024dpot}
& AFNO-style Fourier Transformer
& Autoregressive denoising-operator pretraining
& Multiframe multichannel PDE fields, positions, and a geometry mask; PDE parameters are inferred
& $>$100,000 trajectories from 10+ PDE datasets
& Provides transferable dynamics priors from large-scale multi-PDE pretraining for data-efficient adaptation to new hazard processes.
\\

& Poseidon~\cite{herde2024poseidon}
& SwinV2 (scOT)
& All-pairs semigroup pretraining with lead-time conditioning
& One multichannel physical state, such as density, velocity, and pressure, plus lead time
& Six 2-D fluid PDE datasets
& Supports data-efficient continuous-time forecasting and transfer to previously unseen physical dynamics.
\\

& MPP~\cite{mccabe2024mpp}
& Axial ViT (AViT-B)
& Autoregressive multi-physics pretraining with shared field embeddings
& Sixteen full-grid state snapshots; parameters, forcing, and boundary effects are inferred from history
& PDEBench 2-D CNS/INS, SWE, and DiffRe2D
& Learns shared cross-physics representations that improve transfer to unseen dynamical systems and forecasting tasks.
\\

& Unisolver-2D~\cite{zhou2025unisolver}
& Conditional Transformer
& Joint conditional multi-PDE pretraining
& State/initial fields, external force, equation symbols, coefficients, geometry, and boundary type/value
& 74.1k samples from 12 FNO, PDEBench, PDEArena, and CFDBench datasets
& Explicitly conditions on governing equations, coefficients, geometry, and boundaries for generalization across heterogeneous physical regimes.
\\

& GPhyT~\cite{wiesner2026gphyt}
& Spatiotemporal Transformer
& Multi-physics derivative prediction and in-context rollout
& Four field snapshots, and finite-difference spatial/temporal derivatives; fields include velocity, pressure, and temperature
& Seven fluid/heat datasets; 2.4M snapshots, 1.8 TB
& Enables zero-shot transfer and stable long-horizon forecasting across physical systems.
\\

& VideoMAEV2~\cite{wang2023videomae,li2026videomae_wildfire}
& ViT-B
& Dual-masked self-supervised video pretraining with progressive wildfire adaptation
& Natural-video and multimodal satellite--environmental sequences
& Large-scale video data; NextDayWildfireSpread (NDWS) and WildfireSpreadTS
& Provides transferable spatiotemporal representations for multimodal wildfire forecasting.
\\

& Prithvi-EO-2.0~\cite{szwarcman2026prithvi}
& ViT-L
& Masked autoencoding with spatiotemporal and optional
location/time embeddings
& 6-band HLS optical time series
& NASA HLS V2; approximately 4.2M samples
& Provides global multitemporal Earth-observation representations and environmental context for multimodal hazard forecasting.
\\

& EarthDynamics~\cite{xu2026earthdynamics}
& Physics-consistent Transformer
& Multimodal pretraining with conservation and first-derivative constraints
& Precipitation and temperature forcing, watershed attributes, and terrain characteristics
& Multi-process Earth-surface corpus
& Directly targets flood, rainfall--runoff, soil-moisture, and landslide dynamics.
\\

\bottomrule
\end{tabular}
}
\par\vspace{1mm}
\noindent\parbox{\linewidth}{%
    \scriptsize
    \raggedright
    \textit{Note:}\enspace
    \blue{AFNO denotes the adaptive Fourier neural operator. CNS and INS refer to the compressible and incompressible Navier--Stokes equations, respectively. MPP, VIL, and ENSO denote multiple physics pretraining, vertically integrated liquid, and El Ni\~no--Southern Oscillation, respectively.}
}
\label{table3}
\end{table*}

\subsubsection{Task-specific Models}
Deep learning provides an efficient framework for learning complex spatiotemporal hazard dynamics directly from data. Early task-specific approaches are dominated by convolutional and recurrent architectures. U-Net remains a widely used raster-based baseline, using an encoder--decoder architecture with multiscale skip connections to preserve spatial detail~\cite{ronneberger2015u}. ConvLSTM introduces convolutional recurrent states to capture temporal dependencies, allowing recent forcing and hazard evolution to inform subsequent predictions~\cite{shi2015convlstm}. U-TAE further combines a U-Net-like spatial hierarchy with temporal attention to selectively aggregate observations across time, and has shown strong performance for next-day wildfire spread prediction on the WSTS and WSTS+ benchmarks~\cite{garnot2021utae,Gerard2023WildfireSpreadTS,Lahrichi2026WSTSPlus}. These models are generally simple and computationally efficient, but are typically optimized for individual hazards, regions or datasets, which can limit transfer without additional training.

\subsubsection{Neural Operators}
Neural operators generalize conventional neural networks from mappings between finite-dimensional vectors to mappings between functions or physical fields, providing a natural framework for learning solution operators of PDE-governed systems~\cite{lu2021deeponet}. Universal approximation results for nonlinear operators provide a theoretical foundation for this formulation~\cite{lu2021deeponet}. The Fourier neural operator (FNO) is a canonical realization that parameterizes integral operators in Fourier space, enabling efficient global interactions and transfer across spatial discretizations~\cite{li2021fno}. FNO-based models have subsequently been applied to one- and two-dimensional landslide dynamics, demonstrating rapid surrogate simulation of complex runout processes~\cite{chen2024fno_landslide}. 
Building on FNO, deep neural operator (DNO) introduces a deeper encoder--decoder architecture, enhanced Fourier layers with skip connections, and an urban-embedded residual loss for urban flood forecasting. It maps initial hydraulic states, terrain, and rainfall forcing to evolving water-depth and velocity fields, while fine-tuning and adversarial domain adaptation support transfer across urban flood scenarios~\cite{xu2025dno}. Geometry-adaptive physics-informed neural solver (GeoPINS) instead couples Fourier neural operators with physics-residual learning in a geometry-adaptive coordinate system. Its sequence-to-sequence formulation hard-encodes boundary conditions and was demonstrated for large-scale, 14-day forecasting of the 2022 Pakistan flood~\cite{xu2024floodcast}. These developments illustrate complementary strengths of neural operators in computational efficiency, cross-scenario adaptation, and physical consistency. Nevertheless, their practical reliability still depends on rigorous evaluation of geographic transfer, conservation properties, and long-horizon rollout stability.

\subsubsection{Spatiotemporal Transformers}
Transformers combine flexible tokenization with self-attention, enabling effective modelling of long-range dependencies and interactions across space and time~\cite{vaswani2017attention}. These properties have motivated a growing family of Transformer-based architectures for spatiotemporal dynamics forecasting. EarthFormer partitions spatiotemporal fields into cuboids and combines local attention with global vectors to capture long-range dependencies efficiently~\cite{gao2022earthformer}.  For irregular domains, Transolver constructs learnable physical states from discretized fields and performs attention between these states, extending Transformer-based modelling to complex meshes and geometries~\cite{wu2024transolver}. Although such architectures provide a flexible interface for combining dynamic states, static attributes, and external forcings, physical constraints are generally not enforced by attention alone. Their unified token representations and flexible multimodal conditioning nevertheless make Transformers particularly amenable to model scaling and large-scale pretraining, and they have consequently become a dominant backbone for recent foundation models.

\subsubsection{Foundation Models}
Foundation models seek transferable representations through broad pretraining on large and heterogeneous datasets, followed by adaptation to diverse downstream tasks~\cite{zhu2026foundations}. With the rapid accumulation of spatiotemporal data, foundation models for physical dynamics have developed along two complementary directions. The first comprises PDE foundation models, enabled by the increasing availability of large-scale numerical simulations spanning fluid dynamics, heat transfer, and other PDE-governed systems. For instance, PDE-Transformer introduces a multiscale architecture with windowed attention and channel-specific spatiotemporal tokens, enabling a single backbone to learn heterogeneous physical variables across 16 types of PDEs~\cite{holzschuh2025pdetransformer}. DPOT uses autoregressive denoising pretraining on more than 100,000 trajectories from over ten PDE datasets, whereas Poseidon employs time-conditioned pretraining across six fluid-dynamics operators~\cite{hao2024dpot,herde2024poseidon}. MPP jointly pretrains a shared Transformer across heterogeneous physical systems using common field embeddings and normalization, facilitating transfer to previously unseen dynamics~\cite{mccabe2024mpp}. Unisolver further conditions a Transformer explicitly on PDE components, including equation symbols, coefficients, boundary conditions, forcing, and geometry, thereby distinguishing different governing regimes within a unified model~\cite{zhou2025unisolver}. More recently, GPhyT was trained on 1.8~TB of multiphysics simulation data and infers governing dynamics from context, enabling long-horizon prediction and transfer to previously unseen physical systems~\cite{wiesner2026gphyt}. These simulation-pretrained models are particularly relevant to natural hazards governed by conservation laws and continuum dynamics, including flood hydraulics and landslide dynamics. EarthDynamics further extends this direction towards physics-consistent, multimodal foundation modelling specifically for Earth-surface dynamics~\cite{xu2026earthdynamics}.

A second direction comprises observation-based foundation models, driven by the rapidly expanding volume of real-world spatiotemporal observations, including natural videos, satellite image time series and multimodal EO archives. VideoMAE learns transferable spatiotemporal representations through self-supervised masked modelling of natural videos~\cite{wang2023videomae,li2026videomae_wildfire}, whereas Prithvi-EO-2.0 is pretrained on 4.2 million global time-series samples from Harmonized Landsat and Sentinel-2 imagery to provide transferable representations for EO applications~\cite{szwarcman2026prithvi}. Unlike PDE-based models that learn directly from simulated physical trajectories, these models primarily capture observational representations and therefore generally require task-specific forecasting heads and the explicit incorporation of relevant physical forcings when adapted to natural-hazard forecasting.

Based on these four model families, a unified multimodal framework can be established for natural hazard forecasting (Fig.~\ref{fig:forecasting}). The framework comprises three principal components: multimodal inputs that combine dynamic forcings and previous hazard states with static environmental attributes; spatiotemporal models that learn the evolution of hazard processes; and downstream tasks encompassing flood, landslide and wildfire forecasting, spatial downscaling and multi-timescale prediction. Within this framework, task-specific models provide efficient solutions for individual hazards but are often limited in transferability; neural operators approximate solution operators for PDE-governed systems and enable efficient rollout across spatial discretizations; spatiotemporal Transformers capture long-range dependencies while providing a flexible interface for heterogeneous inputs; and foundation models extend these capabilities through large-scale pretraining on numerical simulations or observational data to improve transfer across tasks and domains. These model families therefore offer complementary strengths in computational efficiency, representation of physical dynamics, multimodal integration, and generalization. Nevertheless, substantial challenges remain, including dependence on hazard- and region-specific training, uncertain robustness under geographic and physical distribution shifts, incomplete enforcement of physical consistency, and persistent discrepancies between simulated and observed dynamics. Consequently, current approaches remain largely fragmented across hazards, datasets, and modelling regimes. To our knowledge, no published model has yet demonstrated reliable, observation-conditioned cross-region forecasting across floods, landslides and wildfires using a single validated dynamical backbone.

\subsection{Multimodal Datasets for Natural Hazard Forecasting}

\begin{table*}[htp!]
\centering
\caption{Representative datasets for flood, landslide, and wildfire forecasting.}
\label{tab:process_datasets}

\scriptsize
\setlength{\tabcolsep}{1.5pt}
\renewcommand{\arraystretch}{1.01}
\begin{adjustbox}{
    max width=\textwidth,
    max totalheight=0.95\textheight,
    keepaspectratio,
    center
}
\begin{minipage}{\textwidth}
\fontsize{6.0}{6.5}\selectfont

\begin{tabularx}{\textwidth}{
@{}
p{0.057\textwidth}
p{0.098\textwidth}
Y
p{0.112\textwidth}
p{0.125\textwidth}
p{0.090\textwidth}
Y
Y
@{}
}
\toprule
\textbf{Hazard} &
\textbf{Dataset} &
\textbf{Data sources} &
\textbf{Coverage} &
\textbf{Spatial / temporal resolution} &
\textbf{Scale} &
\textbf{Main task / relevance} &
\textbf{Inputs / outputs} \\
\midrule


\multirow[t]{5}{*}{Flood}
& FloodCastBench \cite{xu2025floodcastbench}
& Finite-difference hydrodynamic simulations; SAR or surveyed flood extents for calibration/validation
& Pakistan (2022); UK (2015); Australia (2022); Mozambique (2019)
& 30 or 60 m (Australia/UK); 480 m (Pakistan/Mozambique); 5 min
& 4 events; 3--14 d per event
& Depth forecasting; cross-region/fidelity transfer; downscaling
& \textit{Input:} initial depth, DEM, rainfall, coordinates/time. \textit{Output:} future depth fields. \\

& FloodSimBench
\cite{li2026floodsimbench}
& CREST-iMAP hydrologic--hydraulic framework simulations
& 10 U.S. cities; 25 $\sim$4$\times$4 km tiles
& 1 m; 5 min over 6 h (72 frames)
& 100 scenarios
& Recursive depth forecasting; unseen-city generalization
& \textit{Input:} DEM, 6 rainfall states, 5 preceding water-depth states. \textit{Output:} future depth fields. \\

& UrbanFloodCast
\cite{xu2025dno}
& TELEMAC-2D shallow-water simulations
& Berlin I/II, Germany ($\sim$4/8 km$^2$)
& 1 m raster; 6 m benchmark; 3 m downscaling; 5 min
& 250 simulations
& Depth/velocity forecasting; downscaling; cross-region transfer
& \textit{Input:} DEM, rainfall, coordinates/time, initial depth/velocity. \textit{Output:} future depth/velocity fields. \\

& LarNO~\cite{cao2026larno}
& MIKE+ 1D--2D inundation simulations
& Futian, China ($\sim$100 km$^2$); UKEA, UK ($\sim$0.4 km$^2$)
& Futian: 20 m (released), 5 m (evaluation); UKEA: 8/2 m; 5 min
& 100 events; 72 frames/event
& Autoregressive depth forecasting; transfer; zero-shot super-resolution
& \textit{Input:} 6 rainfall + 6 cumulative-rainfall frames, DEM. \textit{Output:} next depth field. \\

& PDEBench SWE~\cite{takamoto2022pdebench}
& PyClaw finite-volume radial dam-break simulations
& Synthetic domain $[-2.5,2.5]^2$
& $128\times128$; 101 states over normalized time $[0,1]$
& 1,000 trajectories
& Controlled SWE surrogate and trajectory forecasting
& \textit{Input:} initial/prior water-height fields. \textit{Output:} future water-height fields. \\

\midrule


\multirow[t]{4}{*}{Landslide}
& LandslideCast
\cite{chen2024fno_landslide}
& Massflow depth-integrated simulations
& Baige/Jinsha River; Wolong, China
& 12.5 m; 200 cells (1-D) / $200\times200$ (2-D); 10 s
& 20,000 1-D + 12,000 2-D; 500 transfer cases
& Runout depth/velocity forecasting; super-resolution; transfer
& \textit{Input:} terrain, initial mass, cohesion, basal friction. \textit{Output:} depth/velocity sequences. \\

& GNS~\cite{choi2024gns_granular}
& CB-Geo MPM granular-flow simulations
& Synthetic $1\times1$ m 2-D domain
& 0.025 m mesh; 0.0025 s; 400 steps
& 26 train + 7 validation trajectories
& Autoregressive particle rollout; geometry/domain generalization
& \textit{Input:} particle positions, 5-step velocity history, boundaries. \textit{Output:} next acceleration and particle state. \\

& PMNN~\cite{li2025pmnn_rainfall_landslide}
& Hydro-mechanical simulations + rainfall model tests
& Laboratory slope + numerical counterpart
& $560\times320$-pixel fields; 100 non-uniform states
& 800 simulations + 55 tests
& Multi-physics field/stability forecasting; sim-to-test transfer
& \textit{Input:} initial saturation, pore pressure, effective stress; rainfall intensity/duration. \textit{Output:} evolved fields + stability. \\

& GeoRunout corpus~\cite{nava2025georunout}
& Depth-averaged Voellmy-type simulations on GLO-30 DEMs
& Global montane terrain
& 30 m; $256\times256$ tiles; terminal state
& $\sim$90,000 runs; $>$12,000 DEM tiles
& Final runout/deposit emulation; unseen-terrain generalization
& \textit{Input:} topography, release volume, density, cohesion. \textit{Output:} final footprint + deposit thickness. \\

\midrule


\multirow[t]{6}{*}{Wildfire}
& NDWS~\cite{huot2022nextday}
& MODIS fire; SRTM; GridMET; VIIRS; drought/ERC; population
& Contiguous U.S., 2012--2020
& $64\times64$ at 1 km; daily
& 18,545 samples
& Next-day wildfire-spread prediction
& \textit{Input:} current-day fire mask + 11 environmental variables.
\textit{Output:} next-day active-fire mask. \\

& WildfireSpreadTS (WSTS)~\cite{Gerard2023WildfireSpreadTS}
& Active fire; vegetation/fuel; weather/forecast; topography
& U.S., Jan. 2018--Oct. 2021
& 375 m; daily
& 607 fires; 13,607 images
& Next-day wildfire-spread prediction
& \textit{Input:} 1- or 5-day 23-channel history.
\textit{Output:} next-day active-fire mask. \\

& WSTS+~\cite{Lahrichi2026WSTSPlus}
& Extended WSTS satellite--environmental feature stack
& U.S., 2016--2023
& 375 m; daily
& 1,005 fires; 24,462 images
& Next-day wildfire-spread prediction
& \textit{Input:} 1- or 5-day multimodal history.
\textit{Output:} next-day active-fire mask. \\

& TS-SatFire~\cite{zhao2025tssatfire}
& VIIRS imagery; weather; topography; land cover/fuel
& Contiguous U.S., Jan. 2017--Oct. 2021
& 375/750 m; daily
& 179 events; 3,552 images
& Next-day wildfire-progression prediction
& \textit{Input:} VIIRS time series + environmental variables.
\textit{Output:} next-day newly burned-area mask. \\

& Sim2Real-Fire~\cite{li2024sim2real}
& FARSITE/WFDS/WRF-SFIRE simulations + real satellite cases
& North American simulations; worldwide real cases
& 30 m/hourly simulations; real data source-dependent
& 1M simulated + 1,000 real scenarios
& Simulation-to-real wildfire-spread forecasting
& \textit{Input:} initial fire state, target time, terrain, fuel/vegetation and weather.
\textit{Output:} future fire-region mask. \\

& WildfireCube~\cite{linardos2026wildfirecube}
& GLO-30; ERA5-Land; Sentinel-2; FIRMS
& U.S., Canada and Greece, 2017--2023
& 30 m; 3 h
& 13 events; 1,400 states
& 3-h autoregressive wildfire-spread forecasting
& \textit{Input:} current fire state, landscape and weather.
\textit{Output:} next fire-state fields. \\

\bottomrule
\end{tabularx}
\par\vspace{1mm}
\noindent\parbox{\linewidth}{%
    \scriptsize
    \raggedright
    \textit{Note:}\enspace
    \blue{GNS denotes the graph neural network-based simulator.
PMNN denotes the Physical Information-Driven and Guided Multimodal
Multi-task Neural Network. UKEA refers to the UK Environment Agency study site used in the
LarNO benchmark. MPM denotes the material point method. FARSITE and WFDS stand for the Fire Area Simulator and the Wildland--Urban Interface Fire Dynamics Simulator, respectively. WRF-SFIRE couples the Weather Research and Forecasting (WRF) model with the SFIRE fire-spread module. FIRMS denotes the Fire Information for Resource Management System.}
}
\end{minipage}
\end{adjustbox}
\end{table*}

Natural hazard forecasting requires temporally ordered system states rather than merely pre- and post-event observations. Forecasting datasets therefore typically combine two complementary modalities: \textit{Dynamic Forcing Data} and \textit{Static Attribute Data}. Dynamic Forcing Data include time-varying external drivers, such as precipitation, wind and boundary inflows, together with evolving hazard states such as water depth, flow velocity, displacement or fire extent. Static Attribute Data describe persistent properties of the physical environment, including terrain, material characteristics, vegetation, land cover and infrastructure. Their integration provides the physical context required to predict the subsequent evolution of hazard processes. Table~\ref{tab:process_datasets} summarizes representative datasets for flood, landslide and wildfire forecasting, with particular attention to the provenance of their forecast targets, as numerical simulations and direct observations provide distinct forms of evidence. The three hazard domains differ substantially in data availability and representation: flood forecasting is supported by relatively mature hydrodynamic trajectory datasets; landslide forecasting spans heterogeneous pre- and post-failure processes with more limited temporal coverage, whereas wildfire forecasting relies predominantly on observation-derived satellite time series combined with environmental forcing.

\subsubsection{Flood Forecasting Datasets}
Flooding is among the most frequent and damaging natural hazards worldwide.  Timely flood forecasting is therefore central to early warning, emergency response, and risk reduction, particularly in regions where gauge observations are sparse or unavailable~\cite{nearing2024global,zhang2024deep}. For many flood-inundation processes, the characteristic water depth is substantially smaller than the horizontal inundation extent, allowing the hydrodynamics to be represented by the two-dimensional depth-averaged SWEs~\cite{ming2020real,de2012improving}. The SWEs describe conservation of mass and horizontal momentum. 

Numerical solutions of the SWEs under different forcing, terrain, and boundary conditions have enabled the construction of increasingly diverse datasets for machine learning-based flood forecasting. For instance, FloodCastBench represents four historical flood events using numerical simulations based on a finite-difference discretization. It provides water-depth and inundation trajectories at 300-s intervals, with 30- and 60-m high-fidelity products and 480-m lower-fidelity products, thereby supporting spatiotemporal forecasting, cross-region transfer, and spatial downscaling~\cite{xu2025floodcastbench}. FloodSimBench extends simulation-based benchmarking to high-resolution urban flooding, providing 1-m inundation simulations across ten urban domains. Its simulations are generated using the CREST-iMAP hydrologic--hydraulic framework, whose hydraulic component solves the two-dimensional SWEs using a finite-volume formulation.

UrbanFloodCast provides a complementary benchmark for detailed urban flood dynamics. It contains TELEMAC-2D simulations over two areas of Berlin, each driven by 125 design storms. The simulations resolve water depth and both horizontal velocity components, enabling evaluation under unseen rainfall conditions, zero-shot spatial downscaling, and cross-area transfer~\cite{xu2025dno}. LarNO further extends urban flood forecasting to larger spatial domains, providing Shenzhen flood trajectories together with an independent UK domain and enabling autoregressive forecasting, cross-domain transfer, and resolution-generalization experiments~\cite{cao2026larno}. At a more idealized level, the shallow water subset of PDEBench provides two-dimensional radial dam-break simulations and remains useful for controlled comparisons of neural operators and other scientific machine-learning models, although these simulations omit realistic terrain, rainfall forcing, drainage infrastructure, and observational uncertainty~\cite{takamoto2022pdebench}.

Collectively, these datasets formulate flood forecasting as a multimodal spatiotemporal prediction problem. Dynamic forcing data typically comprise rainfall and boundary forcing together with historical hydraulic states, such as water depth and velocity, whereas static attribute data describe the underlying physical environment through variables such as topography, surface roughness, land cover, and drainage or infrastructure characteristics. Given these dynamic and static inputs, forecasting models predict the future evolution of flood states, most commonly water depths. This common formulation provides a unified interface for learning flood dynamics across different spatial scales and environments, while preserving important differences in physical forcing, numerical resolution, and the provenance of forecast targets.

\subsubsection{Landslide Forecasting Datasets}
Landslide forecasting spans two distinct dynamical regimes: a pre-failure stage, in which rainfall infiltration, pore pressure, deformation, and slope stability evolve towards failure, and a post-failure stage, in which the released mass accelerates, propagates, and ultimately deposits. 

For post-failure dynamics, temporally resolved field observations remain scarce, and physically based numerical simulations therefore provide an important source of training data for learning landslide runout and deposition processes. For instance,
LandslideCast provides a representative reusable dataset for post-failure dynamics. It uses the depth-integrated Massflow model to generate one- and two-dimensional sequences of mass thickness and velocity~\cite{chen2024fno_landslide}. The GNS datasets provide a complementary particle-based representation, using trajectories generated by high-fidelity material-point simulations of granular collapse and interactions with complex boundaries. These data are well suited to learning strongly deforming flows with irregular free surfaces, although they remain numerical analogues of granular mechanics rather than direct observations of natural landslides~\cite{choi2024gns_granular}. GeoRunout substantially broadens the diversity of terrain and source conditions through large-scale numerical simulation over real-world topography, supporting prediction of runout extent and deposit thickness across heterogeneous landscapes; however, its targets describe the terminal runout state rather than the full transient evolution of the moving mass~\cite{nava2025georunout}.
For the pre-failure regime, the PMNN dataset combines 800 COMSOL simulations with 55 controlled physical experiments under different rainfall conditions, providing temporally evolving fields of saturation, pore-water pressure, and effective stress together with slope-stability targets~\cite{li2025pmnn_rainfall_landslide}. This provides a complementary representation of rainfall-induced hydro-mechanical evolution before failure, but differs fundamentally from post-failure datasets that resolve mass transport and deposition. A unified field-scale benchmark spanning triggering, progressive failure, runout, and deposition across multiple real landslide events remains unavailable.

Here, we focus primarily on the post-failure spatiotemporal dynamics of landslides. Within the multimodal forecasting formulation, dynamic forcing data comprise evolving landslide states, such as historical mass thickness and, where available, velocity fields, whereas static attribute data characterize the underlying terrain and material properties, including topography, cohesion, and basal-friction parameters. Given these dynamic and static inputs, forecasting models predict the subsequent evolution of the moving mass, most commonly its thickness and velocity fields. This formulation casts landslide runout as a spatiotemporal field-prediction problem and provides a natural interface for learning propagation, spreading, and deposition dynamics across different terrain and material conditions.

\subsubsection{Wildfire Forecasting Datasets}
Climate change is increasing wildfire risk in many regions, strengthening the demand for reliable forecasting systems~\cite{jones2022global}. In contrast to many flood and landslide benchmarks that rely heavily on numerical simulation, wildfire forecasting datasets are predominantly observation-based, combining temporally resolved satellite records with meteorological and land-surface information.

Next day wildfire spread (NDWS) established a large-scale next-day forecasting benchmark by pairing remotely sensed fire and environmental conditions with the subsequent fire extent across the conterminous United States~\cite{huot2022nextday}. WildfireSpreadTS extends this formulation to complete daily event sequences, while WSTS+ expands the record to 1,005 fires over eight years and supports event- and year-disjoint evaluation~\cite{Gerard2023WildfireSpreadTS,Lahrichi2026WSTSPlus}. TS-SatFire integrates multispectral satellite time series with weather, topography, land cover, and fuel information, supporting active-fire detection, burned-area mapping, and next-day fire progression within a unified resource~\cite{zhao2025tssatfire}. Sim2Real-Fire complements these observational benchmarks with large-scale simulated training data and real-world evaluation, explicitly addressing transfer from simulated to observed fire dynamics~\cite{li2024sim2real}. WildfireCube further provides dense multimodal wildfire trajectories at 30-m spatial and 3-h temporal resolution, supporting high-resolution short-term fire-spread forecasting~\cite{linardos2026wildfirecube}.

Collectively, these datasets formulate wildfire forecasting as a multimodal spatiotemporal prediction problem. Dynamic forcing data typically include recent fire observations and time-varying meteorological drivers, such as wind, temperature, precipitation, and atmospheric moisture. In contrast, static attribute data describe persistent controls including topography, vegetation, fuel properties, and land cover. Models then predict the future spatial extent or progression of the fire. However, observation-based wildfire datasets remain affected by satellite revisit intervals, cloud and smoke contamination, mixed pixels and incomplete records of suppression activities, which introduce uncertainty into both the observed fire front and subsequent model evaluation.

Furthermore, these resources show a convergence towards multimodal spatiotemporal forecasting, in which temporally evolving hazard states are conditioned on dynamic forcings and static environmental attributes to predict future spatial states or trajectories. This formulation shifts hazard prediction from static susceptibility or event delineation towards learning the propagation and temporal evolution of physical processes. However, several limitations remain. High-fidelity simulations do not necessarily translate into reliable real-world predictions, terminal-state targets cannot represent the full evolution of hazard processes, and strong next-step accuracy does not ensure stable long-horizon forecasting. Addressing these limitations will require more complete process trajectories, broader event diversity, and stronger observational constraints to enable robust and transferable natural hazard forecasting.

\section{HazardX-Bench: \blue{A Comprehensive Benchmark for Natural Hazard Monitoring and Forecasting}}
\label{sec:benchmarks}
\blue{HazardX-Bench provides a comprehensive evaluation of natural hazard monitoring and forecasting as complementary capabilities, assessing each independently using dedicated datasets, models, and evaluation metrics.}

\subsection{Benchmark Datasets}

\begin{figure*}
    \centering
    \includegraphics[width=\linewidth]{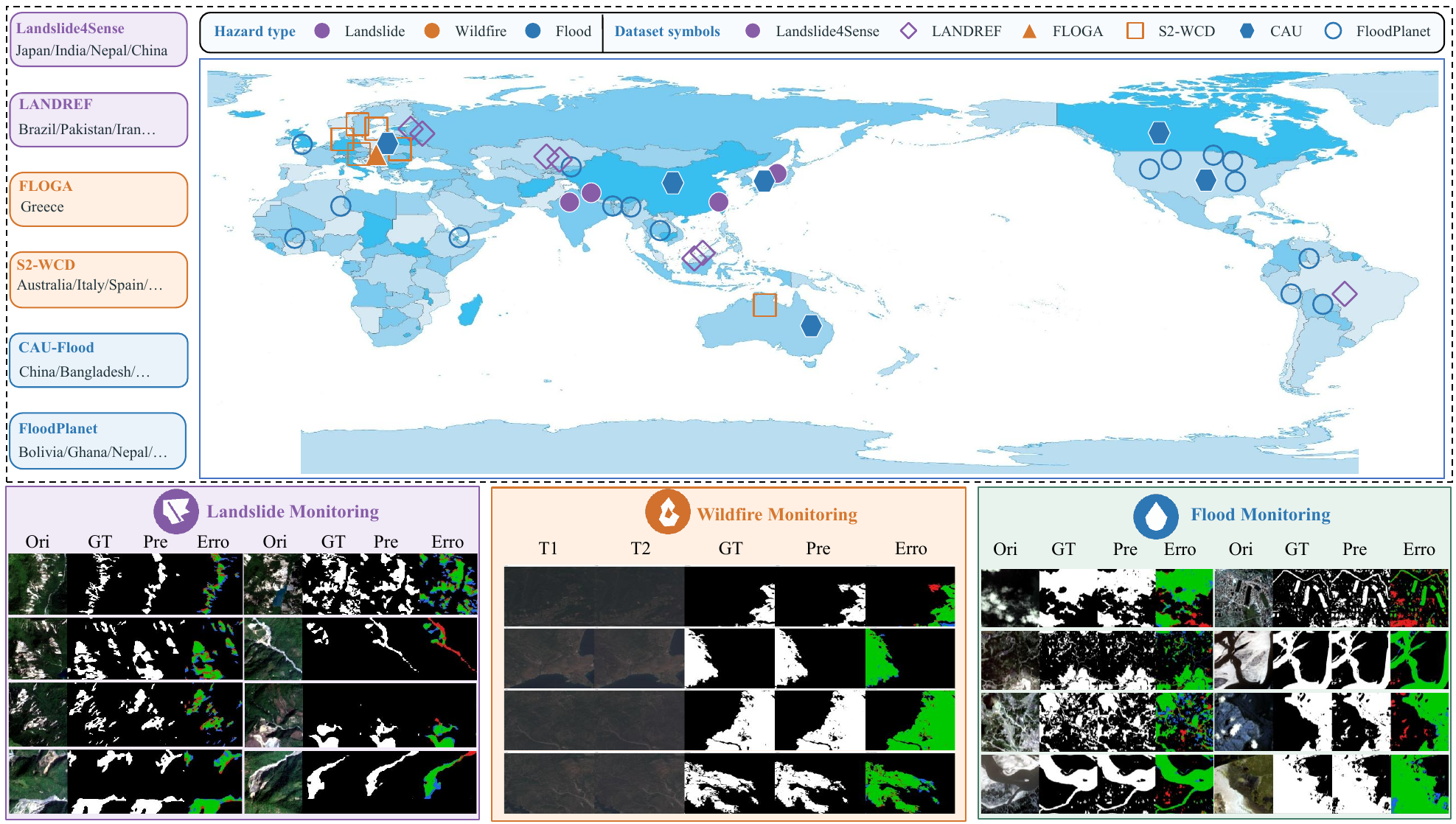}
    \caption{\textbf{HazardX-Bench for natural hazard monitoring.} Geographic distribution of the evaluated natural hazard datasets and representative qualitative results. The lower panels show landslide segmentation on Landslide4Sense with \blue{SegFormer MiT-B3}, wildfire change detection on S2-WCD with ChangeMamba, and flood segmentation on FloodPlanet with DINOv3. Ori, GT, Pre, and Erro denote the original image, ground truth, prediction, and error map, respectively, while T1 and T2 denote the bi-temporal observations used for wildfire change detection.}
    \label{fig:visualization}
\end{figure*}

\subsubsection{Natural Hazard Monitoring Datasets}

For multimodal natural hazard monitoring, we select six representative datasets covering three major hazard types: landslides, wildfires, and floods. Together, these benchmarks span multispectral optical imagery, SAR, DEM and topographic information, and multitemporal observations. This benchmark suite enables systematic evaluation of the \blue{models' ability} to integrate complementary information from heterogeneous EO sources for disaster detection and extent mapping. \textcolor{black}{Detailed selection criteria and rationales for the monitoring datasets are provided in Appendix A-1).}

\begin{itemize}
\item \textbf{Landslide Monitoring:} Landslide4Sense \cite{Ghorbanzadeh2022Landslide4Sense} combines Sentinel-2 multispectral imagery with slope and DEM information derived from ALOS PALSAR, enabling evaluation of spectral--topographic complementarity for landslide extent mapping. LANDREF \cite{Orynbaikyzy2025LANDREF} provides a complementary benchmark with diverse scenes and data representations for assessing landslide recognition and cross-scene generalization.

\item \textbf{Wildfire Monitoring:} FLOGA \cite{Sdraka2024FLOGA} provides bi-temporal observations from Sentinel-2 and MODIS together with burned-area annotations and auxiliary surface information, supporting evaluation of complementary observations across sensors and spatial resolutions. S2-WCD \cite{Valsamis2024S2WCD} contains pre- and post-event Sentinel-2 multispectral image pairs for evaluating wildfire change detection and burned-area mapping from multitemporal optical observations.

\item \textbf{Flood Monitoring:} CAU-Flood \cite{He2023} pairs pre-event Sentinel-2 optical imagery with post-event Sentinel-1 SAR observations, providing a cross-modal benchmark for evaluating feature alignment, heterogeneous information fusion, and flood extent mapping across distinct optical and radar sensing mechanisms. FloodPlanet \cite{Zhang2025FloodPlanet} provides manually delineated flood masks together with spatially co-registered and temporally proximate PlanetScope, Sentinel-1, Sentinel-2, and Landsat-8 observations, supporting evaluation of cross-sensor, multiresolution, and optical--SAR complementarity.
\end{itemize}

The upper panel of Figure~\ref{fig:visualization} shows the geographic distribution of the six datasets for landslide, wildfire, and flood monitoring. These datasets span multiple hazards, sensors, modalities, and temporal configurations, enabling systematic evaluation of multimodal representation and fusion as well as model generalization across disasters, geographic regions, and observation conditions. 
Details of the training data splits and model input modality configurations are provided in Appendix A-2) and Appendix A-3), respectively. \textcolor{black}{For the subsequent analysis, Landslide4Sense, FLOGA, and CAU-Flood serve as the primary benchmarks, while the remaining datasets (S2-WCD, FloodPlanet, LANDREF) are retained for diagnostic evaluation given their limited test-set sizes and substantial sampling uncertainty, as quantified by the bootstrap analysis in Appendix A-6).}

\begin{figure*}
    \centering
    \includegraphics[width=\linewidth]{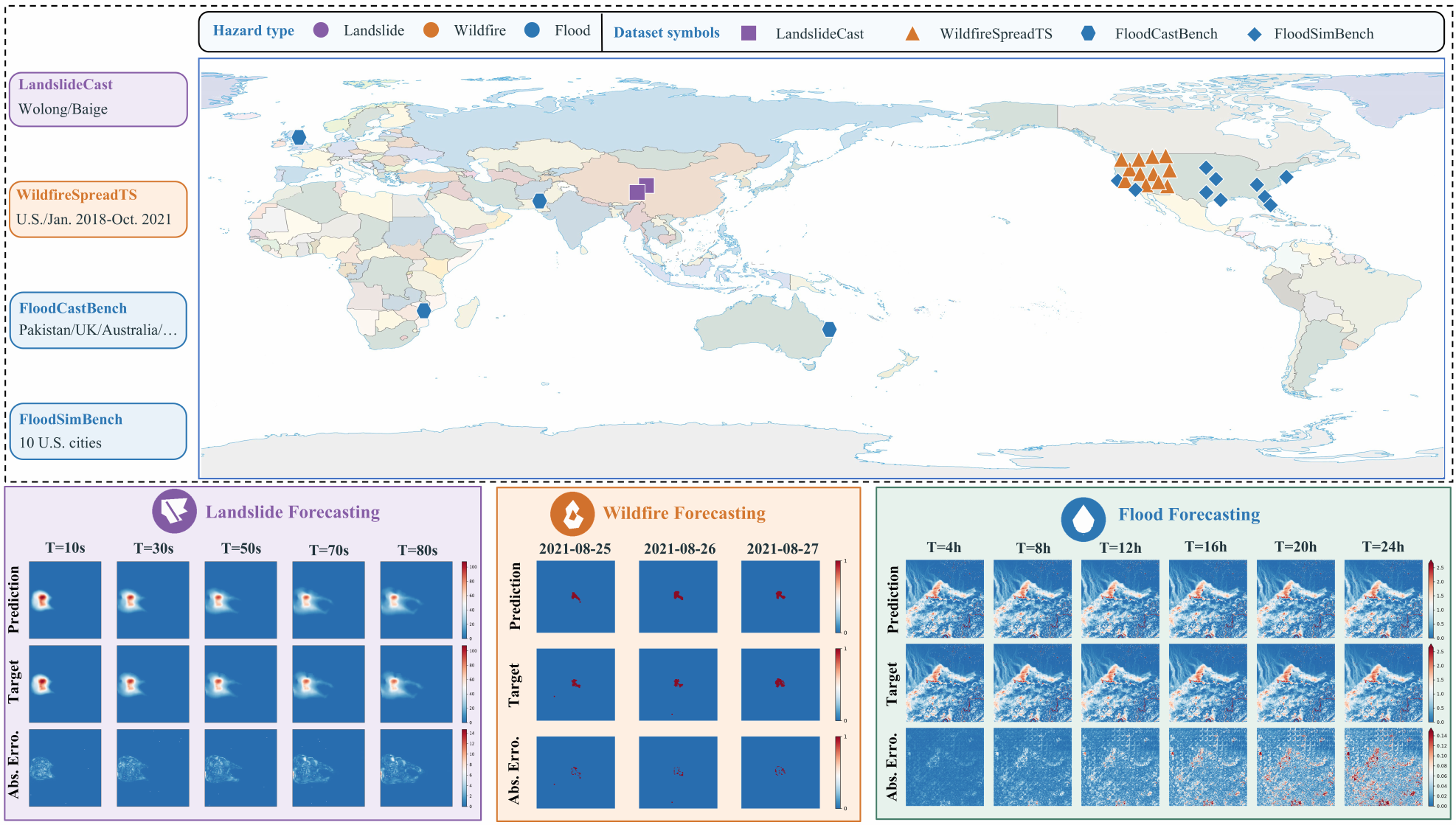}
    \caption{\textbf{HazardX-Bench for natural hazard forecasting.} Geographic distribution of the evaluated natural-hazard datasets and representative qualitative forecasting results. The lower panels show landslide mass-flow depth forecasting on LandslideCast using Poseidon, wildfire extent forecasting on WildfireSpreadTS using the \blue{convolutional long short-term memory network (ConvLSTM)}, and flood water-depth forecasting on the Pakistan subset of FloodCastBench using the \blue{General Physics Transformer (GPhyT)}. Landslide flow depth and flood water depth are reported in metres (m).}
    \label{fig:visualization_forecasting}
\end{figure*}

\subsubsection{Natural Hazard Forecasting Datasets}

For multimodal natural hazard forecasting, we select four representative datasets covering three major hazard types: landslides, wildfires, and floods. Their inputs can be consistently organized into dynamic process states and dynamic forcing data, which describe evolving hazard conditions and external drivers, together with static attribute data, which encode persistent environmental and physical controls such as topography, land cover, and material properties. The selected datasets span observation- and simulation-based trajectories, multiple spatial and temporal scales, and distinct forecasting horizons, providing complementary settings for evaluating multimodal spatiotemporal forecasting models. \textcolor{black}{Further details on the selection criteria and rationale for the forecasting datasets are presented in Appendix B-1)}

\begin{itemize}

\item \textbf{Landslide Forecasting:}
LandslideCast~\cite{chen2024fno_landslide} represents post-failure gravity-driven runout using numerical trajectories generated by a depth-integrated continuum model. In the two-dimensional setting, terrain, initial mass configuration, and frictional properties condition the evolution of flow depth and velocity. The data are represented on $200\times200$ grids over a $2.5\times2.5$\,km domain, corresponding to a spatial resolution of 12.5\,m, with nine states sampled at 10-s intervals. Following the original formulation, models predict the subsequent depth and velocity fields from the initial and static conditions, yielding an eight-step rollout over 80\,s. LandslideCast therefore primarily evaluates short-horizon prediction of rapidly evolving post-failure dynamics.

\item \textbf{Wildfire Forecasting:}
WildfireSpreadTS~\cite{Gerard2023WildfireSpreadTS} provides 13,607 daily observations from 607 wildfire events across the United States between 2018 and 2021. Each time step combines active-fire observations with multimodal information describing meteorology and weather forecasts, vegetation and fuel conditions, land cover, and topography, at a spatial resolution of 375\,m and a temporal resolution of 24\,h. In our benchmark, five consecutive days of active-fire states and environmental conditions are used to predict the binary active-fire extent on the following day using $128\times128$ spatial samples. This setting emphasizes temporal forecasting from observation-derived multimodal data and evaluates how models combine evolving environmental forcing with persistent land-surface controls.

\item \textbf{Flood Forecasting:}
FloodCastBench~\cite{xu2025floodcastbench} provides hydrodynamic trajectories for the Pakistan 2022 (14 days), Mozambique 2019 (6 days), Australia 2022 (10 days), and UK 2015 (3 days) flood events, together with rainfall and terrain information. Water-depth dynamics are resolved at 5-min intervals, from 30-m and 60-m high-fidelity grids and 480-m low-fidelity regional simulations. In our benchmark, the current water-depth state, rainfall forcing, and DEM are used to predict the next 5-min water-depth field,
$\{h_t,R_t,\mathrm{DEM}\}\rightarrow h_{t+1}$. The use of a single dynamic state provides a deliberately challenging setting for assessing long-horizon forecasting stability under minimal temporal context.

FloodSimBench~\cite{li2026floodsimbench} complements this setting with metre-scale urban inundation simulations across ten US cities. The dataset provides approximately $4\times4$\,km domains at 1-m spatial and 5-min temporal resolution, with each event spanning 6\,h (72 states). In our benchmark, five recent water-depth states and six rainfall fields, together with the static DEM, are used to predict the subsequent water-depth state and recursively forecast the full 67-step sequence. Compared with FloodCastBench, this setting provides richer temporal context and evaluates the ability of spatiotemporal models to exploit multiple preceding states when modelling flood evolution.

\end{itemize}

The upper panel of Fig.~\ref{fig:visualization_forecasting} shows the geographic distribution of the four forecasting datasets for landslide, wildfire, and flood forecasting. These datasets span short- and long-horizon forecasting, observation- and simulation-derived dynamics, and single- versus multi-state temporal conditioning. They therefore provide complementary tests of how multimodal models integrate dynamic forcing and static attributes, represent hazard evolution across different spatial and temporal scales, and maintain predictive skill under different amounts of temporal context. The training data splits and model input modality configurations are described in Appendix B-2) and Appendix B-3), respectively.

\subsection{Evaluation Metrics}
For semantic segmentation and change detection in natural disaster monitoring, we report Precision, Recall, overall accuracy (OA), and \blue{mean intersection over union (mIoU)} to evaluate the identification and delineation of disaster-affected regions across landslide, wildfire, and flood tasks. Precision and Recall quantify prediction reliability and detection completeness, respectively, while OA measures overall pixel-wise accuracy and mIoU captures spatial agreement across classes. These metrics provide complementary assessments across natural hazard monitoring.

Let \(TP\), \(FP\), and \(FN\) denote the numbers of true-positive, false-positive, and false-negative pixels for the disaster-affected class, respectively. Precision measures the reliability of positive predictions:
\begin{equation}
\mathrm{Precision}=\frac{TP}{TP+FP}.
\label{eq3}
\end{equation}

Recall measures the proportion of disaster-affected pixels correctly identified:
\begin{equation}
\mathrm{Recall}=\frac{TP}{TP+FN}.
\label{eq4}
\end{equation}

OA measures the proportion of correctly classified pixels:
\begin{equation}
\mathrm{OA}=
\frac{\sum_{c=1}^{C}TP_c}{N},
\end{equation}
where \(C\) is the number of classes, \(TP_c\) denotes the number of correctly classified pixels for class \(c\), and \(N\) is the total number of pixels.

mIoU evaluates the average spatial overlap between predictions and ground-truth annotations across all classes:
\begin{equation}
\mathrm{mIoU}=
\frac{1}{C}
\sum_{c=1}^{C}
\frac{TP_c}{TP_c+FP_c+FN_c},
\label{eq6}
\end{equation}
where \(FP_c\) and \(FN_c\) denote the false-positive and false-negative pixels for class \(c\), respectively.


Natural hazard forecasting involves both continuous-state prediction and spatial event prediction, and we use complementary metrics according to the forecast target. For flood forecasting, root mean square error (RMSE) and mean absolute error (MAE) quantify errors in predicted water depth, while the critical success index (CSI) measures the spatial agreement of inundation above prescribed water-depth thresholds. For landslide forecasting, RMSE, MAE, and relative $L_2$ error are evaluated separately for flow depth and velocity, together with CSI at selected flow-depth thresholds. For wildfire forecasting, average precision (AP), Precision, Recall, F1, and IoU/CSI are computed for the active-fire class. Collectively, these metrics characterize absolute field errors, relative prediction errors, detection performance, and the spatial agreement of forecast hazard extents.

For continuous-state forecasts, let $\hat{\mathbf{y}}_{j}$ and $\mathbf{y}_{j}$ denote the predicted and reference fields of the $j$-th test sample, respectively, and let $n$ be the number of test samples and $M$ the number of evaluated elements in each field. The RMSE is defined as:
\begin{equation}
\mathrm{RMSE}(\mathbf{y},\hat{\mathbf{y}})
=
\sqrt{
\frac{1}{nM}
\sum_{j=1}^{n}
\left\|
\hat{\mathbf{y}}_{j}-\mathbf{y}_{j}
\right\|_2^2
},
\end{equation}
which emphasizes larger local deviations while retaining the physical unit of the predicted variable.

The MAE is defined as:
\begin{equation}
\mathrm{MAE}(\mathbf{y},\hat{\mathbf{y}})
=
\frac{1}{nM}
\sum_{j=1}^{n}
\left\|
\hat{\mathbf{y}}_{j}-\mathbf{y}_{j}
\right\|_1 ,
\end{equation}
providing a complementary measure that is less sensitive to large individual errors. For flood forecasting, RMSE and MAE are computed for water depth and reported in metres. For landslide forecasting, they are evaluated separately for flow depth $h$ and velocity $u$, with units of metres and metres per second, respectively.

For landslide forecasting, we additionally report the dimensionless relative $L_2$ error~\cite{li2024learning,xu2025physically},
\begin{equation}
\mathrm{Relative}L_2(\mathbf{y},\hat{\mathbf{y}})
=
\frac{1}{n}
\sum_{j=1}^{n}
\frac{
\left\|
\hat{\mathbf{y}}_{j}-\mathbf{y}_{j}
\right\|_2
}{
\left\|
\mathbf{y}_{j}
\right\|_2
},
\end{equation}
which normalizes the prediction error by the magnitude of the corresponding reference field and therefore complements the physically dimensional RMSE and MAE.

For spatial hazard extent, CSI is evaluated after thresholding the predicted and reference continuous fields at a prescribed threshold $\tau$. It follows the same IoU form defined in Eq.~\ref{eq6}, and therefore penalizes both false alarms and missed hazard cells while excluding true negatives. For FloodCastBench, CSI is evaluated at water-depth thresholds $\tau\in\{0.05,0.5\}$\,m; FloodSimBench uses $\tau\in\{0.01,0.05,0.1,0.5\}$\,m; and LandslideCast uses flow-depth thresholds $\tau\in\{0.5,5\}$\,m.

For wildfire forecasting, Precision and Recall follow the definitions in Eqs.~\ref{eq3} and~\ref{eq4}, and are evaluated for the active-fire class. AP summarizes prediction performance across the precision--recall curve and is defined as:
\begin{equation}
\mathrm{AP}
=
\sum_{k}
\left(
R_{k}-R_{k-1}
\right)P_{k},
\end{equation}
where $P_k$ and $R_k$ denote Precision and Recall at the $k$-th operating point on the precision--recall curve, respectively. AP summarizes performance across decision thresholds and is particularly informative for the class-imbalanced active-fire prediction task~\cite{davis2006relationship}.

The harmonic mean of Precision and Recall defines the F1 score:
\begin{equation}
\mathrm{F1}
=
2\,
\frac{
\mathrm{Precision}\times\mathrm{Recall}
}{
\mathrm{Precision}+\mathrm{Recall}
}.
\end{equation}
IoU/CSI for the active-fire class follows the class-wise IoU definition in Eq.~\ref{eq6}. In this binary setting, IoU and CSI are mathematically equivalent.

\providecolor{BestBlue}{RGB}{213,233,250}
\providecolor{SecondGreen}{RGB}{218,241,219}

\providecommand{\FCpair}[2]{}
\renewcommand{\FCpair}[2]{%
  \shortstack[c]{%
    #1\\[-0.8pt]
    {\scriptsize (#2)}%
  }%
}

\begin{table*}[!t]
\caption{\textcolor{black}{Landslide mapping performance on Landslide4Sense and LANDREF. Each entry is the mean (standard deviation) over three random seeds (42, 43, and 44), in percentage (\%), except trainable parameters (M). Blue bold and green indicate the best and second-best mean within each dataset and metric, respectively.}}
\label{tab:landslide}

\centering
\normalsize
\setlength{\tabcolsep}{2.0pt}
\renewcommand{\arraystretch}{1.15}

\resizebox{\textwidth}{!}{%
\begin{tabular}{l|l|c|c|cccccc|cccccc}
\toprule

\multirow{3}{*}{Family} &
\multirow{3}{*}{Model} &
\multirow{3}{*}{Encoder} &
\multirow{3}{*}{Params. (M)} &
\multicolumn{6}{c|}{Landslide4Sense} &
\multicolumn{6}{c}{LANDREF} \\

\cmidrule(lr){5-10}
\cmidrule(lr){11-16}

& & & &
\multicolumn{2}{c}{Precision} &
\multicolumn{2}{c}{Recall} &
\multirow{2}{*}{OA} &
\multirow{2}{*}{mIoU} &
\multicolumn{2}{c}{Precision} &
\multicolumn{2}{c}{Recall} &
\multirow{2}{*}{OA} &
\multirow{2}{*}{mIoU} \\

& & & &
C0 & C1 & C0 & C1 & & &
C0 & C1 & C0 & C1 & & \\

\midrule

\multirow{1}{*}{Gen. CNN} & U-Net & -- & 28.96 &
\FCpair{99.30}{0.06} &
\FCpair{62.96}{2.80} &
\FCpair{99.27}{0.12} &
\FCpair{63.89}{3.44} &
\FCpair{98.60}{0.06} &
\FCpair{72.45}{0.20} &
\FCpair{97.61}{0.38} &
\cellcolor{BestBlue}\FCpair{\textbf{97.11}}{1.21} &
\cellcolor{BestBlue}\FCpair{\textbf{99.66}}{0.15} &
\FCpair{82.32}{2.88} &
\FCpair{97.55}{0.28} &
\FCpair{88.80}{1.32} \\

\addlinespace[0.6mm]
\midrule

\multirow{6}{*}{Gen. Trans.} &
\multirow{6}{*}{SegFormer} &
MiT-B0 & 3.76 &
\cellcolor{BestBlue}\FCpair{\textbf{99.44}}{0.08} &
\FCpair{61.40}{2.61} &
\FCpair{99.13}{0.14} &
\cellcolor{BestBlue}\FCpair{\textbf{70.96}}{3.88} &
\FCpair{98.61}{0.06} &
\cellcolor{SecondGreen}\FCpair{73.77}{0.34} &
\FCpair{97.57}{1.16} &
\FCpair{91.93}{1.98} &
\FCpair{98.99}{0.35} &
\FCpair{82.10}{8.85} &
\FCpair{96.93}{0.83} &
\FCpair{86.50}{3.89} \\

& & MiT-B1 & 13.78 &
\FCpair{99.29}{0.15} &
\cellcolor{SecondGreen}\FCpair{67.47}{10.24} &
\FCpair{99.37}{0.35} &
\FCpair{62.96}{7.82} &
\cellcolor{SecondGreen}\FCpair{98.68}{0.19} &
\FCpair{73.03}{0.47} &
\FCpair{98.12}{0.79} &
\FCpair{91.52}{2.79} &
\FCpair{98.91}{0.31} &
\FCpair{86.29}{5.84} &
\FCpair{97.37}{0.98} &
\FCpair{88.56}{4.00} \\

& & MiT-B2 & 24.82 &
\FCpair{99.41}{0.08} &
\FCpair{60.86}{0.55} &
\FCpair{99.14}{0.04} &
\FCpair{69.08}{3.94} &
\FCpair{98.58}{0.04} &
\FCpair{73.19}{1.12} &
\FCpair{98.35}{0.66} &
\FCpair{83.50}{12.96} &
\FCpair{97.41}{2.32} &
\FCpair{88.21}{4.47} &
\FCpair{96.30}{2.59} &
\FCpair{85.72}{8.11} \\

& & MiT-B3 & 44.70 &
\FCpair{99.38}{0.03} &
\FCpair{63.28}{3.73} &
\FCpair{99.23}{0.14} &
\FCpair{67.74}{1.54} &
\FCpair{98.64}{0.11} &
\FCpair{73.59}{0.89} &
\FCpair{98.14}{1.11} &
\FCpair{87.55}{3.56} &
\FCpair{98.32}{0.38} &
\FCpair{86.49}{8.20} &
\FCpair{96.88}{1.32} &
\FCpair{86.90}{5.22} \\

& & MiT-B4 & 61.47 &
\cellcolor{BestBlue}\FCpair{\textbf{99.44}}{0.06} &
\FCpair{62.81}{5.94} &
\FCpair{99.18}{0.24} &
\cellcolor{SecondGreen}\FCpair{70.82}{3.14} &
\FCpair{98.64}{0.18} &
\cellcolor{BestBlue}\FCpair{\textbf{74.16}}{1.38} &
\FCpair{97.83}{0.98} &
\FCpair{85.00}{7.03} &
\FCpair{97.94}{0.96} &
\FCpair{84.29}{7.12} &
\FCpair{96.29}{1.70} &
\FCpair{84.83}{6.07} \\

& & MiT-B5 & 82.07 &
\FCpair{99.23}{0.04} &
\cellcolor{BestBlue}\FCpair{\textbf{74.23}}{1.82} &
\cellcolor{BestBlue}\FCpair{\textbf{99.60}}{0.04} &
\FCpair{59.80}{1.70} &
\cellcolor{BestBlue}\FCpair{\textbf{98.85}}{0.02} &
\cellcolor{BestBlue}\FCpair{\textbf{74.16}}{0.21} &
\FCpair{98.09}{1.14} &
\FCpair{83.48}{8.79} &
\FCpair{97.63}{1.29} &
\FCpair{86.28}{8.14} &
\FCpair{96.25}{2.12} &
\FCpair{85.06}{7.31} \\

\addlinespace[0.6mm]
\midrule

\multirow{6}{*}{Gen. Vision FM} &
\multirow{4}{*}{SAM2} &
Hiera-B+ & 69.92 &
\FCpair{99.31}{0.07} &
\FCpair{57.59}{1.68} &
\FCpair{99.09}{0.11} &
\FCpair{64.13}{3.44} &
\FCpair{98.43}{0.04} &
\FCpair{70.95}{0.31} &
\FCpair{98.39}{0.20} &
\FCpair{81.30}{16.11} &
\FCpair{96.75}{3.41} &
\FCpair{88.59}{1.16} &
\FCpair{95.75}{3.09} &
\FCpair{84.39}{8.58} \\

& & Hiera-S & 34.93 &
\FCpair{99.29}{0.05} &
\FCpair{60.15}{3.34} &
\FCpair{99.19}{0.14} &
\FCpair{63.33}{2.68} &
\FCpair{98.51}{0.09} &
\FCpair{71.50}{0.26} &
\FCpair{97.57}{0.24} &
\FCpair{93.66}{1.53} &
\FCpair{99.23}{0.21} &
\FCpair{82.10}{1.82} &
\FCpair{97.15}{0.13} &
\FCpair{87.29}{0.59} \\

& & Hiera-L & 215.74 &
\FCpair{99.30}{0.09} &
\FCpair{57.45}{4.35} &
\FCpair{99.07}{0.23} &
\FCpair{63.73}{4.81} &
\FCpair{98.41}{0.14} &
\FCpair{70.73}{0.59} &
\cellcolor{BestBlue}\FCpair{\textbf{98.54}}{0.26} &
\FCpair{88.85}{8.57} &
\FCpair{98.35}{1.46} &
\cellcolor{BestBlue}\FCpair{\textbf{89.41}}{1.99} &
\FCpair{97.26}{1.16} &
\FCpair{88.59}{3.91} \\

& & Hiera-T & 28.62 &
\FCpair{99.26}{0.11} &
\FCpair{58.96}{1.85} &
\FCpair{99.17}{0.14} &
\FCpair{61.53}{5.93} &
\FCpair{98.46}{0.03} &
\FCpair{70.69}{1.07} &
\FCpair{98.45}{0.12} &
\FCpair{88.10}{11.54} &
\FCpair{98.18}{1.98} &
\FCpair{88.84}{0.69} &
\FCpair{97.04}{1.82} &
\FCpair{88.00}{5.96} \\

& \multirow{2}{*}{DINOv3} &
ViT-B16 & 121.27 &
\FCpair{99.22}{0.10} &
\FCpair{65.01}{5.13} &
\FCpair{99.37}{0.18} &
\FCpair{59.33}{5.08} &
\FCpair{98.61}{0.08} &
\FCpair{71.64}{0.42} &
\FCpair{98.47}{0.08} &
\FCpair{88.11}{1.90} &
\FCpair{98.34}{0.30} &
\FCpair{88.91}{0.65} &
\FCpair{97.19}{0.29} &
\FCpair{88.12}{1.02} \\

& & ViT-L16 & 350.88 &
\FCpair{99.37}{0.13} &
\FCpair{55.10}{7.36} &
\FCpair{98.89}{0.47} &
\FCpair{67.44}{6.97} &
\FCpair{98.30}{0.33} &
\FCpair{70.62}{1.26} &
\FCpair{98.30}{0.24} &
\FCpair{80.48}{15.38} &
\FCpair{96.63}{3.26} &
\FCpair{87.94}{1.78} &
\FCpair{95.58}{2.85} &
\FCpair{83.66}{7.80} \\

\addlinespace[0.6mm]
\midrule

\multirow{11}{*}{Native EO FM} &
Prithvi-EO-2.0 & ViT-L & 350.83 &
\FCpair{99.24}{0.15} &
\FCpair{58.78}{9.28} &
\FCpair{99.12}{0.46} &
\FCpair{60.47}{7.64} &
\FCpair{98.39}{0.31} &
\FCpair{70.02}{1.09} &
\FCpair{97.18}{0.12} &
\FCpair{75.55}{1.82} &
\FCpair{96.42}{0.36} &
\FCpair{79.76}{0.89} &
\FCpair{94.40}{0.32} &
\FCpair{78.60}{0.88} \\

& SatMAE & Base-P16 & 122.17 &
\FCpair{99.38}{0.14} &
\FCpair{55.69}{5.15} &
\FCpair{98.94}{0.34} &
\FCpair{67.75}{7.32} &
\FCpair{98.34}{0.21} &
\FCpair{70.97}{0.70} &
\FCpair{97.55}{0.14} &
\FCpair{78.87}{13.26} &
\FCpair{96.65}{2.68} &
\FCpair{82.43}{0.67} &
\FCpair{94.93}{2.40} &
\FCpair{80.88}{6.34} \\

& SpectralGPT & -- & 94.32 &
\FCpair{99.28}{0.03} &
\FCpair{61.77}{3.79} &
\FCpair{99.25}{0.14} &
\FCpair{62.60}{1.70} &
\FCpair{98.55}{0.10} &
\FCpair{71.79}{0.68} &
\FCpair{97.17}{0.74} &
\FCpair{59.40}{0.83} &
\FCpair{92.39}{0.66} &
\FCpair{80.49}{5.35} &
\FCpair{90.94}{0.25} &
\FCpair{70.91}{1.10} \\

& DOFA+ & Base-E150 & 130.22 &
\FCpair{99.05}{0.11} &
\FCpair{63.83}{2.14} &
\FCpair{99.45}{0.09} &
\FCpair{50.21}{5.83} &
\FCpair{98.52}{0.06} &
\FCpair{68.76}{1.70} &
\FCpair{97.09}{0.88} &
\FCpair{89.98}{1.24} &
\FCpair{98.78}{0.26} &
\FCpair{78.51}{6.76} &
\FCpair{96.32}{0.60} &
\FCpair{84.01}{2.83} \\

& AnySat & Base & 96.77 &
\cellcolor{SecondGreen}\FCpair{99.43}{0.10} &
\FCpair{44.81}{4.88} &
\FCpair{98.29}{0.43} &
\FCpair{70.68}{5.23} &
\FCpair{97.76}{0.32} &
\FCpair{67.63}{1.05} &
\FCpair{95.88}{0.58} &
\FCpair{85.53}{0.73} &
\FCpair{98.38}{0.06} &
\FCpair{69.40}{4.56} &
\FCpair{94.86}{0.53} &
\FCpair{78.25}{2.26} \\

& SkySense\texttt{++} & -- & 707.84 &
\FCpair{99.37}{0.17} &
\FCpair{63.73}{8.07} &
\FCpair{99.22}{0.33} &
\FCpair{67.38}{9.20} &
\FCpair{98.62}{0.15} &
\FCpair{73.24}{0.50} &
\cellcolor{SecondGreen}\FCpair{98.51}{0.31} &
\FCpair{87.48}{10.77} &
\FCpair{98.08}{1.89} &
\cellcolor{SecondGreen}\FCpair{89.31}{2.25} &
\FCpair{97.01}{1.66} &
\FCpair{87.86}{5.37} \\

& TerraMind & V1-Base & 116.43 &
\FCpair{99.34}{0.04} &
\FCpair{58.85}{3.18} &
\FCpair{99.11}{0.14} &
\FCpair{65.62}{2.33} &
\FCpair{98.48}{0.11} &
\FCpair{71.68}{0.64} &
\FCpair{98.11}{0.19} &
\FCpair{82.03}{14.37} &
\FCpair{97.05}{2.89} &
\FCpair{86.49}{1.15} &
\FCpair{95.77}{2.59} &
\FCpair{83.95}{7.32} \\

& Galileo & Nano & 17.65 &
\FCpair{99.32}{0.05} &
\FCpair{54.71}{2.65} &
\FCpair{98.96}{0.14} &
\FCpair{64.92}{2.52} &
\FCpair{98.32}{0.10} &
\FCpair{70.23}{0.48} &
\FCpair{98.09}{0.20} &
\cellcolor{SecondGreen}\FCpair{93.68}{0.55} &
\FCpair{99.20}{0.09} &
\FCpair{86.05}{1.46} &
\cellcolor{SecondGreen}\FCpair{97.60}{0.14} &
\cellcolor{SecondGreen}\FCpair{89.32}{0.63} \\

& Clay & Large & 337.40 &
\FCpair{98.96}{0.05} &
\FCpair{61.80}{1.93} &
\cellcolor{SecondGreen}\FCpair{99.46}{0.06} &
\FCpair{45.62}{2.71} &
\FCpair{98.44}{0.04} &
\FCpair{66.99}{0.79} &
\FCpair{96.84}{0.26} &
\FCpair{76.89}{4.43} &
\FCpair{96.77}{0.78} &
\FCpair{77.13}{1.85} &
\FCpair{94.38}{0.83} &
\FCpair{78.22}{2.35} \\

& OlmoEarth & Nano & 10.37 &
\FCpair{99.11}{0.24} &
\FCpair{57.55}{5.13} &
\FCpair{99.21}{0.32} &
\FCpair{53.62}{12.96} &
\FCpair{98.35}{0.08} &
\FCpair{67.95}{2.59} &
\FCpair{98.13}{0.26} &
\FCpair{81.06}{6.65} &
\FCpair{97.11}{1.36} &
\FCpair{86.58}{2.03} &
\FCpair{95.83}{0.97} &
\FCpair{83.60}{2.62} \\

& SatlasPretrain & Tiny & 29.73 &
\FCpair{98.97}{0.30} &
\FCpair{56.04}{6.28} &
\FCpair{99.24}{0.45} &
\FCpair{46.17}{16.23} &
\FCpair{98.25}{0.14} &
\FCpair{65.37}{2.97} &
\FCpair{97.71}{0.71} &
\FCpair{86.54}{2.36} &
\FCpair{98.20}{0.38} &
\FCpair{83.38}{5.30} &
\FCpair{96.40}{0.66} &
\FCpair{84.90}{2.68} \\

\addlinespace[0.6mm]
\midrule

\multirow{4}{*}{Bi-temporal CD} &
SiamCRNN & -- & 73.36 &
-- & -- & -- & -- & -- & -- &
\FCpair{96.72}{0.46} &
\FCpair{82.85}{1.79} &
\FCpair{97.82}{0.36} &
\FCpair{75.99}{3.52} &
\FCpair{95.16}{0.26} &
\FCpair{80.21}{1.23} \\

& DSIFN & -- & 50.73 &
-- & -- & -- & -- & -- & -- &
\FCpair{90.07}{0.48} &
\FCpair{85.86}{6.99} &
\cellcolor{SecondGreen}\FCpair{99.55}{0.19} &
\FCpair{20.59}{4.20} &
\FCpair{89.96}{0.64} &
\FCpair{54.84}{2.43} \\

& BIT-CD & -- & 51.95 &
-- & -- & -- & -- & -- & -- &
\FCpair{97.10}{0.44} &
\FCpair{80.13}{5.68} &
\FCpair{97.22}{1.13} &
\FCpair{78.96}{3.49} &
\FCpair{95.00}{0.66} &
\FCpair{80.15}{1.55} \\

& ChangeMamba & -- & 60.04 &
-- & -- & -- & -- & -- & -- &
\FCpair{98.32}{0.12} &
\FCpair{92.38}{0.61} &
\FCpair{99.00}{0.09} &
\FCpair{87.74}{0.87} &
\cellcolor{BestBlue}\FCpair{\textbf{97.63}}{0.10} &
\cellcolor{BestBlue}\FCpair{\textbf{89.58}}{0.41} \\

\bottomrule
\end{tabular}%
}
\end{table*}

\providecolor{BestBlue}{RGB}{213,233,250}
\providecolor{SecondGreen}{RGB}{218,241,219}
\providecommand{\FCpair}[2]{%
  \ensuremath{\vcenter{\hbox{%
    \shortstack[c]{{\large #1}\\[-1pt]{\small (#2)}}%
  }}}%
}
\begin{table*}[!t]
\caption{\textcolor{black}{Performance comparison for wildfire mapping on FLOGA and S2-WCD. Results are reported as mean (sample standard deviation) over three random seeds (42, 43, and 44), in percentage (\%), except for trainable parameters, reported in millions (M). The best and second-best mean values in each metric column are highlighted in light blue and bold, and light green, respectively. Rankings are computed independently for each dataset.}}
\label{tab:wildfire}
\centering
\scriptsize
\setlength{\tabcolsep}{1.45pt}
\renewcommand{\arraystretch}{0.98}
\resizebox{\textwidth}{!}{%
\begin{tabular}{l|l|c|c|cccccc|cccccc}
\toprule
\multirow{3}{*}{Family} & \multirow{3}{*}{Model} & \multirow{3}{*}{Encoder} & \multirow{3}{*}{Params. (M)} & \multicolumn{6}{c|}{FLOGA} & \multicolumn{6}{c}{S2-WCD} \\
\cmidrule(lr){5-10}\cmidrule(lr){11-16}
& & & & \multicolumn{2}{c}{Precision} & \multicolumn{2}{c}{Recall} & \multirow{2}{*}{OA} & \multirow{2}{*}{mIoU} & \multicolumn{2}{c}{Precision} & \multicolumn{2}{c}{Recall} & \multirow{2}{*}{OA} & \multirow{2}{*}{mIoU} \\
& & & & C0 & C1 & C0 & C1 & & & C0 & C1 & C0 & C1 & & \\
\midrule
\multirow{1}{*}{Gen. CNN} & U-Net & -- & 28.96 & \FCpair{99.72}{0.14} & \FCpair{90.03}{3.39} & \FCpair{99.67}{0.13} & \FCpair{91.20}{4.14} & \FCpair{99.41}{0.09} & \FCpair{91.06}{1.37} & \FCpair{98.21}{0.21} & \FCpair{88.99}{1.46} & \FCpair{94.41}{0.86} & \FCpair{96.33}{0.47} & \cellcolor{SecondGreen}\FCpair{95.02}{0.44} & \FCpair{89.44}{0.83} \\
\addlinespace[0.6mm]
\midrule
\multirow{6}{*}{Gen. Trans.} & \multirow{6}{*}{SegFormer} & MiT-B0 & 3.74 & \FCpair{99.65}{0.07} & \FCpair{87.23}{1.03} & \FCpair{99.59}{0.03} & \FCpair{88.91}{2.28} & \FCpair{99.26}{0.10} & \FCpair{88.96}{1.32} & \FCpair{97.21}{0.50} & \FCpair{88.68}{1.84} & \FCpair{94.35}{1.08} & \FCpair{94.21}{1.15} & \FCpair{94.31}{0.38} & \FCpair{87.96}{0.66} \\
 &  & MiT-B1 & 13.73 & \FCpair{99.69}{0.03} & \FCpair{88.96}{0.93} & \FCpair{99.65}{0.03} & \FCpair{90.40}{0.91} & \FCpair{99.36}{0.06} & \FCpair{90.31}{0.77} & \FCpair{96.22}{1.10} & \FCpair{87.30}{1.27} & \FCpair{93.72}{0.72} & \FCpair{92.10}{2.40} & \FCpair{93.21}{0.86} & \FCpair{85.81}{1.71} \\
 &  & MiT-B2 & 24.77 & \FCpair{99.71}{0.08} & \FCpair{89.62}{0.87} & \FCpair{99.67}{0.04} & \FCpair{90.79}{2.70} & \FCpair{99.39}{0.05} & \FCpair{90.75}{0.82} & \FCpair{96.08}{0.57} & \FCpair{90.31}{1.45} & \FCpair{95.38}{0.82} & \FCpair{91.68}{1.34} & \FCpair{94.20}{0.19} & \FCpair{87.62}{0.33} \\
 &  & MiT-B3 & 44.65 & \FCpair{99.69}{0.08} & \FCpair{88.95}{0.55} & \FCpair{99.65}{0.03} & \FCpair{90.09}{2.26} & \FCpair{99.35}{0.05} & \FCpair{90.17}{0.72} & \FCpair{95.11}{0.71} & \cellcolor{BestBlue}\FCpair{\textbf{91.48}}{0.71} & \cellcolor{SecondGreen}\FCpair{96.11}{0.29} & \FCpair{89.43}{1.60} & \FCpair{93.98}{0.67} & \FCpair{87.07}{1.37} \\
 &  & MiT-B4 & 61.42 & \FCpair{99.67}{0.03} & \FCpair{89.17}{1.02} & \FCpair{99.66}{0.03} & \FCpair{89.51}{0.79} & \FCpair{99.34}{0.06} & \FCpair{90.04}{0.75} & \FCpair{95.38}{0.45} & \FCpair{90.83}{1.65} & \FCpair{95.73}{0.88} & \FCpair{90.08}{1.08} & \FCpair{93.93}{0.43} & \FCpair{87.02}{0.81} \\
 &  & MiT-B5 & 82.02 & \FCpair{99.69}{0.07} & \FCpair{88.11}{1.03} & \FCpair{99.61}{0.03} & \FCpair{90.17}{2.03} & \FCpair{99.33}{0.09} & \FCpair{89.85}{1.22} & \FCpair{96.18}{0.10} & \FCpair{91.19}{0.58} & \FCpair{95.85}{0.31} & \FCpair{91.87}{0.23} & \FCpair{94.58}{0.16} & \FCpair{88.35}{0.31} \\
\addlinespace[0.6mm]
\midrule
\multirow{6}{*}{Gen. Vision FM} & \multirow{4}{*}{SAM2} & Hiera-B+ & 69.83 & \FCpair{99.69}{0.01} & \FCpair{89.41}{0.81} & \FCpair{99.66}{0.03} & \FCpair{90.16}{0.42} & \FCpair{99.37}{0.02} & \FCpair{90.41}{0.18} & \FCpair{98.29}{0.09} & \FCpair{88.25}{0.23} & \FCpair{93.99}{0.14} & \FCpair{96.51}{0.20} & \FCpair{94.79}{0.12} & \FCpair{89.00}{0.22} \\
 &  & Hiera-S & 34.86 & \FCpair{99.72}{0.05} & \FCpair{84.24}{4.85} & \FCpair{99.45}{0.21} & \FCpair{91.19}{1.36} & \FCpair{99.20}{0.17} & \FCpair{88.50}{1.71} & \FCpair{98.41}{0.15} & \FCpair{87.63}{0.56} & \FCpair{93.60}{0.35} & \FCpair{96.77}{0.34} & \FCpair{94.61}{0.14} & \FCpair{88.67}{0.25} \\
 &  & Hiera-L & 215.63 & \FCpair{99.71}{0.01} & \FCpair{85.73}{0.89} & \FCpair{99.52}{0.04} & \FCpair{90.90}{0.39} & \FCpair{99.25}{0.03} & \FCpair{89.09}{0.28} & \FCpair{98.61}{0.16} & \FCpair{86.61}{0.44} & \FCpair{92.97}{0.29} & \FCpair{97.20}{0.34} & \FCpair{94.32}{0.10} & \FCpair{88.14}{0.17} \\
 &  & Hiera-T & 28.54 & \FCpair{99.72}{0.02} & \FCpair{83.88}{4.44} & \FCpair{99.44}{0.19} & \FCpair{91.21}{0.60} & \FCpair{99.19}{0.17} & \FCpair{88.37}{1.86} & \FCpair{98.09}{0.33} & \FCpair{87.84}{0.93} & \FCpair{93.76}{0.58} & \FCpair{96.10}{0.71} & \FCpair{94.51}{0.17} & \FCpair{88.44}{0.30} \\
 & \multirow{2}{*}{DINOv3} & ViT-B16 & 118.13 & \cellcolor{SecondGreen}\FCpair{99.73}{0.03} & \FCpair{85.79}{2.79} & \FCpair{99.52}{0.11} & \FCpair{91.51}{1.03} & \FCpair{99.27}{0.11} & \FCpair{89.35}{1.20} & \FCpair{98.44}{0.13} & \FCpair{86.65}{1.38} & \FCpair{93.01}{0.82} & \FCpair{96.85}{0.26} & \FCpair{94.23}{0.60} & \FCpair{87.97}{1.14} \\
 &  & ViT-L16 & 346.69 & \cellcolor{SecondGreen}\FCpair{99.73}{0.01} & \FCpair{87.22}{3.18} & \FCpair{99.57}{0.12} & \FCpair{91.47}{0.36} & \FCpair{99.33}{0.13} & \FCpair{89.72}{1.37} & \FCpair{98.63}{0.18} & \FCpair{86.62}{0.25} & \FCpair{92.97}{0.17} & \FCpair{97.25}{0.37} & \FCpair{94.33}{0.09} & \FCpair{88.16}{0.16} \\
\addlinespace[0.6mm]
\midrule
\multirow{11}{*}{Native EO FM} & Prithvi-EO-2.0 & 300M & 346.63 & \FCpair{99.68}{0.06} & \FCpair{85.01}{2.06} & \FCpair{99.49}{0.09} & \FCpair{89.88}{1.93} & \FCpair{99.20}{0.04} & \FCpair{88.36}{0.29} & \FCpair{98.15}{0.24} & \FCpair{87.47}{0.76} & \FCpair{93.54}{0.47} & \FCpair{96.24}{0.51} & \FCpair{94.40}{0.20} & \FCpair{88.25}{0.37} \\
 & SatMAE & Base-P16 & 119.03 & \FCpair{99.63}{0.11} & \FCpair{88.11}{1.79} & \FCpair{99.62}{0.08} & \FCpair{88.48}{3.36} & \FCpair{99.28}{0.05} & \FCpair{89.12}{0.90} & \FCpair{97.89}{0.41} & \FCpair{88.44}{1.17} & \FCpair{94.14}{0.73} & \FCpair{95.65}{0.88} & \FCpair{94.62}{0.26} & \FCpair{88.64}{0.46} \\
 & SpectralGPT & -- & 94.32 & \FCpair{99.52}{0.02} & \FCpair{81.46}{2.39} & \FCpair{99.38}{0.09} & \FCpair{84.95}{0.53} & \FCpair{98.94}{0.09} & \FCpair{85.04}{0.97} & \FCpair{97.19}{0.70} & \FCpair{77.60}{2.99} & \FCpair{87.15}{2.43} & \FCpair{94.57}{1.51} & \FCpair{89.51}{1.18} & \FCpair{79.61}{1.81} \\
 & DOFA+ & Base-E150 & 130.22 & \FCpair{99.47}{0.03} & \FCpair{75.26}{5.08} & \FCpair{99.12}{0.25} & \FCpair{83.27}{0.78} & \FCpair{98.63}{0.23} & \FCpair{81.96}{1.91} & \FCpair{96.75}{0.99} & \FCpair{79.32}{3.48} & \FCpair{88.47}{2.72} & \FCpair{93.51}{2.02} & \FCpair{90.10}{1.16} & \FCpair{80.52}{1.78} \\
 & AnySat & Base & 97.08 & \FCpair{99.52}{0.03} & \FCpair{76.49}{1.71} & \FCpair{99.18}{0.08} & \FCpair{84.87}{0.88} & \FCpair{98.73}{0.07} & \FCpair{83.00}{0.68} & \FCpair{94.27}{0.31} & \FCpair{73.60}{2.29} & \FCpair{85.02}{1.83} & \FCpair{88.96}{0.80} & \FCpair{86.28}{1.05} & \FCpair{74.13}{1.55} \\
 & SkySense\texttt{++} & -- & 707.75 & \FCpair{99.71}{0.03} & \FCpair{79.98}{8.87} & \FCpair{99.25}{0.42} & \FCpair{91.00}{0.98} & \FCpair{99.00}{0.44} & \FCpair{86.56}{4.32} & \FCpair{98.09}{0.18} & \FCpair{88.35}{0.23} & \FCpair{94.80}{1.15} & \FCpair{95.36}{1.29} & \FCpair{94.71}{0.10} & \FCpair{88.83}{0.19} \\
 & TerraMind & V1-Base & 116.43 & \FCpair{99.70}{0.02} & \FCpair{88.80}{0.44} & \FCpair{99.64}{0.02} & \FCpair{90.52}{0.63} & \FCpair{99.36}{0.02} & \FCpair{90.29}{0.27} & \FCpair{98.13}{0.14} & \FCpair{87.24}{0.39} & \FCpair{93.41}{0.23} & \FCpair{96.18}{0.30} & \FCpair{94.30}{0.17} & \FCpair{88.05}{0.32} \\
 & Galileo & Nano & 17.65 & \FCpair{99.66}{0.08} & \FCpair{72.23}{11.85} & \FCpair{98.83}{0.64} & \FCpair{89.46}{2.75} & \FCpair{98.55}{0.53} & \FCpair{82.34}{4.40} & \FCpair{91.00}{3.17} & \cellcolor{SecondGreen}\FCpair{91.21}{3.12} & \cellcolor{BestBlue}\FCpair{\textbf{96.29}}{1.82} & \FCpair{79.37}{8.25} & \FCpair{90.90}{1.49} & \FCpair{80.64}{3.38} \\
 & Clay & Large & 337.40 & \FCpair{99.36}{0.06} & \FCpair{74.63}{5.67} & \FCpair{99.13}{0.27} & \FCpair{79.75}{1.87} & \FCpair{98.53}{0.21} & \FCpair{80.55}{1.58} & \FCpair{96.95}{0.44} & \FCpair{78.64}{2.55} & \FCpair{88.00}{1.84} & \FCpair{94.07}{0.93} & \FCpair{89.93}{1.12} & \FCpair{80.26}{1.85} \\
 & OlmoEarth & Nano & 10.37 & \FCpair{99.37}{0.09} & \FCpair{73.67}{8.90} & \FCpair{99.06}{0.40} & \FCpair{80.06}{2.68} & \FCpair{98.48}{0.42} & \FCpair{80.34}{3.70} & \FCpair{97.07}{0.57} & \FCpair{72.49}{0.82} & \FCpair{83.19}{0.81} & \FCpair{94.63}{1.13} & \FCpair{86.83}{0.40} & \FCpair{75.38}{0.61} \\
 & SatlasPretrain & Tiny & 29.73 & \FCpair{99.62}{0.11} & \FCpair{86.99}{4.47} & \FCpair{99.57}{0.18} & \FCpair{88.16}{3.47} & \FCpair{99.23}{0.13} & \FCpair{88.48}{1.45} & \FCpair{98.53}{0.16} & \FCpair{85.56}{0.22} & \FCpair{92.33}{0.12} & \FCpair{97.05}{0.32} & \FCpair{93.84}{0.17} & \FCpair{87.23}{0.33} \\
\addlinespace[0.6mm]
\midrule
\multirow{5}{*}{Bi-temporal CD} & SiamCRNN & -- & 73.31 & \FCpair{99.67}{0.03} & \cellcolor{BestBlue}\FCpair{\textbf{92.24}}{1.06} & \cellcolor{BestBlue}\FCpair{\textbf{99.76}}{0.03} & \FCpair{89.41}{1.04} & \FCpair{99.44}{0.01} & \FCpair{91.29}{0.14} & \cellcolor{SecondGreen}\FCpair{98.67}{0.10} & \FCpair{88.54}{0.90} & \FCpair{94.10}{0.53} & \cellcolor{SecondGreen}\FCpair{97.29}{0.22} & \cellcolor{BestBlue}\FCpair{\textbf{95.11}}{0.30} & \cellcolor{BestBlue}\FCpair{\textbf{89.66}}{0.57} \\
 & DSIFN & -- & 50.72 & \FCpair{99.53}{0.08} & \FCpair{91.33}{1.99} & \cellcolor{SecondGreen}\FCpair{99.74}{0.07} & \FCpair{85.22}{2.54} & \FCpair{99.30}{0.02} & \FCpair{89.03}{0.42} & \FCpair{98.18}{0.64} & \FCpair{82.23}{5.69} & \FCpair{90.03}{4.12} & \FCpair{96.39}{1.41} & \FCpair{92.06}{2.36} & \FCpair{84.10}{3.97} \\
 & BIT-CD & -- & 51.89 & \FCpair{99.58}{0.07} & \FCpair{81.97}{3.12} & \FCpair{99.39}{0.15} & \FCpair{86.80}{2.00} & \FCpair{99.01}{0.08} & \FCpair{85.89}{0.68} & \FCpair{98.50}{0.06} & \FCpair{81.74}{2.74} & \FCpair{89.81}{1.90} & \FCpair{97.08}{0.18} & \FCpair{92.12}{1.24} & \FCpair{84.18}{2.15} \\
 & ChangeMamba & -- & 60.03 & \cellcolor{SecondGreen}\FCpair{99.73}{0.06} & \cellcolor{SecondGreen}\FCpair{91.82}{1.09} & \cellcolor{SecondGreen}\FCpair{99.74}{0.04} & \cellcolor{SecondGreen}\FCpair{91.56}{1.64} & \cellcolor{BestBlue}\FCpair{\textbf{99.49}}{0.01} & \cellcolor{BestBlue}\FCpair{\textbf{92.05}}{0.27} & \FCpair{98.25}{0.28} & \FCpair{89.16}{1.00} & \FCpair{94.50}{0.61} & \FCpair{96.40}{0.61} & \cellcolor{BestBlue}\FCpair{\textbf{95.11}}{0.22} & \cellcolor{SecondGreen}\FCpair{89.61}{0.40} \\
 & ChangeOS & -- & 33.07 & \cellcolor{BestBlue}\FCpair{\textbf{99.74}}{0.02} & \FCpair{90.49}{0.59} & \FCpair{99.70}{0.02} & \cellcolor{BestBlue}\FCpair{\textbf{91.91}}{0.83} & \cellcolor{SecondGreen}\FCpair{99.46}{0.02} & \cellcolor{SecondGreen}\FCpair{91.62}{0.33} & \cellcolor{BestBlue}\FCpair{\textbf{99.36}}{0.28} & \FCpair{76.85}{3.11} & \FCpair{86.00}{2.44} & \cellcolor{BestBlue}\FCpair{\textbf{98.81}}{0.56} & \FCpair{90.08}{1.52} & \FCpair{80.82}{2.52} \\
\bottomrule
\end{tabular}%
}
\end{table*}

\subsection{Benchmark Models}
\subsubsection{Benchmark Models for Natural Hazard Monitoring}
To systematically compare methodological paradigms for multimodal disaster mapping, we evaluate a suite of 20 representative models under a unified training and evaluation protocol. Based on their modelling scope and pretraining paradigm, the models are grouped into three categories: task-specific baselines, general-purpose vision foundation models, and EO-specific pretrained and foundation models.

The first category comprises task-specific baselines, including U-Net~\cite{ronneberger2015u} and SegFormer~\cite{xie2021segformer} for semantic segmentation, and SiamCRNN~\cite{chen2020siamcrnn}, DSIFN~\cite{zhang2020dsifn}, BIT-CD~\cite{chen2022bit}, ChangeMamba~\cite{chen2024changemamba}, and ChangeOS~\cite{zheng2021changeos} for bi-temporal change detection. These models represent two complementary paradigms in disaster mapping: spatial semantic segmentation and explicit temporal change modelling. Semantic segmentation characterizes disaster-affected regions at a given observation time, whereas change detection identifies event-induced transitions by comparing pre- and post-event observations~\cite{singh1989digital,hussain2013change}.

The second category comprises general-purpose vision foundation models, represented by SAM2~\cite{ravi2025sam2} and
DINOv3~\cite{simeoni2025dinov3}. The SAM family provides promptable, category-agnostic segmentation priors learned from large-scale mask supervision~\cite{kirillov2023segment}, whereas the DINO family learns transferable semantic representations through large-scale self-supervised learning~\cite{oquab2024dinov2}. These models allow us to evaluate how effectively visual priors learned primarily outside the EO domain transfer to disaster mapping and to assess the effects of domain shift.

The third category comprises EO-specific pretrained and foundation models, including Prithvi-EO-2.0~\cite{szwarcman2026prithvi}, SatMAE~\cite{cong2022satmae}, SpectralGPT~\cite{hong2024spectralgpt}, DOFA+~\cite{xiong2024dofa}, AnySat~\cite{astruc2025anysat}, SkySense++~\cite{wu2025semantic}, TerraMind~\cite{jakubik2025terramind}, Galileo~\cite{tseng2025galileo}, Clay~\cite{clay2024foundation}, OlmoEarth~\cite{herzog2026olmoearth}, and SatlasPretrain~\cite{bastani2023satlaspretrain}. These models span diverse EO representation-learning paradigms, including spatial--spectral modelling~\cite{hong2024spectralgpt}, temporal and spatiotemporal learning~\cite{cong2022satmae,szwarcman2026prithvi}, multi-sensor and multimodal learning~\cite{astruc2025anysat,tseng2025galileo}, dynamic spectral and sensor adaptation~\cite{xiong2024dofa}, and generative cross-modal learning~\cite{jakubik2025terramind}.

Together, these 20 models span a broad methodological spectrum from task-specific architectures to general-purpose and EO-native foundation models, enabling systematic comparison of pretraining strategies, modality-modelling capabilities, and generalization across sensors, geographic regions, and disaster types. Detailed specifications of the model configurations are provided in Appendix A-4), while pretraining data provenance and potential contamination are systematically examined in Appendix A-5).

\subsubsection{Benchmark Models for Natural Hazard Forecasting}

To systematically compare methodological paradigms for multimodal natural hazard forecasting, we evaluate 11 representative models across flood, landslide, and wildfire tasks under a unified benchmark protocol. The models are grouped into four categories: task-specific models, neural operators, spatiotemporal Transformers, and foundation models, with the latter further divided into simulation-based PDE foundation models and observation-based foundation models. Task-specific models, neural operators, and spatiotemporal Transformers are trained from random initialization (Scratch), whereas foundation models are initialized from pretrained checkpoints and fully fine-tuned on each downstream forecasting task. \blue{We refer to this setting as pretraining followed by fine-tuning (PT-FT).}

The task-specific group includes U-Net~\cite{ronneberger2015u}, ConvLSTM~\cite{shi2015convlstm}, and U-TAE~\cite{garnot2021utae}. U-Net provides a convolutional encoder--decoder baseline for spatial prediction; ConvLSTM captures local spatiotemporal evolution through recurrent convolutional states, and U-TAE combines multiscale spatial encoding with temporal attention for multi-temporal wildfire observations. Together, they provide strong task-oriented references for assessing the benefits of more general modelling paradigms.

The neural-operator category is represented by FNO~\cite{li2021fno}, which learns mappings between physical fields through Fourier-space operator layers. By approximating the evolution operator of a dynamical system, FNO provides a common baseline for modelling flood, landslide, and wildfire dynamics beyond conventional finite-dimensional prediction architectures.

The spatiotemporal Transformer category is represented by EarthFormer~\cite{gao2022earthformer}. Its cuboid-attention mechanism captures long-range dependencies across space and time, providing a complementary approach to convolutional and recurrent models for forecasting evolving hazard fields.

The foundation model category includes both simulation- and observation-pretrained models. PDE-Transformer~\cite{holzschuh2025pdetransformer}, DPOT~\cite{hao2024dpot}, Poseidon~\cite{herde2024poseidon}, and GPhyT~\cite{wiesner2026gphyt} form the PDE foundation model group, learning transferable representations of physical dynamics from heterogeneous numerical trajectories through multi-PDE, denoising-operator, lead-time-conditioned, or multiphysics pretraining. Observation-based foundation models are represented by VideoMAEv2~\cite{wang2023videomae,li2026videomae_wildfire} and Prithvi-EO-2.0~\cite{szwarcman2026prithvi}, which provide pretrained spatiotemporal representations from natural-video and multitemporal Earth-observation data, respectively.

Together, these 11 models span task-specific, operator-based, spatiotemporal, and foundation-model paradigms. Across flood, landslide, and wildfire forecasting, the benchmark evaluates model performance under diverse spatial scales, forecast horizons, temporal contexts, and multimodal inputs. Detailed model configurations are presented in Appendix B-4), while pretraining data provenance and potential contamination are comprehensively assessed in Appendix B-5).

\providecolor{BestBlue}{RGB}{213,233,250}
\providecolor{SecondGreen}{RGB}{218,241,219}
\providecommand{\FCpair}[2]{%
  \ensuremath{\vcenter{\hbox{%
    \shortstack[c]{%
      {\fontsize{7.0}{8.0}\selectfont #1}\\[-0.7pt]
      {\fontsize{6.0}{7.0}\selectfont (#2)}%
    }%
  }}}%
}
\begin{table*}[!t]
\caption{\textcolor{black}{Performance comparison for flood mapping on CAU-Flood and FloodPlanet. Values are reported as mean (standard deviation) over three random seeds (42, 43, and 44), in percentage (\%), except trainable parameters, which are in millions (M). The best mean in each metric column is highlighted in light blue and bold, while the second-best is highlighted in light green. Rankings are computed independently for each dataset. A dash denotes unavailable results.}}
\label{tab:flood}
\centering
\begingroup
\fontsize{7.0}{8.0}\selectfont
\setlength{\tabcolsep}{2.0pt}
\renewcommand{\arraystretch}{1.08}
\begin{adjustbox}{max width=\textwidth}
\begin{tabular}{l|l|c|c|cccccc|cccccc}
\toprule
\multirow{3}{*}{Family} & \multirow{3}{*}{Model} & \multirow{3}{*}{Encoder} & \multirow{3}{*}{Params. (M)} & \multicolumn{6}{c|}{CAU-Flood} & \multicolumn{6}{c}{FloodPlanet} \\
\cmidrule(lr){5-10}\cmidrule(lr){11-16}
& & & & \multicolumn{2}{c}{Precision} & \multicolumn{2}{c}{Recall} & \multirow{2}{*}{OA} & \multirow{2}{*}{mIoU} & \multicolumn{2}{c}{Precision} & \multicolumn{2}{c}{Recall} & \multirow{2}{*}{OA} & \multirow{2}{*}{mIoU} \\
& & & & C0 & C1 & C0 & C1 & & & C0 & C1 & C0 & C1 & & \\
\midrule
\multirow{1}{*}{Gen. CNN} & U-Net & -- & 28.96 & \FCpair{98.61}{0.09} & \FCpair{90.14}{0.48} & \FCpair{98.38}{0.10} & \FCpair{91.49}{0.55} & \FCpair{97.41}{0.08} & \cellcolor{SecondGreen}\FCpair{90.10}{0.29} & \FCpair{90.61}{2.45} & \FCpair{66.97}{4.97} & \FCpair{81.76}{5.33} & \FCpair{80.69}{7.14} &\cellcolor{SecondGreen} \FCpair{81.44}{1.51} &\cellcolor{SecondGreen} \FCpair{66.27}{1.28} \\
\addlinespace[0.6mm]
\midrule
\multirow{6}{*}{Gen. Trans.} & \multirow{6}{*}{SegFormer} & MiT-B0 & 3.72 & \FCpair{98.50}{0.02} & \FCpair{90.48}{0.23} & \FCpair{98.45}{0.04} & \FCpair{90.74}{0.11} & \FCpair{97.37}{0.05} & \FCpair{89.91}{0.17} & \FCpair{90.08}{1.47} & \FCpair{63.90}{7.31} & \FCpair{78.78}{8.92} & \FCpair{80.29}{5.40} & \FCpair{79.28}{4.47} & \FCpair{63.57}{4.98} \\
 &  & MiT-B1 & 13.69 & \FCpair{98.51}{0.02} & \FCpair{90.35}{0.15} & \FCpair{98.43}{0.03} & \FCpair{90.82}{0.15} & \FCpair{97.36}{0.02} & \FCpair{89.88}{0.05} & \FCpair{89.86}{1.51} & \FCpair{63.86}{6.86} & \FCpair{79.00}{8.02} & \FCpair{79.78}{5.47} & \FCpair{79.26}{3.85} & \FCpair{63.47}{4.23} \\
 &  & MiT-B2 & 24.74 & \FCpair{98.53}{0.06} & \FCpair{90.40}{0.32} & \FCpair{98.43}{0.06} & \FCpair{90.98}{0.39} & \FCpair{97.39}{0.02} & \FCpair{89.99}{0.06} & \FCpair{88.37}{2.54} & \FCpair{64.83}{7.06} & \FCpair{80.72}{8.25} & \FCpair{75.68}{8.27} & \FCpair{79.19}{3.14} & \FCpair{62.87}{2.99} \\
 &  & MiT-B3 & 44.62 & \FCpair{98.59}{0.04} & \FCpair{89.72}{0.68} & \FCpair{98.30}{0.13} & \FCpair{91.30}{0.27} & \FCpair{97.32}{0.08} & \FCpair{89.79}{0.23} & \FCpair{87.61}{3.55} & \FCpair{67.56}{10.34} & \FCpair{82.55}{11.72} & \FCpair{72.82}{11.97} & \FCpair{79.58}{4.58} & \FCpair{63.01}{4.47} \\
 &  & MiT-B4 & 61.39 & \FCpair{98.49}{0.04} & \FCpair{90.23}{0.39} & \FCpair{98.41}{0.07} & \FCpair{90.67}{0.23} & \FCpair{97.33}{0.04} & \FCpair{89.75}{0.12} & \FCpair{88.20}{2.74} & \FCpair{67.62}{13.46} & \FCpair{81.35}{14.62} & \FCpair{74.72}{10.49} & \FCpair{79.35}{6.89} & \FCpair{63.15}{7.32} \\
 &  & MiT-B5 & 81.99 & \FCpair{98.57}{0.05} & \FCpair{89.77}{0.43} & \FCpair{98.32}{0.09} & \FCpair{91.21}{0.31} & \FCpair{97.32}{0.03} & \FCpair{89.78}{0.11} & \FCpair{88.86}{3.58} & \FCpair{66.12}{16.83} & \FCpair{78.64}{16.69} & \FCpair{76.53}{12.83} & \FCpair{78.04}{7.56} & \FCpair{61.71}{7.93} \\
\addlinespace[0.6mm]
\midrule
\multirow{6}{*}{Gen. Vision FM} & \multirow{4}{*}{SAM2} & Hiera-B+ & 69.78 & \cellcolor{SecondGreen}\FCpair{98.82}{0.05} & \FCpair{86.07}{0.67} & \FCpair{97.56}{0.15} & \cellcolor{BestBlue}\FCpair{\textbf{92.86}}{0.32} & \FCpair{96.90}{0.10} & \FCpair{88.59}{0.30} & \FCpair{88.64}{4.08} & \FCpair{65.99}{5.50} & \FCpair{81.84}{7.46} & \FCpair{75.64}{11.12} & \FCpair{79.96}{1.92} & \FCpair{63.75}{1.60} \\
 &  & Hiera-S & 34.81 & \FCpair{98.52}{0.26} & \FCpair{86.31}{0.56} & \FCpair{97.66}{0.16} & \FCpair{90.94}{1.64} & \FCpair{96.72}{0.10} & \FCpair{87.86}{0.44} & \FCpair{88.61}{3.17} & \FCpair{62.93}{2.82} & \FCpair{79.51}{5.05} & \FCpair{76.63}{8.47} & \FCpair{78.64}{1.00} & \FCpair{62.23}{0.75} \\
 &  & Hiera-L & 215.56 & \FCpair{98.69}{0.22} & \FCpair{86.46}{0.15} & \FCpair{97.66}{0.06} & \cellcolor{SecondGreen}\FCpair{92.00}{1.33} & \FCpair{96.87}{0.13} & \FCpair{88.41}{0.52} &\cellcolor{SecondGreen} \FCpair{91.55}{1.96} & \FCpair{61.23}{5.32} & \FCpair{75.61}{6.95} & \FCpair{84.08}{5.52} & \FCpair{78.25}{3.09} & \FCpair{62.54}{3.37} \\
 &  & Hiera-T & 28.50 & \FCpair{98.55}{0.11} & \FCpair{85.32}{0.82} & \FCpair{97.46}{0.19} & \FCpair{91.15}{0.68} & \FCpair{96.57}{0.07} & \FCpair{87.43}{0.16} & \FCpair{91.25}{3.35} & \FCpair{62.95}{5.20} & \FCpair{77.54}{7.76} & \FCpair{82.68}{8.55} & \FCpair{79.16}{2.70} & \FCpair{63.51}{2.59} \\
 & \multirow{2}{*}{DINOv3} & ViT-B16 & 116.16 & \FCpair{98.15}{0.37} & \FCpair{87.90}{0.44} & \FCpair{98.02}{0.12} & \FCpair{88.63}{2.29} & \FCpair{96.71}{0.25} & \FCpair{87.61}{0.97} & \FCpair{89.32}{1.87} & \FCpair{65.93}{6.58} & \FCpair{81.50}{6.17} & \FCpair{78.08}{5.38} & \FCpair{80.44}{3.67} & \FCpair{64.82}{4.70} \\
 &  & ViT-L16 & 344.07 & \FCpair{98.45}{0.09} & \FCpair{87.53}{1.12} & \FCpair{97.90}{0.22} & \FCpair{90.50}{0.54} & \FCpair{96.87}{0.13} & \FCpair{88.29}{0.40} & \FCpair{88.07}{3.19} &\cellcolor{BestBlue} \FCpair{\textbf{72.37}}{2.42} &\cellcolor{BestBlue} \FCpair{\textbf{87.32}}{3.37} & \FCpair{73.11}{9.10} &\cellcolor{BestBlue} \FCpair{\textbf{82.95}}{0.49} &\cellcolor{BestBlue} \FCpair{\textbf{67.40}}{1.81} \\
\addlinespace[0.6mm]
\midrule
\multirow{11}{*}{Native EO FM} & Prithvi-EO-2.0 & 300M & 344.01 & \FCpair{98.05}{0.06} & \FCpair{87.44}{0.38} & \FCpair{97.95}{0.07} & \FCpair{87.97}{0.37} & \FCpair{96.56}{0.09} & \FCpair{87.09}{0.31} & \FCpair{86.13}{7.11} & \FCpair{59.92}{10.77} & \FCpair{78.81}{5.93} & \FCpair{70.90}{16.38} & \FCpair{76.39}{7.34} & \FCpair{59.31}{9.99} \\
 & SatMAE & Base-P16 & 117.06 & \FCpair{98.50}{0.05} & \FCpair{88.32}{0.56} & \FCpair{98.05}{0.10} & \FCpair{90.78}{0.29} & \FCpair{97.04}{0.12} & \FCpair{88.83}{0.38} & \FCpair{89.12}{1.04} & \FCpair{64.87}{1.54} & \FCpair{81.08}{2.25} & \FCpair{77.79}{3.21} & \FCpair{80.07}{0.60} & \FCpair{64.21}{0.46} \\
 & SpectralGPT & -- & 94.32 & \FCpair{98.34}{0.13} & \FCpair{88.26}{0.44} & \FCpair{98.06}{0.09} & \FCpair{89.78}{0.82} & \FCpair{96.91}{0.10} & \FCpair{88.33}{0.38} & \FCpair{90.89}{1.78} & \FCpair{58.43}{1.37} & \FCpair{73.76}{0.18} & \FCpair{83.27}{3.65} & \FCpair{76.68}{1.21} & \FCpair{60.49}{1.80} \\
 & DOFA+ & Base-E150 & 130.22 & \FCpair{97.88}{0.08} & \FCpair{87.61}{0.84} & \FCpair{98.01}{0.16} & \FCpair{86.92}{0.49} & \FCpair{96.46}{0.11} & \FCpair{86.68}{0.34} & \FCpair{90.20}{1.17} & \FCpair{62.09}{3.92} & \FCpair{77.73}{3.27} & \FCpair{81.11}{2.57} & \FCpair{78.78}{2.42} & \FCpair{62.97}{3.24} \\
 & AnySat & Base & 97.27 & \FCpair{97.75}{0.43} & \FCpair{71.52}{5.21} & \FCpair{94.32}{1.50} & \FCpair{86.59}{2.73} & \FCpair{93.24}{1.07} & \FCpair{78.28}{2.31} & \FCpair{79.44}{10.45} & \FCpair{41.43}{17.06} & \FCpair{34.75}{36.28} &\cellcolor{SecondGreen} \FCpair{86.73}{4.91} & \FCpair{50.74}{23.67} & \FCpair{35.24}{23.23} \\
 & SkySense\texttt{++} & -- & 707.71 & \FCpair{98.22}{0.11} & \FCpair{86.19}{0.65} & \FCpair{97.68}{0.12} & \FCpair{89.10}{0.64} & \FCpair{96.48}{0.17} & \FCpair{86.98}{0.58} & \FCpair{87.89}{2.38} & \FCpair{60.96}{2.10} & \FCpair{78.33}{0.93} & \FCpair{75.74}{5.64} & \FCpair{77.54}{1.74} & \FCpair{60.87}{2.71} \\
 & TerraMind & V1-Base & 111.31 & \FCpair{98.38}{0.07} & \FCpair{89.04}{0.45} & \FCpair{98.20}{0.09} & \FCpair{90.06}{0.41} & \FCpair{97.06}{0.03} & \FCpair{88.85}{0.06} & \FCpair{89.56}{1.69} & \FCpair{66.68}{8.67} & \FCpair{81.35}{9.49} & \FCpair{78.43}{6.21} & \FCpair{80.48}{4.64} & \FCpair{64.93}{5.24} \\
 & Galileo & Nano & 17.65 & \FCpair{98.66}{0.04} & \FCpair{90.83}{0.36} & \FCpair{98.49}{0.07} & \FCpair{91.77}{0.25} & \cellcolor{BestBlue}\FCpair{\textbf{97.55}}{0.03} & \cellcolor{BestBlue}\FCpair{\textbf{90.59}}{0.08} & \FCpair{89.56}{1.36} & \FCpair{55.32}{4.57} & \FCpair{70.25}{4.63} & \FCpair{81.77}{1.80} & \FCpair{73.81}{3.70} & \FCpair{57.12}{4.44} \\
 & Clay & Large & 337.40 & \FCpair{97.68}{0.14} & \FCpair{90.00}{0.54} & \FCpair{98.45}{0.11} & \FCpair{85.63}{0.92} & \FCpair{96.66}{0.04} & \FCpair{87.20}{0.21} & \FCpair{87.83}{2.97} &\cellcolor{SecondGreen} \FCpair{68.71}{4.11} &\cellcolor{SecondGreen} \FCpair{84.73}{4.57} & \FCpair{73.17}{8.53} & \FCpair{81.21}{0.90} & \FCpair{65.12}{1.20} \\
 & OlmoEarth & Nano & 11.19 & \cellcolor{BestBlue}\FCpair{\textbf{98.87}}{0.52} & \FCpair{84.48}{1.09} & \FCpair{97.91}{1.10} & \FCpair{90.71}{1.10} & \FCpair{97.19}{1.30} & \FCpair{87.28}{0.55} & \FCpair{91.00}{0.28} & \FCpair{59.19}{2.82} & \FCpair{73.57}{3.08} & \FCpair{84.01}{0.46} & \FCpair{76.83}{2.03} & \FCpair{60.88}{2.48} \\
 & SatlasPretrain & Tiny & 29.73 & \FCpair{98.57}{0.16} & \FCpair{88.20}{0.32} & \FCpair{98.02}{0.07} & \FCpair{91.26}{0.97} & \FCpair{97.08}{0.11} & \FCpair{88.99}{0.43} &\cellcolor{BestBlue} \FCpair{\textbf{93.04}}{0.63} & \FCpair{61.36}{3.77} & \FCpair{74.69}{4.57} &\cellcolor{BestBlue} \FCpair{\textbf{87.66}}{1.86} & \FCpair{78.74}{2.58} & \FCpair{63.55}{3.13} \\
\addlinespace[0.6mm]
\midrule
\multirow{5}{*}{Bi-temporal CD} & SiamCRNN & -- & 73.30 & \FCpair{98.26}{0.08} & \FCpair{91.73}{0.20} & \FCpair{98.69}{0.04} & \FCpair{89.21}{0.52} & \FCpair{97.37}{0.04} & \FCpair{89.77}{0.18} & -- & -- & -- & -- & -- & -- \\
 & DSIFN & -- & 50.71 & \FCpair{98.17}{0.17} & \cellcolor{SecondGreen}\FCpair{92.53}{1.19} & \cellcolor{SecondGreen}\FCpair{98.84}{0.21} & \FCpair{88.64}{1.07} & \FCpair{97.41}{0.04} & \FCpair{89.88}{0.09} & -- & -- & -- & -- & -- & -- \\
 & BIT-CD & -- & 51.86 & \FCpair{98.05}{0.22} & \FCpair{86.97}{0.77} & \FCpair{97.86}{0.11} & \FCpair{88.00}{1.37} & \FCpair{96.49}{0.28} & \FCpair{86.88}{0.98} & -- & -- & -- & -- & -- & -- \\
 & ChangeMamba & -- & 60.03 & \FCpair{98.39}{0.33} & \FCpair{91.33}{0.41} & \FCpair{98.61}{0.10} & \FCpair{90.08}{2.07} & \cellcolor{SecondGreen}\FCpair{97.42}{0.21} & \FCpair{90.01}{0.84} & -- & -- & -- & -- & -- & -- \\
 & ChangeOS & -- & 33.05 & \FCpair{97.69}{0.04} & \cellcolor{BestBlue}\FCpair{\textbf{93.88}}{0.37} & \cellcolor{BestBlue}\FCpair{\textbf{99.09}}{0.06} & \FCpair{85.60}{0.19} & \FCpair{97.21}{0.07} & \FCpair{88.95}{0.23} & -- & -- & -- & -- & -- & -- \\
\bottomrule
\end{tabular}
\end{adjustbox}
\endgroup
\end{table*}

\subsection{Benchmark Results for Natural Hazard Monitoring}

\subsubsection{Analysis of experimental results}
To compare different methodological paradigms for natural hazard extent mapping, we evaluate semantic segmentation models, general-purpose vision foundation models, EO foundation models, and bi-temporal change-detection models across six datasets under a unified training and evaluation protocol. The results show that newer, larger, or more extensively pretrained models do not consistently achieve better performance. Instead, performance depends strongly on dataset characteristics, hazard type, temporal configuration, model inductive bias, and target separability. The monitoring performance for landslides, wildfires, and floods is reported in Tables~\ref{tab:landslide}, \ref{tab:wildfire}, and \ref{tab:flood}, respectively. \blue{Comparisons are based on mean scores over three random seeds, with standard deviations reported in parentheses.}

\textbf{No single architecture consistently dominates across natural hazard monitoring tasks.}
The best-performing models come from different architectural families. \textcolor{black}{SegFormer MiT-B4 and SegFormer MiT-B5 achieve the highest mIoU on Landslide4Sense (74.16\%), ChangeMamba on FLOGA (92.05\%), and Galileo Nano on CAU-Flood (90.59\%).} The optimal architecture can therefore differ even between datasets representing the same hazard. \textcolor{black}{On FLOGA and CAU-Flood, the gaps between the two highest means are 0.43 and 0.49 percentage points (pp), respectively.} Thus, several architectures achieve comparable performance on these tasks, and small differences in ranking should not be interpreted as substantial differences in capability. Model selection should therefore be guided by the target data distribution and input characteristics rather than hazard category alone. \textcolor{black}{As further supported by the controlled ablation experiments in Section~\ref{Controlled}, input modalities and fusion strategies also influence performance, suggesting that architectural effectiveness depends on the specific data characteristics and input configuration.}


The qualitative results in the lower panels of Fig.~\ref{fig:visualization} further support this pattern. SegFormer MiT-B3, ChangeMamba, and DINOv3 recover the dominant spatial signatures of landslides, wildfire-induced change, and flooding, respectively, while residual errors are concentrated mainly in fragmented regions, complex boundaries, and visually ambiguous areas. These results suggest that the remaining limitations are driven primarily by local spatial complexity rather than by a failure to capture the principal hazard patterns.

\textbf{Increasing model capacity does not yield consistent performance gains.}
Using the number of trainable parameters as a proxy for model capacity, our results show that substantially larger models do not consistently achieve better disaster-mapping performance. This trend is particularly evident within the SegFormer family. On \textcolor{black}{CAU-Flood}, increasing the model size from \textcolor{black}{MiT-B0 (3.72M parameters)} to MiT-B5 (\textcolor{black}{81.99M}) \textcolor{black}{increases the parameter count by more than 20-fold,} yet the mIoU slightly decreases from \textcolor{black}{89.91\% to 89.78\%}, with all six variants falling within the narrow range of \textcolor{black}{89.75--89.99\%}. The same behaviour is observed for foundation model variants. \textcolor{black}{Moving from DINOv3 ViT-B/16 to ViT-L/16 changes mean mIoU by $-1.02$ pp on Landslide4Sense, $+0.37$ pp on FLOGA, and $+0.68$ pp on CAU-Flood,} even though the larger variant contains nearly three times as many trainable parameters. 

Overall, these results demonstrate that parameter count alone is a poor predictor of disaster-mapping accuracy. Increasing model capacity can introduce considerable computational and optimization overhead without providing corresponding gains in task-relevant representation quality. The optimal model scale is therefore dataset-dependent, and small- or medium-sized models can match or even substantially outperform much larger alternatives. This finding highlights the importance of selecting model capacity according to the characteristics of the target dataset rather than assuming that larger architectures will inherently provide superior performance.

\textbf{Explicit bi-temporal modelling is competitive but not universally superior.}
For datasets containing pre- and post-event observations, change-detection architectures can explicitly model disaster-induced temporal transitions. ChangeMamba \textcolor{black}{achieves 89.58\% on LANDREF, 92.05\% mIoU on FLOGA, and 90.01\% on CAU-Flood. Its mean is 0.99 pp above U-Net on FLOGA and 0.09 pp below U-Net on CAU-Flood.} Its best performance on LANDREF and FLOGA demonstrates that explicit temporal interaction can be particularly effective when pre- and post-event observations provide strongly complementary information.

However, this advantage is not consistent across all bi-temporal datasets. U-Net slightly outperforms ChangeMamba on CAU-Flood \textcolor{black}{(90.10\% versus 90.01\%)}. These results do not support the assumption that explicit change-detection architectures inherently outperform conventional segmentation networks. When post-event signatures or simple multitemporal fusion are sufficiently discriminative, standard segmentation architectures can achieve comparable or superior performance.

Performance also varies substantially among change-detection models. \textcolor{black}{Across the five change-detection models evaluated on both primary bi-temporal datasets, mean mIoU ranges from 85.89\% to 92.05\% on FLOGA and from 86.88\% to 90.01\% on CAU-Flood. These comparisons reflect differences among full model configurations, including backbone and fusion design.} On LANDREF, for example, ChangeMamba achieves 89.58\% mIoU, whereas DSIFN achieves only 54.84\%.  Thus, performance depends less on the use of a bi-temporal architecture itself
than on how effectively pre- and post-event representations are aligned and integrated. Bi-temporal observations provide additional information, but converting this information into performance gains depends strongly on the temporal interaction mechanism.

\textbf{Foundation models show strong transfer potential but no consistent dominance.}
\textcolor{black}{The highest mean mIoU on CAU-Flood comes from Galileo Nano, an EO foundation model (90.59\%). General-purpose vision foundation models fall short of the highest observed mean by 1.64--2.52 pp across the three primary benchmarks.} Large-scale pretraining therefore provides strong transferable representations but does not guarantee superior downstream disaster-mapping performance.

Several EO foundation models nevertheless remain highly competitive. SkySense++ reaches \textcolor{black}{73.24\%} mIoU on Landslide4Sense, only \textcolor{black}{0.92 pp below the highest mean. The AnySat benchmark configuration reaches 67.63\% on the same dataset (standard deviation 1.05 pp). Galileo Nano ranks second on LANDREF with 89.32\%.} These results support the transferability of representations pretrained on large-scale EO data across hazard types and sensing conditions, while also showing that their effectiveness depends on alignment between pretraining data, input modality, target semantics, and downstream adaptation.

In addition, to further evaluate the impact of pretraining and downstream adaptation strategies on performance, we conducted experiments using the AnySat model on the Landslide4Sense dataset. On Landslide4Sense, AnySat improves from 58.25\% mIoU with partial fine-tuning to 67.63\% with full fine-tuning. Adding Dice loss under full fine-tuning further increases mIoU to 69.35\%. Thus, full fine-tuning improves mIoU by \blue{9.38 pp} over partial fine-tuning, whereas Dice loss provides only an additional 1.72 pp gain. The dominant improvement therefore comes from adapting the pretrained parameters to the target distribution rather than from modifying the loss function alone. Foundation model evaluation should consequently consider both pretraining quality and downstream adaptation strategy.

\textbf{Dataset difficulty and class separability strongly affect performance.}
The best mIoU varies markedly across datasets, from 67.40\% on FloodPlanet and 74.16\% on Landslide4Sense to approximately 90\% or higher on LANDREF, FLOGA, S2-WCD, and CAU-Flood. Datasets associated with the same hazard can therefore differ substantially in difficulty. For example, the best mIoU is 89.58\% on LANDREF but only \blue{74.16\%} on Landslide4Sense, while CAU-Flood reaches 90.59\% compared with 67.40\% on FloodPlanet. Observed performance thus reflects both model capability and dataset complexity.

OA should also be interpreted together with mIoU, Precision, and Recall. On Landslide4Sense, SegFormer MiT-B3 achieves \textcolor{black}{98.64\%} OA but only \textcolor{black}{73.59\%} mIoU, showing that very high overall accuracy does not necessarily imply equally strong spatial performance on the disaster class. SegFormer variants further exhibit a clear Precision--Recall trade-off: MiT-B4 favors Recall (\textcolor{black}{70.82\%}) over Precision (\textcolor{black}{62.81\%}), whereas MiT-B5 favors Precision (\textcolor{black}{74.23\%}) over Recall (\textcolor{black}{59.80\%}). MiT-B3 provides a more balanced result, with \textcolor{black}{63.28\%} Precision and \textcolor{black}{67.74\%} Recall. For imbalanced targets, improving either Precision or Recall alone may therefore be insufficient.

\textcolor{black}{On the FloodPlanet diagnostic split, all 24 configurations have higher mean hazard-class Recall than Precision.} DINOv3 ViT-L/16 obtains \textcolor{black}{73.11\%} Recall and \textcolor{black}{72.37\%} Precision, SAM2 Hiera-Tiny reaches \textcolor{black}{82.68\%} Recall but only \textcolor{black}{62.95\%} Precision, and SegFormer MiT-B5 achieves \textcolor{black}{76.53\%} Recall with \textcolor{black}{66.12\%} Precision.

FLOGA further illustrates the limitations of OA as a standalone metric. U-Net and ChangeMamba achieve OA values of \textcolor{black}{99.41\%} and \textcolor{black}{99.49\%}, respectively, while their mIoU values are \textcolor{black}{91.06\%} and \textcolor{black}{92.05\%}. Although both models perform strongly, the difference between OA and mIoU highlights the influence of class imbalance on pixel-wise accuracy. Evaluation should therefore jointly consider Precision, Recall, OA, and mIoU to distinguish prediction reliability, detection completeness, overall accuracy, and spatial agreement.

Taken together, the experiments reveal several consistent patterns. First, no single architecture is universally optimal: \textcolor{black}{The highest mean comes from a different model family on each primary benchmark.} Second, increasing model capacity does not consistently improve performance, and small- or medium-sized models often match or outperform larger variants. Third, \textcolor{black}{the comparison between ChangeMamba and U-Net varies across the two primary bi-temporal datasets.} Fourth, foundation models provide highly transferable representations but require effective downstream adaptation and do not consistently outperform task-specific models. Finally, substantial variation in mIoU and Precision--Recall behaviour across datasets indicates that data separability, class imbalance, and error structure remain major determinants of performance. These findings suggest that future improvements in natural hazard mapping may depend less on simply increasing model scale and more on matching architectures, temporal interaction mechanisms, and adaptation strategies to the characteristics of each target dataset.

\begin{figure*}[!t]
  \centering
  \includegraphics[width=\textwidth]{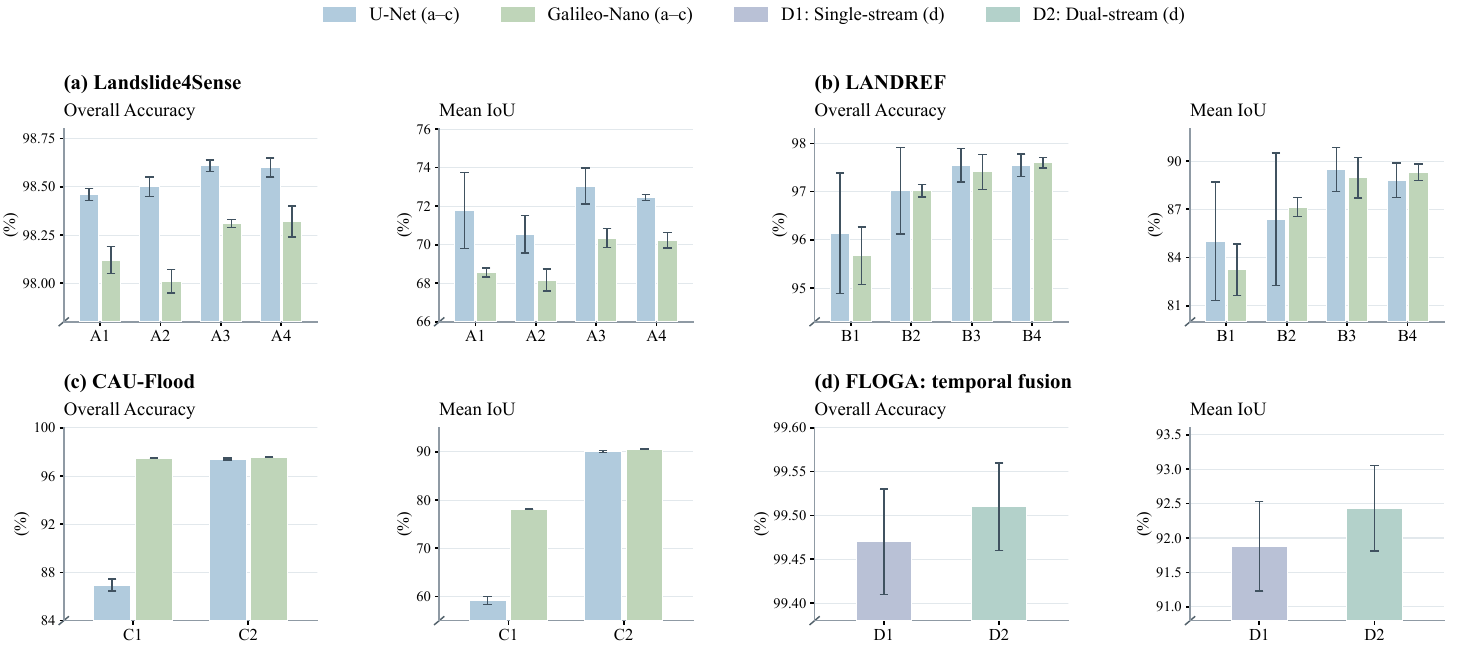}
  \caption{\textcolor{black}{Controlled ablation of input modalities and temporal fusion strategies, evaluated using overall accuracy and mean IoU, shown side by side within each experiment group. The top row presents Landslide4Sense and LANDREF; the bottom row presents CAU-Flood and FLOGA. (a) Landslide4Sense: A1, Sentinel-2 (S2); A2, S2 + DEM; A3, S2 + slope; A4, S2 + DEM + slope. (b) LANDREF: B1, pre-/post-event S2; B2, S2 + Sentinel-1 (S1); B3, S2 + DEM + slope; B4, S2 + S1 + DEM + slope. (c) CAU-Flood: C1, post-event S1 SAR; C2, pre-event S2 + post-event SAR. In (a)--(c), light blue and light green denote U-Net and Galileo-Nano, respectively. (d) FLOGA: U-Net with single-stream early fusion (D1, light blue) or separate encoders and feature-level fusion (D2, light green), using identical pre-/post-event S2 imagery. Bars show means and whiskers indicate $\pm1$ population standard deviation across seeds 42, 43, and 44. All values are percentages; higher is better. Vertical axes use restricted ranges, with bar baselines above zero.}}
  \label{fig:controlled_ablation}
\end{figure*}

\subsubsection{\textcolor{black}{Controlled Ablation of Input Modalities and Fusion Strategies}}
\label{Controlled}

\textcolor{black}{We conduct controlled ablations across four datasets to examine the effects of input modalities and temporal fusion strategies. Figure~\ref{fig:controlled_ablation} reports OA and mIoU, with means and population standard deviations over seeds 42, 43, and 44. Input configurations are compared within each backbone, while temporal fusion strategies are compared using identical imagery and the same backbone.}

\textcolor{black}{On Landslide4Sense (Fig.~\ref{fig:controlled_ablation}a), adding slope to Sentinel-2 imagery (A3) achieves the highest mean mIoU for both U-Net and Galileo-Nano: 73.04\% and 70.34\%, respectively, compared with 71.77\% and 68.56\% for the optical-only baseline (A1). These correspond to gains of 1.27 and 1.78 percentage points. A3 also gives U-Net its highest OA of 98.61\%, whereas the full configuration (A4) yields the highest OA for Galileo-Nano at 98.32\%. Adding DEM alone (A2) reduces mIoU for both backbones, and A4 does not outperform A3 in mIoU. Thus, slope provides the most consistent mIoU benefit under these settings, while adding further terrain inputs does not necessarily improve segmentation quality.}

\textcolor{black}{On LANDREF (Fig.~\ref{fig:controlled_ablation}b), we compare optical-only (B1), optical + SAR (B2), optical + terrain (B3), and full multimodal inputs (B4). U-Net achieves its highest mean mIoU of 89.47\% with B3, improving on B1 by 4.46 pp; B3 and B4 tie at the reported OA precision of 97.55\%. For Galileo-Nano, B4 achieves the highest mean mIoU of 89.32\% and OA of 97.60\%, exceeding B1 by 6.09 and 1.93 pp, respectively. B2 also improves both OA and mIoU over B1 for each backbone. These results support the utility of SAR and terrain inputs, while showing that the preferred modality combination depends on the backbone.}

\textcolor{black}{On CAU-Flood (Fig.~\ref{fig:controlled_ablation}c), combining pre-event Sentinel-2 imagery with post-event SAR (C2) raises mean mIoU from 59.13\% to 90.10\% for U-Net and from 78.08\% to 90.59\% for Galileo-Nano, corresponding to gains of 30.97 and 12.51 percentage points. OA increases from 86.95\% to 97.41\% for U-Net and from 97.48\% to 97.55\% for Galileo-Nano. In particular, the substantial mIoU gain for Galileo-Nano contrasts with its small OA change, illustrating why OA alone provides an incomplete view of performance. The combined input is beneficial under these settings, although this comparison does not isolate sensor complementarity from the contribution of the additional pre-event observations.}

\textcolor{black}{Finally, on FLOGA (Fig.~\ref{fig:controlled_ablation}d), we compare single-stream early fusion (D1) and dual-stream feature-level fusion (D2) using U-Net with identical pre- and post-event Sentinel-2 imagery. D2 increases mean mIoU from 91.88\% to 92.43\% and OA from 99.47\% to 99.51\%, corresponding to gains of 0.55 and 0.04 pp. These results indicate modest mean improvements from feature-level temporal fusion. Across the experiments, the plotted standard deviations describe variation over three seeds; the observed mean differences alone do not establish statistical significance.}

\subsubsection{\textcolor{black}{Computational Efficiency Analysis}}
\label{sec:supp_efficiency}

\begin{figure*}[!t]
    \centering
    \includegraphics[width=\textwidth]{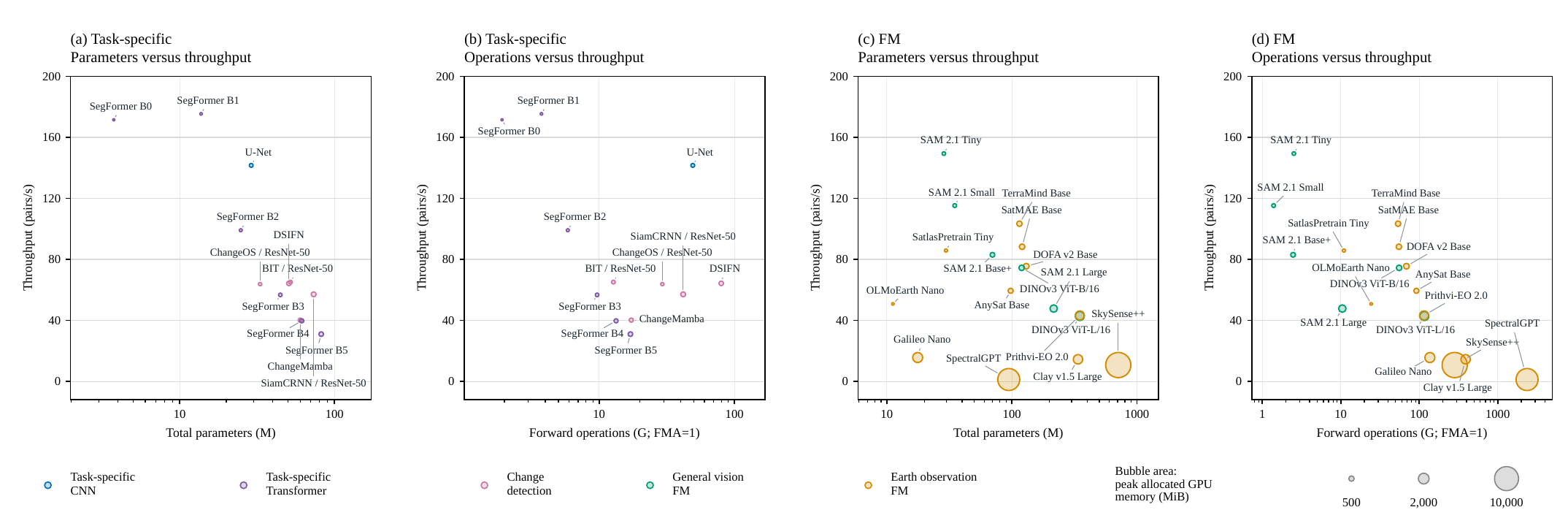}
    \caption{\textcolor{black}{Computational efficiency of 29 models on S2-WCD with paired $256\times256$ inputs and 13 bands per date. Panels (a,b) show task-specific models; panels (c,d) show foundation models. The logarithmic horizontal axes show total parameters in (a,c) and forward operations per image pair in (b,d), with one fused multiply-add counted as one operation. The vertical axis reports mean throughput in image pairs/s on an NVIDIA RTX A6000 using FP32 and batch size one. Colors indicate model families; bubble area represents peak allocated GPU memory. OLMoEarth Nano and SatlasPretrain Tiny use PyTorch~2.7.1/CUDA~11.8, whereas the remaining 27 models use PyTorch~1.13.1/CUDA~11.7. Throughput is reported for the respective software environments.}}
    \label{fig:monitoring_efficiency}
\end{figure*}

\textcolor{black}{To contextualize predictive performance in terms of model capacity and deployment cost, Fig.~\ref{fig:monitoring_efficiency} compares total parameter counts, forward-operation counts, inference throughput, and peak allocated graphics processing unit (GPU) memory for all 29 downstream models on S2-WCD. Unlike trainable parameter counts, total parameter counts include frozen weights that also contribute to storage and inference costs. Each input consists of two temporal images, each center-cropped to $256\times256$ pixels with 13 spectral bands, giving a per-image tensor shape of $(B,C,H,W)=(1,13,256,256)$. 
After 30 warm-up iterations, mean throughput is measured over three repetitions of 100 forward passes, excluding data loading, preprocessing, host-to-device transfer, and sliding-window merging. Peak allocated GPU memory includes model weights and the resident input pool. Forward-operation counts follow a shared major-operator policy with one fused multiply-add counted as one operation, including analytical estimates for selected operators while omitting selected elementwise and data-movement operations.}

\textcolor{black}{The results show substantial variation in inference efficiency within and across model families. SegFormer-B0/B1 achieve 171.49/175.37 pairs/s with 3.75M/13.75M total parameters, while SAM~2.1 Tiny achieves 149.34 pairs/s with 28.58M parameters. In contrast, SkySense++ and Clay~v1.5 Large achieve 10.75 and 14.51 pairs/s, respectively, with 707.80M and 337.40M total parameters. SkySense++ also requires approximately 10.73GiB of peak allocated GPU memory. However, foundation models are heterogeneous: TerraMind Base retains a throughput of 103.38 pairs/s despite having 114.85M parameters. Parameter count alone therefore does not determine inference cost. For example, U-Net and SAM~2.1 Tiny have similar parameter counts (28.97M versus 28.58M), but require 49.18G and 2.52G forward operations per image pair, respectively, while achieving 141.60 and 149.34 pairs/s. Among the change-detection models, SiamCRNN/ResNet-50 achieves 57.09 pairs/s at 41.75G operations per pair, whereas ChangeMamba achieves 40.19 pairs/s at 17.29G, further illustrating that operation counts alone do not predict measured throughput.}

\textcolor{black}{These observations motivate interpreting accuracy gains alongside computational and memory requirements. Where a larger foundation model provides only a modest accuracy improvement, its additional inference cost may be difficult to justify under constrained deployment conditions. Lightweight or efficient mid-sized models may therefore be attractive for latency-sensitive disaster-response mapping, provided that their predictive performance meets application requirements. This comparison characterizes the accuracy--efficiency trade-offs of the evaluated configurations rather than establishes capacity-matched superiority or isolates the effect of foundation-model pretraining.}

\subsection{Benchmark Results for Natural Hazard Forecasting}

\begin{table*}[!t]
\caption{\textcolor{black}{Performance comparison on FloodCastBench.
Models are trained or fine-tuned using data from Australia, Pakistan, and the UK.
In-distribution performance is reported as the equal-domain macro average over the Australia and Pakistan test sets, while cross-region generalization is evaluated zero-shot on Mozambique Flood using 1-day and 2-day forecasts averaged over six and three contiguous trajectories, respectively. RMSE and MAE are reported in metres, and CSI is evaluated at water-depth thresholds $\tau$ given in metres.
Scratch denotes training from random initialization, whereas PT-FT denotes pretraining followed by fine-tuning. Values are reported as the mean of three runs using different random seeds, with standard deviations in parentheses.
For each metric, the best result is highlighted in light blue and bold, and the second-best result in light green.
}}
\label{tab:scene_trajectory_results}

\providecommand{\FCpair}[2]{}
\renewcommand{\FCpair}[2]{%
  \ensuremath{%
    \vcenter{\hbox{%
      \shortstack[c]{%
        {\large #1}\\[-1pt]
        {\normalsize\mdseries (#2)}%
      }%
    }}%
  }%
}

\centering
\large
\setlength{\tabcolsep}{2.0pt}
\renewcommand{\arraystretch}{1.80}

\resizebox{\textwidth}{!}{%
\begin{tabular}{l|l|c|c|cccc|cccc|cccc}
\toprule

\multirow{3}{*}{Family} &
\multirow{3}{*}{Model} &
\multirow{3}{*}{\shortstack{Params.\\(M)}} &
\multirow{3}{*}{\shortstack{Training\\Strategy}} &
\multicolumn{4}{c|}{In-distribution Test} &
\multicolumn{4}{c|}{Mozambique Flood (1-day)} &
\multicolumn{4}{c}{Mozambique Flood (2-day)} \\

\cmidrule(lr){5-8}
\cmidrule(lr){9-12}
\cmidrule(lr){13-16}

& & & &
\multirow{2}{*}{\shortstack{RMSE\\(m) $\downarrow$}} &
\multirow{2}{*}{\shortstack{MAE\\(m) $\downarrow$}} &
\multicolumn{2}{c|}{CSI $\uparrow$} &
\multirow{2}{*}{\shortstack{RMSE\\(m) $\downarrow$}} &
\multirow{2}{*}{\shortstack{MAE\\(m) $\downarrow$}} &
\multicolumn{2}{c|}{CSI $\uparrow$} &
\multirow{2}{*}{\shortstack{RMSE\\(m) $\downarrow$}} &
\multirow{2}{*}{\shortstack{MAE\\(m) $\downarrow$}} &
\multicolumn{2}{c}{CSI $\uparrow$} \\

\cmidrule(lr){7-8}
\cmidrule(lr){11-12}
\cmidrule(lr){15-16}

& & & &
& & $\tau=0.05$ & $\tau=0.5$ &
& & $\tau=0.05$ & $\tau=0.5$ &
& & $\tau=0.05$ & $\tau=0.5$ \\

\midrule

\multirow{2}{*}{Task-specific} & U-Net & 7.76 & Scratch & \FCpair{1.1802}{0.2248} & \FCpair{0.6216}{0.1266} & \FCpair{0.4055}{0.0359} & \FCpair{0.2392}{0.0812} & \FCpair{0.9357}{0.1725} & \FCpair{0.3942}{0.1062} & \FCpair{0.2586}{0.0918} & \FCpair{0.1063}{0.0164} & \FCpair{1.0512}{0.1769} & \FCpair{0.4509}{0.1165} & \FCpair{0.2371}{0.0856} & \FCpair{0.0840}{0.0161} \\

 & ConvLSTM & 11.62 & Scratch & \FCpair{0.8517}{0.1176} & \FCpair{0.4527}{0.0388} & \FCpair{0.4603}{0.0654} & \FCpair{0.1959}{0.0457} & \FCpair{0.5329}{0.1585} & \FCpair{0.2003}{0.0511} & \FCpair{0.2744}{0.0361} & \FCpair{0.0941}{0.0272} & \FCpair{0.6004}{0.2579} & \FCpair{0.2299}{0.0952} & \FCpair{0.2515}{0.0303} & \FCpair{0.0665}{0.0158} \\

\addlinespace[0.65mm]
\midrule

Neural operator & FNO & 0.93 & Scratch & \cellcolor{SecondGreen}\FCpair{0.0902}{0.0193} & \cellcolor{SecondGreen}\FCpair{0.0429}{0.0183} & \cellcolor{SecondGreen}\FCpair{0.8767}{0.0352} & \cellcolor{SecondGreen}\FCpair{0.9064}{0.0831} & \cellcolor{SecondGreen}\FCpair{0.1023}{0.0056} & \cellcolor{SecondGreen}\FCpair{0.0457}{0.0066} & \cellcolor{SecondGreen}\FCpair{0.5687}{0.0764} & \cellcolor{SecondGreen}\FCpair{0.6073}{0.0222} & \cellcolor{SecondGreen}\FCpair{0.1787}{0.0048} & \cellcolor{BestBlue}\textbf{\FCpair{0.0715}{0.0054}} & \cellcolor{SecondGreen}\FCpair{0.3843}{0.0460} & \cellcolor{BestBlue}\textbf{\FCpair{0.4627}{0.0138}} \\

\addlinespace[0.65mm]
\midrule

\shortstack[l]{Spatiotemporal\\Transformer} & EarthFormer & 8.64 & Scratch & \FCpair{0.8364}{0.0198} & \FCpair{0.4422}{0.0197} & \FCpair{0.3130}{0.0715} & \FCpair{0.0728}{0.0230} & \FCpair{0.5587}{0.0409} & \FCpair{0.2627}{0.0358} & \FCpair{0.3016}{0.0469} & \FCpair{0.0479}{0.0073} & \FCpair{0.5844}{0.1152} & \FCpair{0.2780}{0.0800} & \FCpair{0.2992}{0.0493} & \FCpair{0.0444}{0.0148} \\

\addlinespace[0.65mm]
\midrule

\multirow{4}{*}{\shortstack[l]{PDE Foundation\\Model}} & PDE-Transformer & 46.57 & PT-FT & \FCpair{1.3386}{0.0966} & \FCpair{0.8670}{0.0833} & \FCpair{0.4439}{0.0399} & \FCpair{0.2706}{0.0231} & \FCpair{1.0796}{0.1131} & \FCpair{0.5519}{0.1636} & \FCpair{0.2652}{0.0569} & \FCpair{0.1256}{0.0107} & \FCpair{1.3477}{0.2734} & \FCpair{0.7360}{0.2848} & \FCpair{0.2517}{0.0558} & \FCpair{0.0916}{0.0059} \\

 & DPOT & 19.25 & PT-FT & \FCpair{0.9409}{0.0533} & \FCpair{0.5186}{0.0256} & \FCpair{0.4167}{0.1551} & \FCpair{0.1220}{0.0047} & \FCpair{0.6180}{0.0820} & \FCpair{0.2839}{0.0998} & \FCpair{0.2368}{0.0984} & \FCpair{0.0321}{0.0067} & \FCpair{0.6479}{0.0739} & \FCpair{0.3103}{0.1237} & \FCpair{0.2374}{0.1240} & \FCpair{0.0348}{0.0160} \\

 & Poseidon & 20.77 & PT-FT & \FCpair{0.5369}{0.1424} & \FCpair{0.2787}{0.1050} & \FCpair{0.5784}{0.0887} & \FCpair{0.5698}{0.2247} & \FCpair{0.3103}{0.0900} & \FCpair{0.1222}{0.0561} & \FCpair{0.4151}{0.0814} & \FCpair{0.3607}{0.1636} & \FCpair{0.3648}{0.0890} & \FCpair{0.1525}{0.0588} & \FCpair{0.3295}{0.0475} & \FCpair{0.2369}{0.1165} \\

 & GPhyT & 7.50 & PT-FT & \cellcolor{BestBlue}\textbf{\FCpair{0.0625}{0.0038}} & \cellcolor{BestBlue}\textbf{\FCpair{0.0276}{0.0007}} & \cellcolor{BestBlue}\textbf{\FCpair{0.8856}{0.0058}} & \cellcolor{BestBlue}\textbf{\FCpair{0.9635}{0.0008}} & \cellcolor{BestBlue}\textbf{\FCpair{0.0902}{0.0033}} & \cellcolor{BestBlue}\textbf{\FCpair{0.0384}{0.0011}} & \cellcolor{BestBlue}\textbf{\FCpair{0.6443}{0.0035}} & \cellcolor{BestBlue}\textbf{\FCpair{0.6140}{0.0032}} & \cellcolor{BestBlue}\textbf{\FCpair{0.1657}{0.0033}} & \cellcolor{SecondGreen}\FCpair{0.0721}{0.0025} & \cellcolor{BestBlue}\textbf{\FCpair{0.5105}{0.0032}} & \cellcolor{SecondGreen}\FCpair{0.4582}{0.0043} \\

\addlinespace[0.65mm]
\midrule

\shortstack[l]{Observation-based\\Foundation Model} & Prithvi-EO-2.0 & 303.36 & PT-FT & \FCpair{1.1907}{0.0716} & \FCpair{0.6862}{0.0405} & \FCpair{0.4270}{0.0089} & \FCpair{0.2526}{0.0385} & \FCpair{0.7042}{0.1598} & \FCpair{0.3413}{0.0865} & \FCpair{0.2766}{0.0274} & \FCpair{0.0912}{0.0083} & \FCpair{0.8126}{0.1617} & \FCpair{0.3987}{0.0816} & \FCpair{0.2771}{0.0242} & \FCpair{0.0829}{0.0110} \\

\bottomrule
\end{tabular}%
}
\end{table*}

\begin{table*}[!t]
\caption{\textcolor{black}{Performance comparison on FloodSimBench under a 67-step autoregressive rollout protocol.
Test performance is reported as the equal-domain macro average over the Los Angeles (LA) and San Francisco (SF) test sets. RMSE and MAE are reported in metres, and CSI is evaluated at water-depth thresholds $\tau$.
Scratch denotes training from random initialization, whereas PT-FT denotes pretraining followed by fine-tuning. Values are reported as the mean of three runs using different random seeds, with standard deviations in parentheses.
The best result in each metric column is highlighted in light blue and bold, while the second-best result is highlighted in light green.
}}
\label{tab:floodsimbench_results}

\renewcommand{\FCpair}[2]{%
  \shortstack[c]{%
    {\fontsize{8}{9}\selectfont #1}\\[-1.5pt]
    {\fontsize{6}{6.5}\selectfont (#2)}%
  }%
}
\centering
\footnotesize
\renewcommand{\arraystretch}{0.9}
\setlength{\aboverulesep}{1pt}
\setlength{\belowrulesep}{1pt}

\resizebox{\textwidth}{!}{%
\begin{tabular}{l|l|c|c|cccccc}
\toprule

\multirow{3}{*}{Family} &
\multirow{3}{*}{Model} &
\multirow{3}{*}{\shortstack{Params.\\(M)}} &
\multirow{3}{*}{\shortstack{Training\\Strategy}} &
\multicolumn{6}{c}{Test} \\

\cmidrule(lr){5-10}

& & & &
\multirow{2}{*}{\shortstack{RMSE\\(m) $\downarrow$}} &
\multirow{2}{*}{\shortstack{MAE\\(m) $\downarrow$}} &
\multicolumn{4}{c}{CSI $\uparrow$} \\

\cmidrule(lr){7-10}

& & & & & &
$\tau=0.01$ &
$\tau=0.05$ &
$\tau=0.1$ &
$\tau=0.5$ \\

\midrule

\multirow{2}{*}{Task-specific}
& U-Net & 7.77 & Scratch
& \FCpair{0.1516}{0.0265}
& \FCpair{0.1034}{0.0317}
& \FCpair{0.0737}{0.0051}
& \FCpair{0.0539}{0.0071}
& \FCpair{0.0432}{0.0030}
& \FCpair{0.0115}{0.0099} \\

& ConvLSTM & 12.08 & Scratch
& \FCpair{0.2486}{0.2009}
& \FCpair{0.1282}{0.1522}
& \cellcolor{BestBlue}\FCpair{\textbf{0.2052}}{0.0384}
& \FCpair{0.1938}{0.0294}
& \cellcolor{SecondGreen}\FCpair{0.1842}{0.0264}
& \cellcolor{SecondGreen}\FCpair{0.1297}{0.0337} \\

\addlinespace[0.65mm]
\midrule

Neural operator
& FNO & 0.93 & Scratch
& \FCpair{0.0837}{0.0216}
& \FCpair{0.0211}{0.0086}
& \cellcolor{SecondGreen}\FCpair{0.1779}{0.0324}
& \FCpair{0.1849}{0.0428}
& \FCpair{0.1653}{0.0358}
& \FCpair{0.1131}{0.0303} \\

\addlinespace[0.65mm]
\midrule

\shortstack[l]{Spatiotemporal\\Transformer}
& EarthFormer & 8.69 & Scratch
& \FCpair{0.1463}{0.0739}
& \FCpair{0.0494}{0.0191}
& \FCpair{0.1413}{0.0222}
& \FCpair{0.1205}{0.0259}
& \FCpair{0.0949}{0.0262}
& \FCpair{0.0355}{0.0252} \\

\addlinespace[0.65mm]
\midrule

\multirow{4}{*}{\shortstack[l]{PDE Foundation\\Model}}
& PDE-Transformer & 46.57 & PT-FT
& \FCpair{0.0800}{0.0157}
& \FCpair{0.0259}{0.0127}
& \FCpair{0.1175}{0.0297}
& \FCpair{0.1083}{0.0321}
& \FCpair{0.0943}{0.0389}
& \FCpair{0.0799}{0.0348} \\

& DPOT & 19.27 & PT-FT
& \FCpair{0.0763}{0.0060}
& \cellcolor{BestBlue}\FCpair{\textbf{0.0158}}{0.0048}
& \FCpair{0.1069}{0.0432}
& \FCpair{0.0860}{0.0252}
& \FCpair{0.0714}{0.0131}
& \FCpair{0.0704}{0.0391} \\

& Poseidon & 20.78 & PT-FT
& \FCpair{0.3271}{0.1135}
& \FCpair{0.0865}{0.0281}
& \FCpair{0.1739}{0.0161}
& \cellcolor{BestBlue}\FCpair{\textbf{0.2037}}{0.0061}
& \FCpair{0.1807}{0.0126}
& \FCpair{0.0521}{0.0087} \\

& GPhyT & 9.71 & PT-FT
& \cellcolor{SecondGreen}\FCpair{0.0659}{0.0097}
& \FCpair{0.0251}{0.0059}
& \FCpair{0.1334}{0.0117}
& \FCpair{0.1808}{0.0446}
& \cellcolor{BestBlue}\FCpair{\textbf{0.1921}}{0.0614}
& \cellcolor{BestBlue}\FCpair{\textbf{0.1387}}{0.0444} \\

\addlinespace[0.65mm]
\midrule

\shortstack[l]{Observation-based\\Foundation Model}
& Prithvi-EO-2.0 & 305.72 & PT-FT
& \cellcolor{BestBlue}\FCpair{\textbf{0.0647}}{0.0061}
& \cellcolor{SecondGreen}\FCpair{0.0169}{0.0050}
& \FCpair{0.1688}{0.0323}
& \cellcolor{SecondGreen}\FCpair{0.1941}{0.0175}
& \FCpair{0.1717}{0.0200}
& \FCpair{0.1018}{0.0325} \\

\bottomrule
\end{tabular}%
}
\end{table*}

\begin{table*}[!t]
\caption{\textcolor{black}{Performance comparison on the LandslideCast test set.
RMSE, MAE, and relative $L_2$ errors are evaluated separately for flow depth $h$ and velocity $u$.
CSI is evaluated at the specified flow-depth thresholds $\tau$.
Scratch denotes training from random initialization, whereas PT-FT denotes pretraining followed by fine-tuning. Values are reported as the mean of three runs using different random seeds, with standard deviations in parentheses.
The best result in each metric column is highlighted in light blue and bold, while the second-best result is highlighted in light green.
}}
\label{tab:landslidecast_benchmark}

\renewcommand{\FCpair}[2]{%
  \shortstack[c]{%
    {\fontsize{8}{9}\selectfont #1}\\[-1.5pt]
    {\fontsize{6}{6.5}\selectfont (#2)}%
  }%
}
\centering
\footnotesize
\setlength{\tabcolsep}{2.0pt}
\renewcommand{\arraystretch}{1.80}
\renewcommand{\arraystretch}{0.9}

\resizebox{\textwidth}{!}{%
\begin{tabular}{l|l|c|c|cc|cc|cc|cc}
\toprule

\multirow{3}{*}{Family} &
\multirow{3}{*}{Model} &
\multirow{3}{*}{\shortstack{Params.\\(M)}} &
\multirow{3}{*}{\shortstack{Training\\Strategy}} &
\multicolumn{8}{c}{Test} \\

\cmidrule(lr){5-12}

& & & &
\multicolumn{2}{c|}{RMSE $\downarrow$} &
\multicolumn{2}{c|}{MAE $\downarrow$} &
\multicolumn{2}{c|}{Relative $L_2$ Error $\downarrow$} &
\multicolumn{2}{c}{CSI $\uparrow$} \\

\cmidrule(lr){5-6}
\cmidrule(lr){7-8}
\cmidrule(lr){9-10}
\cmidrule(lr){11-12}

& & & &
$h$ (m) & $u$ (m\,s$^{-1}$) &
$h$ (m) & $u$ (m\,s$^{-1}$) &
$h$ & $u$ &
$\tau=0.5$\,m & $\tau=5$\,m \\

\midrule

\multirow{2}{*}{Task-specific}
& U-Net & 21.89 & Scratch
& \FCpair{6.2935}{0.2412}
& \FCpair{6.5538}{0.2863}
& \FCpair{1.3596}{0.1220}
& \FCpair{1.2261}{0.1304}
& \FCpair{0.9876}{0.0955}
& \FCpair{0.9752}{0.1233}
& \FCpair{0.4854}{0.0473}
& \FCpair{0.3810}{0.0432} \\

& ConvLSTM & 11.55 & Scratch
& \FCpair{5.5575}{0.0685}
& \FCpair{6.1568}{0.0373}
& \FCpair{1.0994}{0.0220}
& \FCpair{1.1576}{0.0140}
& \FCpair{0.6952}{0.0044}
& \FCpair{0.8116}{0.0024}
& \FCpair{0.5600}{0.0044}
& \FCpair{0.4508}{0.0107} \\

\addlinespace[0.65mm]
\midrule

Neural operator
& FNO & 26.24 & Scratch
& \FCpair{3.5881}{0.0181}
& \FCpair{5.7595}{0.0079}
& \FCpair{0.8533}{0.0056}
& \FCpair{1.3208}{0.0047}
& \FCpair{0.5178}{0.0029}
& \FCpair{0.7861}{0.0007}
& \FCpair{0.5614}{0.0028}
& \FCpair{0.6004}{0.0021} \\

\addlinespace[0.65mm]
\midrule

\shortstack[l]{Spatiotemporal\\Transformer}
& EarthFormer & 8.65 & Scratch
& \cellcolor{SecondGreen}\FCpair{2.2869}{0.0161}
& \FCpair{3.8847}{0.0121}
& \cellcolor{SecondGreen}\FCpair{0.3990}{0.0037}
& \FCpair{0.7288}{0.0057}
& \cellcolor{SecondGreen}\FCpair{0.2769}{0.0005}
& \FCpair{0.5122}{0.0016}
& \FCpair{0.7866}{0.0029}
& \cellcolor{SecondGreen}\FCpair{0.7959}{0.0010} \\

\addlinespace[0.65mm]
\midrule

\multirow{4}{*}{\shortstack[l]{PDE Foundation\\Model}}
& PDE-Transformer & 46.57 & PT-FT
& \FCpair{2.3260}{0.0462}
& \cellcolor{SecondGreen}\FCpair{3.8671}{0.0401}
& \FCpair{0.4341}{0.0449}
& \cellcolor{SecondGreen}\FCpair{0.7114}{0.0104}
& \FCpair{0.2858}{0.0068}
& \cellcolor{SecondGreen}\FCpair{0.5012}{0.0052}
& \cellcolor{SecondGreen}\FCpair{0.7898}{0.0045}
& \FCpair{0.7938}{0.0046} \\

& DPOT & 27.64 & PT-FT
& \FCpair{2.7270}{0.0286}
& \FCpair{4.7250}{0.0808}
& \FCpair{0.5422}{0.0118}
& \FCpair{1.0081}{0.0260}
& \FCpair{0.3653}{0.0077}
& \FCpair{0.6362}{0.0112}
& \FCpair{0.7038}{0.0098}
& \FCpair{0.7273}{0.0062} \\

& Poseidon & 20.77 & PT-FT
& \cellcolor{BestBlue}\FCpair{\textbf{2.2332}}{0.0225}
& \cellcolor{BestBlue}\FCpair{\textbf{3.8362}}{0.0354}
& \cellcolor{BestBlue}\FCpair{\textbf{0.3817}}{0.0075}
& \cellcolor{BestBlue}\FCpair{\textbf{0.6978}}{0.0173}
& \cellcolor{BestBlue}\FCpair{\textbf{0.2721}}{0.0035}
& \cellcolor{BestBlue}\FCpair{\textbf{0.4985}}{0.0057}
& \cellcolor{BestBlue}\FCpair{\textbf{0.8004}}{0.0049}
& \cellcolor{BestBlue}\FCpair{\textbf{0.8031}}{0.0035} \\

& GPhyT & 7.01 & PT-FT
& \FCpair{2.7653}{0.0098}
& \FCpair{4.7297}{0.0079}
& \FCpair{0.6528}{0.0047}
& \FCpair{1.1403}{0.0032}
& \FCpair{0.3761}{0.0022}
& \FCpair{0.6561}{0.0011}
& \FCpair{0.6371}{0.0025}
& \FCpair{0.7009}{0.0002} \\

\addlinespace[0.65mm]
\midrule

\shortstack[l]{Observation-based\\Foundation Model}
& Prithvi-EO-2.0 & 303.62 & PT-FT
& \FCpair{2.4491}{0.0105}
& \FCpair{4.0828}{0.0446}
& \FCpair{0.4401}{0.0050}
& \FCpair{0.8271}{0.0148}
& \FCpair{0.3060}{0.0032}
& \FCpair{0.5606}{0.0072}
& \FCpair{0.7598}{0.0037}
& \FCpair{0.7763}{0.0023} \\

\bottomrule
\end{tabular}%
}
\end{table*}

\begin{table*}[!t]
\caption{\textcolor{black}{Performance comparison on the WildfireSpreadTS test set.
All classification metrics are evaluated for the active-fire class.
Scratch denotes training from random initialization, whereas PT-FT denotes pretraining followed by fine-tuning. Values are reported as the mean of three runs using different random seeds, with standard deviations in parentheses.
The best result in each metric column is highlighted in light blue and bold, while the second-best result is highlighted in light green.
}}
\label{tab:wildfirespreadts_nine_baselines}

\centering
\begingroup
\small
\setlength{\tabcolsep}{3.0pt}
\renewcommand{\arraystretch}{1.0}
\renewcommand{\arraystretch}{0.9}
\setlength{\aboverulesep}{1pt}
\setlength{\belowrulesep}{1pt}

\providecommand{\FCpair}[2]{}
\renewcommand{\FCpair}[2]{%
  \shortstack[c]{#1\\{\scriptsize(#2)}}%
}
\begin{tabular*}{\textwidth}
{@{\extracolsep{\fill}}l|l|c|c|ccccc@{}}
\toprule

\multirow{2}{*}{Family} &
\multirow{2}{*}{Model} &
\multirow{2}{*}{\shortstack{Params.\\(M)}} &
\multirow{2}{*}{\shortstack{Training\\Strategy}} &
\multicolumn{5}{c}{Test} \\

\cmidrule(lr){5-9}

& & & &
AP $\uparrow$ &
Precision $\uparrow$ &
Recall $\uparrow$ &
F1 $\uparrow$ &
IoU/CSI $\uparrow$ \\

\midrule

\multirow{3}{*}{Task-specific} & U-Net & 7.82 & Scratch &
\cellcolor{SecondGreen}\FCpair{0.4878}{0.0105} &
\cellcolor{BestBlue}\FCpair{\textbf{0.5619}}{0.0077} &
\FCpair{0.6128}{0.0110} &
\cellcolor{BestBlue}\FCpair{\textbf{0.5861}}{0.0016} &
\cellcolor{BestBlue}\FCpair{\textbf{0.4146}}{0.0016} \\

& U-TAE & 1.10 & Scratch &
\FCpair{0.3360}{0.0095} &
\FCpair{0.1464}{0.0150} &
\cellcolor{BestBlue}\FCpair{\textbf{0.8920}}{0.0096} &
\FCpair{0.2513}{0.0216} &
\FCpair{0.1438}{0.0142} \\

& ConvLSTM & 13.52 & Scratch &
\cellcolor{BestBlue}\FCpair{\textbf{0.5094}}{0.0032} &
\FCpair{0.5215}{0.0257} &
\cellcolor{SecondGreen}\FCpair{0.6324}{0.0247} &
\FCpair{0.5709}{0.0052} &
\FCpair{0.3995}{0.0051} \\

\addlinespace[0.65mm]
\midrule

Neural operator & FNO & 0.93 & Scratch &
\FCpair{0.4698}{0.0073} &
\cellcolor{SecondGreen}\FCpair{0.5569}{0.0061} &
\FCpair{0.5883}{0.0073} &
\cellcolor{SecondGreen}\FCpair{0.5721}{0.0014} &
\cellcolor{SecondGreen}\FCpair{0.4007}{0.0013} \\

\addlinespace[0.65mm]
\midrule

\shortstack[l]{Spatiotemporal\\Transformer} & EarthFormer & 8.65 & Scratch &
\FCpair{0.3731}{0.0128} &
\FCpair{0.4507}{0.0190} &
\FCpair{0.5892}{0.0092} &
\FCpair{0.5105}{0.0087} &
\FCpair{0.3427}{0.0078} \\

\addlinespace[0.65mm]
\midrule

\multirow{2}{*}{\shortstack[l]{PDE Foundation\\Model}} & PDE-Transformer & 46.57 & PT-FT &
\FCpair{0.4633}{0.0139} &
\FCpair{0.5123}{0.0121} &
\FCpair{0.6155}{0.0088} &
\FCpair{0.5592}{0.0089} &
\FCpair{0.3881}{0.0086} \\

& DPOT & 23.44 & PT-FT &
\FCpair{0.4438}{0.0009} &
\FCpair{0.5334}{0.0084} &
\FCpair{0.5925}{0.0190} &
\FCpair{0.5613}{0.0119} &
\FCpair{0.3902}{0.0115} \\

\addlinespace[0.65mm]
\midrule

\multirow{2}{*}{\shortstack[l]{Observation-based\\Foundation Model}} & VideoMAEv2 & 107.07 & PT-FT &
\FCpair{0.3547}{0.0035} &
\FCpair{0.4814}{0.0116} &
\FCpair{0.5576}{0.0136} &
\FCpair{0.5165}{0.0014} &
\FCpair{0.3482}{0.0013} \\

& Prithvi-EO-2.0 & 304.15 & PT-FT &
\FCpair{0.3540}{0.1339} &
\FCpair{0.4162}{0.0829} &
\FCpair{0.5362}{0.0613} &
\FCpair{0.4680}{0.0765} &
\FCpair{0.3076}{0.0635} \\

\bottomrule
\end{tabular*}
\endgroup
\end{table*}
\subsubsection{Analysis of experimental results}
To compare different methodological paradigms for natural hazard forecasting, we evaluate task-specific architectures, neural operators, spatiotemporal Transformers, PDE foundation models, and observation-based foundation models across FloodCastBench, FloodSimBench, LandslideCast, and WildfireSpreadTS. These benchmarks span long autoregressive flood forecasting, multi-step landslide trajectory prediction, and next-day wildfire forecasting, providing complementary tests of temporal modelling, physical-state evolution, and cross-region generalization. The forecasting performance on FloodCastBench, FloodSimBench, LandslideCast, and WildfireSpreadTS is reported in Tables~\ref{tab:scene_trajectory_results}, \ref{tab:floodsimbench_results}, \ref{tab:landslidecast_benchmark}, and \ref{tab:wildfirespreadts_nine_baselines}, respectively. 
\blue{Quantitative comparisons are based on mean scores from three runs using distinct random seeds, with standard deviations reported in parentheses.}

\textbf{No single architecture consistently dominates across natural hazard forecasting tasks.}
The leading models vary substantially across benchmarks. On FloodCastBench, GPhyT achieves the lowest in-distribution RMSE and MAE of \blue{0.0625}\,m and \blue{0.0276}\,m, respectively, followed by FNO at \blue{0.0902}\,m and \blue{0.0429}\,m. \blue{For the 1-day zero-shot forecasts in Mozambique, GPhyT achieves the lowest RMSE and MAE (0.0902 and 0.0384\,m, respectively), followed by FNO (0.1023 and 0.0457\,m). In the 2-day zero-shot transfer evaluation, GPhyT records the lowest RMSE (0.1657\,m) and FNO the lowest MAE (0.0715\,m).} The remaining models exhibit substantially larger errors. 

The ranking changes on FloodSimBench. \blue{Prithvi-EO-2.0} achieves the lowest RMSE of \blue{0.0647}\,m, followed by \blue{GPhyT at 0.0659\,m}. \blue{DPOT} achieves the lowest MAE of \blue{0.0158}\,m and \blue{Prithvi-EO-2.0} ranks second at \blue{0.0169}\,m. On LandslideCast, Poseidon achieves the lowest RMSE for both flow depth $h$ and velocity $u$, at \blue{2.2332}\,m and \blue{3.8362}\,m\,s$^{-1}$, \blue{followed by EarthFormer for $h$ at 2.2869\,m and PDE-Transformer for $u$ at 3.8671\,m\,s$^{-1}$}. Poseidon also yields the lowest relative $L_2$ errors of \blue{0.2721 and 0.4985}; EarthFormer ranks second for $h$ at 0.2769, whereas PDE-Transformer ranks second for $u$ at \blue{0.5012}. On WildfireSpreadTS, ConvLSTM achieves the highest AP of \blue{0.5094}, followed by \blue{U-Net at 0.4878}. \blue{Additionally, standard deviations across random seeds vary among models.}

The qualitative results in the lower panels of Figure~\ref{fig:visualization_forecasting} further support the quantitative findings. Poseidon, ConvLSTM, and GPhyT successfully recover the dominant spatiotemporal evolution of landslide runout, wildfire extent, and flood water depth, respectively. The predicted spatial patterns remain broadly consistent with the targets across the three tasks. However, for flood forecasting, errors become progressively more pronounced at longer lead times, reflecting the accumulation of prediction errors during long-horizon autoregressive rollout.

Individual models therefore exhibit markedly different strengths across hazards. GPhyT \blue{leads on FloodCastBench but ranks lower on LandslideCast}; Poseidon dominates LandslideCast but performs poorly on FloodSimBench; and PDE-Transformer is highly competitive on FloodSimBench and WildfireSpreadTS but performs poorly on FloodCastBench. Thus, no individual architecture or model family consistently dominates natural hazard forecasting.

\textbf{Pretrained foundation models are particularly competitive under long autoregressive forecasting.}
The four benchmarks represent distinct temporal prediction regimes. WildfireSpreadTS uses five consecutive days of observations to predict the following day's fire distribution, constituting a direct one-step forecasting task. LandslideCast predicts eight future states without standard state-feedback autoregression: most models predict the full trajectory jointly, PDE-Transformer and Poseidon query multiple lead times from the same initial state, and ConvLSTM rolls out through recurrent hidden states. FloodSimBench instead uses a 67-step autoregressive rollout, while FloodCastBench extends forecasting to 287 autoregressive steps; its 2-day Mozambique evaluation corresponds to approximately 575 steps.

Model rankings vary systematically across these temporal settings. For one-step WildfireSpreadTS forecasting, task-specific models achieve the best value for every reported classification metric. On LandslideCast, Poseidon ranks first across all eight regression and CSI metrics. Under the 67-step FloodSimBench rollout, \blue{pretrained foundation models} achieve the best result in five of the six reported metrics. \blue{PDE foundation models lead four of these metrics. DPOT achieves the lowest MAE, Poseidon the highest CSI at $\tau=0.05$\,m, and GPhyT the highest CSI at $\tau=0.1$ and $0.5$\,m. Prithvi-EO-2.0 achieves the lowest RMSE.} Under FloodCastBench, GPhyT achieves the best value in \blue{10 of the} 12 in-distribution and zero-shot metric columns. These results indicate that pretrained foundation models are particularly competitive for forecasting sustained physical-state evolution.

Longer forecasts nevertheless remain affected by error accumulation. For GPhyT, extending the Mozambique forecast from 1 to 2 days increases RMSE from \blue{0.0902 to 0.1657}\,m (\blue{$+83.7\%$}) and MAE from \blue{0.0384 to 0.0721}\,m (\blue{$+87.8\%$}), while CSI decreases by \blue{20.8\%} at $\tau=0.05$\,m and \blue{25.4\%} at $\tau=0.5$\,m. FNO exhibits a similar deterioration, with RMSE and MAE increasing by \blue{74.7\% and 56.5\%}, respectively. Long-horizon stability therefore remains a distinct challenge even for the strongest forecasting models.

\textbf{PDE foundation models are \blue{often} better aligned with process forecasting than observation-based foundation models.}
Across the four benchmarks, the strongest PDE foundation models \blue{often} outperform the evaluated observation-based foundation models on the principal forecasting metrics. On FloodCastBench, GPhyT achieves an in-distribution RMSE and MAE of \blue{0.0625}\,m and \blue{0.0276}\,m, compared with \blue{1.1907}\,m and \blue{0.6862}\,m for Prithvi-EO-2.0, corresponding to error reductions of \blue{94.8\% and 96.0\%}. The advantage persists under zero-shot Mozambique forecasting, where GPhyT achieves RMSE/MAE values of \blue{0.0902/0.0384}\,m at 1 day and \blue{0.1657/0.0721}\,m at 2 days, compared with \blue{0.7042/0.3413}\,m and \blue{0.8126/0.3987}\,m for Prithvi-EO-2.0. Furthermore, GPhyT consistently outperforms the other PDE foundation models \blue{on FloodCastBench}, suggesting that its Euler-style residual prediction of state increments may be more effective for 5-min flood forecasting than directly estimating the next state adopted by the other PDE foundation models.

\blue{On FloodSimBench, DPOT achieves the lowest MAE (0.0158\,m), 6.5\% lower than that of Prithvi-EO-2.0 (0.0169\,m). Prithvi-EO-2.0 achieves the lowest RMSE (0.0647\,m), followed by GPhyT (0.0659\,m).} On LandslideCast, Poseidon achieves lower RMSE and relative $L_2$ errors than Prithvi-EO-2.0 for both $h$ and $u$. Even on observation-derived WildfireSpreadTS, PDE-Transformer achieves an AP of \blue{0.4633}, compared with \blue{0.3547} for VideoMAEv2 and \blue{0.3540} for Prithvi-EO-2.0.

These results \blue{suggest} that alignment between pretraining and downstream state evolution can be more important than similarity in observation modality. PDE foundation models are pretrained on evolving dynamical systems, providing representations that are often better aligned with trajectory prediction and physical-state evolution, whereas observation-based foundation models primarily capture spatial, spectral, and visual structure.

\textbf{Pretraining may not guarantee improved cross-region transfer in natural hazard forecasting.}
FloodCastBench provides a direct evaluation of cross-region generalization by testing models zero-shot on Mozambique after training or fine-tuning on data from Australia, Pakistan, and the UK. GPhyT achieves exceptional transfer performance, with RMSE/MAE values of \blue{0.0902/0.0384}\,m for the 1-day forecast and \blue{0.1657/0.0721}\,m for the 2-day forecast. Nevertheless, the scratch-trained FNO \blue{achieves the second-lowest RMSE at both forecast horizons and the second-lowest MAE at 1 day, while attaining the lowest MAE at 2 days}, with RMSE/MAE values of \blue{0.1023/0.0457}\,m and \blue{0.1787/0.0715}\,m, respectively, outperforming the pretrained PDE-Transformer, DPOT, Poseidon, and Prithvi-EO-2.0 on both regression metrics.

These results suggest that pretraining alone may be insufficient to ensure stronger cross-region generalization. The strong performance of the scratch-trained FNO indicates that successful transfer also depends on the compatibility between architectural inductive biases, learned representations, and the downstream flood dynamics.

\textbf{Spatiotemporal foundation models appear to benefit from richer temporal context.}
FloodCastBench and FloodSimBench provide an informative contrast in temporal conditioning. FloodCastBench adopts a Markov-style formulation based primarily on a single current hazard state, whereas FloodSimBench conditions each prediction on five preceding water-depth states and six rainfall states. Relative to FNO on \blue{the FloodCastBench in-distribution test}, only GPhyT reduces both RMSE and MAE, by \blue{0.0277}\,m and \blue{0.0153}\,m, respectively. In contrast, PDE-Transformer increases RMSE/MAE by \blue{1.2484/0.8241}\,m, DPOT by \blue{0.8507/0.4757}\,m, Poseidon by \blue{0.4467/0.2358}\,m, and Prithvi-EO-2.0 by \blue{1.1005/0.6433}\,m.

The pattern changes markedly on FloodSimBench. Relative to FNO, \blue{DPOT reduces RMSE/MAE by 0.0074/0.0053\,m, and Prithvi-EO-2.0 reduces them by 0.0190/0.0042\,m. GPhyT and PDE-Transformer reduce RMSE by 0.0178 and 0.0037\,m, respectively.} This contrast suggests that richer temporal conditioning may help spatiotemporal foundation models exploit learned representations of state evolution more effectively.

\begin{figure*}[t!]
    \centering
    \includegraphics[width=\linewidth]{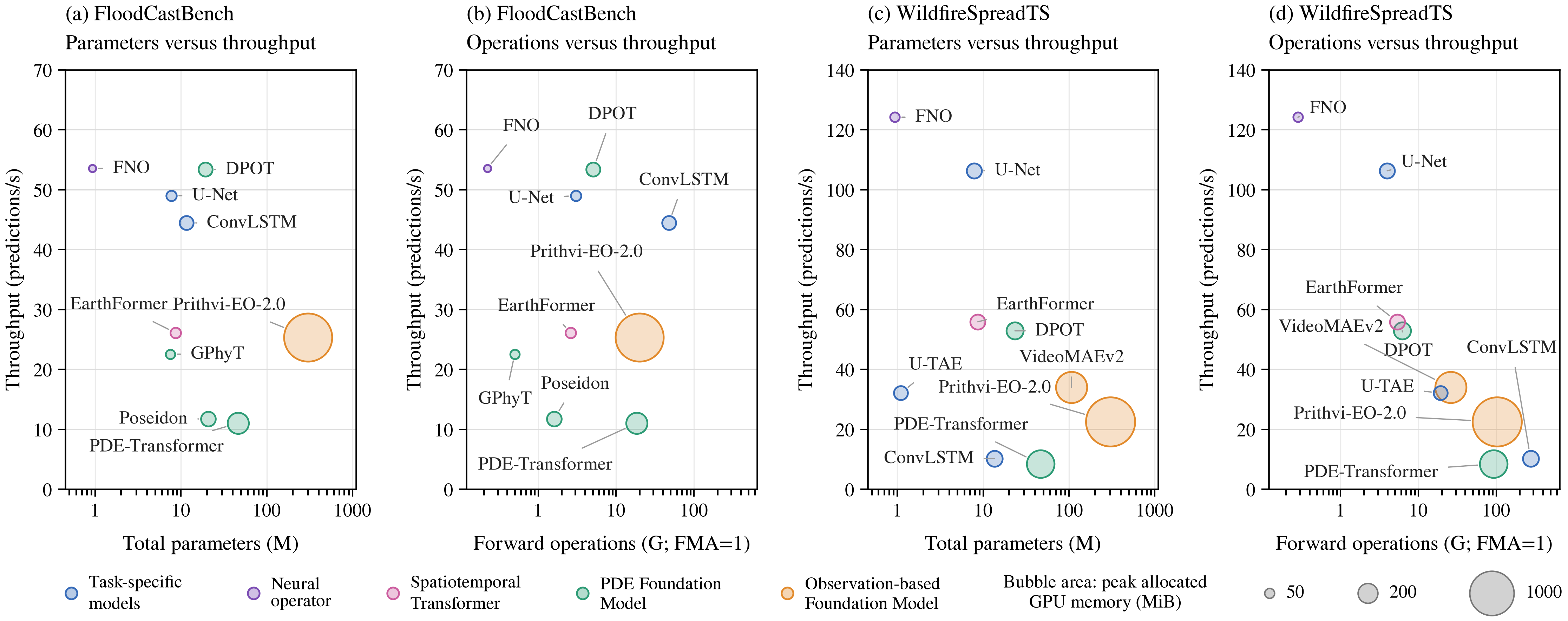}
  \caption{\blue{\textbf{Computational efficiency of different forecasting models.} Panels (a, b) and (c, d) show results for FloodCastBench and WildfireSpreadTS, respectively.
The x-axis represents total parameters (M) in (a, c) and estimated forward operations (G; FMA=1) in (b, d), using logarithmic scales.
The y-axis shows throughput in predictions/s, where one prediction produces a complete $128 \times 128$ output map.
Input sizes are $1 \times 3 \times 128 \times 128$ for FloodCastBench and $5 \times 40 \times 128 \times 128$ for WildfireSpreadTS.
Bubble area represents peak allocated GPU memory (MiB), and colors distinguish model families.
All models within each dataset are evaluated using the same profiling protocol on the same GPU device: an NVIDIA RTX A6000 for FloodCastBench and an NVIDIA A40 for WildfireSpreadTS.
Throughput may be affected by variations in resource availability and is not hardware-normalized across datasets.}}
    \label{fig:efficiency}
\end{figure*}

\textbf{More input modalities do not guarantee better forecasting performance for foundation models.}
The four benchmarks differ markedly in input dimensionality, modality composition, and temporal structure. WildfireSpreadTS provides particularly rich conditioning, combining five consecutive days of 40-channel inputs, yet the strongest results are achieved by the task-specific models rather than the evaluated foundation models. By contrast, FloodSimBench conditions predictions on five preceding water-depth states and six rainfall fields, under which several spatiotemporal foundation models outperform FNO.

\blue{Although these cross-benchmark comparisons do not isolate the effect of input richness, they suggest that foundation model performance may depend more on the dynamical relevance and temporal organization of inputs than on their quantity alone. Additional variables may provide limited benefits when they introduce redundant, noisy, or weakly informative signals about future hazard evolution. The value of complementary inputs also depends on how effectively models capture the temporal relationships between evolving hazard states and external forcings while integrating static environmental attributes. Thus, the development of foundation models for natural hazard forecasting should be guided by controlled within-dataset ablations to identify informative modality combinations and assess how individual inputs and their interactions contribute to forecasting performance.}

\textbf{Increasing model scale does not consistently improve forecasting performance.}
On FloodCastBench, GPhyT achieves the best performance with only 7.50M parameters, whereas the 303.36M-parameter Prithvi-EO-2.0 produces substantially larger errors. 
On LandslideCast, the 20.77M-parameter Poseidon achieves the best results across all reported metrics, while the 8.65M-parameter EarthFormer remains highly competitive with the 303.62M-parameter Prithvi-EO-2.0. On WildfireSpreadTS, the 13.52M-parameter ConvLSTM achieves the highest AP of \blue{0.5094}, compared with  \blue{0.3547} for the 107.07M-parameter VideoMAEv2 and \blue{0.3540} for the 304.15M-parameter Prithvi-EO-2.0.

\blue{These results show that increasing model capacity alone does not consistently improve natural hazard forecasting. Instead, predictive performance appears to depend more on the alignment of temporal formulations, architectural inductive biases, and pretraining domains with the underlying hazard dynamics. On FloodCastBench, for example, GPhyT employs an Euler-style update to predict changes relative to the current water-depth field at each 5-min step, which may be advantageous when consecutive states differ only modestly. These findings suggest that model design should account for the underlying hazard dynamics, while the benefits of increasing model scale should be evaluated through controlled comparisons within model families under consistent training and evaluation settings.}

\textbf{Forecasting skill varies across hazard-depth regimes.}
CSI reveals clear differences in model performance across shallow and deep hazard states. On FloodSimBench, ConvLSTM performs best at the shallowest threshold, achieving a CSI of \blue{0.2052} at $\tau=0.01$\,m. \blue{Poseidon leads at $\tau=0.05$\,m (0.2037), and GPhyT leads at $\tau=0.1$ and $0.5$\,m (0.1921 and 0.1387, respectively).} This shift indicates that models effective at delineating shallow inundation are not necessarily the strongest at predicting deeper flood states.

FloodCastBench shows greater consistency across depth regimes, with GPhyT achieving the highest CSI at both $\tau=0.05$ and 0.5\,m for the in-distribution test and \blue{the 1-day zero-shot} Mozambique forecasts. On LandslideCast, Poseidon similarly remains strongest as the flow-depth threshold increases from 0.5 to 5\,m, with CSI values of \blue{0.8004 and 0.8031}, while EarthFormer and PDE-Transformer also retain high performance at the deeper threshold. In contrast, U-Net decreases from \blue{0.4854 to 0.3810} and ConvLSTM from \blue{0.5600 to 0.4508}.

These results show that forecasting models differ not only in overall accuracy, but also in their ability to maintain spatial skill across hazard depths. Thus, reliable natural hazard forecasting requires models that maintain consistent predictive skill across different hazard-depth regimes.

Taken together, these benchmarks show that progress in natural hazard forecasting depends less on model scale or input dimensionality than on the alignment between model representations, temporal context, and hazard dynamics. No single architecture is universally optimal: task-specific models remain competitive for direct one-step prediction, whereas dynamics-based foundation models perform strongly on several multi-step and long-autoregressive tasks, although error accumulation remains a major limitation at longer horizons. PDE foundation models are {often} better aligned with physical-state evolution than observation-based foundation models, whereas cross-region generalization remains sensitive to architectural inductive biases and downstream dynamics. Richer temporal context \blue{may} further benefit spatiotemporal foundation models, whereas additional input modalities or greater model scale do not necessarily improve forecasting performance. Performance also varies across hazard-depth regimes, highlighting the need for models that remain reliable across both shallow and deep hazard states. Overall, future forecasting systems should prioritize dynamics-aligned representations, structured temporal conditioning, long-horizon stability, and robust generalization across regions and hazard depths.

\subsubsection{\blue{Computational Efficiency Analysis}}
\blue{Figs.~\ref{fig:efficiency}(a) and \ref{fig:efficiency}(c) examine the relationship between model capacity and inference throughput on FloodCastBench and WildfireSpreadTS, respectively. FNO combines a small parameter count with high throughput on both datasets, consistent with its compact architecture and truncated spectral representations. On FloodCastBench, DPOT achieves throughput comparable to FNO despite having substantially more parameters. In contrast, Prithvi-EO-2.0 has considerably higher parameter and GPU memory requirements but exhibits lower throughput on both datasets. The variation among PDE foundation models further indicates that model capacity alone does not determine inference efficiency.}

\blue{Figs.~\ref{fig:efficiency}(b) and \ref{fig:efficiency}(d) compare estimated forward computational operations with inference throughput. On FloodCastBench, DPOT requires 3.18 times as many operations as Poseidon yet achieves 4.55 times its observed throughput. Conversely, GPhyT requires 83.6\% fewer operations than U-Net but exhibits lower throughput. A similar pattern is observed on WildfireSpreadTS, where PDE-Transformer requires fewer operations than ConvLSTM but achieves lower throughput. These comparisons show that theoretical operation counts do not directly translate into inference speed, which also depends on architectural design and implementation characteristics.}

\blue{Computational efficiency varies considerably across model architectures, including among foundation models. Neither parameter count nor estimated forward operations alone provides a complete measure of inference efficiency. A comprehensive assessment therefore requires consideration of computational complexity, measured throughput, and GPU memory requirements.}

\section{Perspectives}
\label{sec:perspectives}

Our results suggest that the next advance in natural hazard intelligence is unlikely to arise from scaling a single universal model. Across monitoring and forecasting, performance depends strongly on the hazard, sensing configuration, temporal context, pretraining domain, and downstream adaptation. We therefore envisage \textbf{HazardX-Agent} as an agentic layer over HazardX, in which multimodal foundation models and scientific tools are organized as reusable skills for end-to-end hazard monitoring, forecasting, and decision support. \blue{Informed by the scientific and operational demands of natural hazard applications, we further identify physical consistency, causality, uncertainty awareness, and trustworthiness as key open challenges for the future development and evaluation of HazardX-Agent.}

\subsection{Agentic Natural Hazard Intelligence}

AI agents provide a natural mechanism for connecting otherwise fragmented hazard workflows. Rather than requiring one backbone to solve every task, HazardX-Agent could decompose an event into a sequence of verifiable operations: retrieving and quality-controlling Earth observations and environmental forcings, constructing a geospatial state, selecting appropriate monitoring or forecasting models, executing predictions, evaluating their reliability, and communicating the resulting hazard information. Recent agentic systems have demonstrated the value of reasoning--action loops, external tool use, and reusable skill libraries, while emerging work in remote sensing highlights the importance of geospatially grounded planning and trajectory-level verification~\cite{yao2023react,wang2024voyager,talemi2026agentic}.

The core skill library should be centred on multimodal foundation models: EO foundation models for hazard detection and change analysis, and dynamics-based foundation models for process forecasting, complemented by numerical models, retrieval systems and domain-specific operators. Such modularity is particularly important given the absence of a universally optimal model in HazardX-Bench. HazardX-Agent could instead select and compose models according to the available modalities, hazard type, forecast horizon, and operational objective. In turn, \blue{future extensions of} HazardX-Bench could \blue{assess} complete agent trajectories, including task decomposition, tool selection, geospatial validity, physical consistency, uncertainty, and final prediction quality.

\subsection{Physical Consistency and Causality}

Agentic orchestration does not remove the need for scientific constraints; it makes their explicit verification more important. Future hazard foundation models \blue{could} encode physical knowledge during pretraining, adaptation, or inference rather than relying solely on statistical fit. Physics-aware learning provides several routes, including physically informed data, governing-equation losses, physics-embedded architectures, and hybrid numerical--learning systems~\cite{xu2025physics}. Physical priors can also improve EO representation learning, as illustrated by radiometrically informed pretraining in PhySwin~\cite{tang2025physwin}, while hard projection provides a stronger mechanism for enforcing conservation laws in dynamical prediction~\cite{xu2025physically}.

For HazardX-Agent, \blue{systematic verification of physical consistency remains an open challenge}. Flood forecasts should satisfy mass conservation, boundary forcing, and topographic connectivity; landslide forecasts should remain compatible with terrain, material properties, and mass transport; and wildfire evolution should respond plausibly to wind, fuel, and moisture conditions. Beyond consistency, models should be evaluated causally. Controlled perturbations of rainfall, inflow, wind, fuel moisture, or material parameters should produce physically meaningful responses rather than expose dependence on spurious correlations. Causal discovery and intervention-based diagnostics provide a principled framework for such tests~\cite{runge2023causal}. Physical and causal evaluation should consequently become first-class components of natural hazard monitoring and forecasting, rather than auxiliary diagnostics applied after prediction.

\subsection{Uncertainty-aware Decision Support}

Operational hazard intelligence requires distributions over plausible futures rather than a single deterministic map. \blue{Future implementations of} HazardX-Agent \blue{could} propagate uncertainty throughout the complete workflow, from sensor and state-estimation uncertainty to forcing, model, and scenario uncertainty. \blue{Their outputs could} therefore include probabilistic hazard fields, trajectory ensembles, and threshold-exceedance probabilities. Recent probabilistic weather models demonstrate that generative learning can produce realistic ensembles and improve prediction of extreme events~\cite{price2025gencast}. Physics-consistent probabilistic models further provide a route to representing uncertainty without abandoning governing constraints~\cite{xu2025physically}.

\blue{Uncertainty estimates could also guide the behaviour of the agent.} When confidence is low, HazardX-Agent could retrieve additional observations, compare independent models, expand an ensemble, or defer the result for expert review.  \blue{Future evaluations of HazardX-Agent could} therefore extend beyond deterministic accuracy to evaluate calibration, coverage, sharpness, probabilistic event scores, and reliability as functions of forecast lead time and hazard intensity. 

\subsection{Trustworthy Open Infrastructure}

The operational value of HazardX-Agent \blue{would depend} on the trustworthiness of its core skills, particularly multimodal foundation models. Reliability should be strengthened jointly at the model, data, and optimization levels. \blue{Future evaluations could assess robustness to missing modalities, sensor and geographic shifts, and extreme conditions, alongside physical consistency and predictive calibration.} Pretraining and evaluation data should encompass diverse hazards, regions, sensing conditions, and event intensities, supported by explicit provenance and rigorous quality control. Robust and efficient fine-tuning and continual-learning strategies are further needed to adapt foundation models to evolving observations and environmental conditions without compromising previously acquired capabilities. Reliability should therefore be assessed not only through average predictive accuracy, but also under incomplete observations, rare extremes, and previously unseen environments.

\blue{Trustworthiness should extend beyond individual models to the complete HazardX-Agent workflow.} Responsible deployment requires safeguards against geographic bias, privacy risks, malicious inputs, and inappropriate automation~\cite{ghamisi2025responsible}, together with transparent data provenance, versioned models and preprocessing pipelines, reproducible benchmarks, and explicit documentation of intended use and known limitations. Agent executions should preserve the provenance of observations, model versions, tool calls, intermediate products, and uncertainty estimates to ensure reproducibility and auditability. In high-stakes applications, uncertain, physically inconsistent or out-of-distribution cases should trigger abstention or human review rather than autonomous action.

Taken together, these directions recast multimodal foundation models from standalone detectors or predictors into reusable scientific capabilities within an \textit{observe--reason--simulate--verify--quantify--communicate} loop. HazardX-Agent provides a pathway towards integrated and increasingly automated natural hazard intelligence, but its ultimate value will depend on the reliability of the entire decision chain under incomplete observations, distribution shifts, extreme events, and uncertain futures.



\section{Conclusions}
\label{sec:comments}

This work introduced \textbf{HazardX}, a unified framework for multimodal foundation models in natural hazard monitoring and forecasting. HazardX-Monitoring synthesizes heterogeneous EO data and monitoring methods within a common multimodal paradigm, whereas HazardX-Forecasting establishes a general formulation for predicting hazard evolution from dynamic states and forcings together with static environmental attributes. Building on these formulations, \blue{HazardX-Bench offers a comprehensive assessment of natural hazard monitoring and forecasting across floods, landslides, and wildfires, with each component evaluated independently.} The monitoring benchmark covers task-specific segmentation and bi-temporal change-detection models, general-purpose vision foundation models, and EO foundation models, whereas the forecasting benchmark includes task-specific models, neural operators, spatiotemporal Transformers, PDE foundation models, and observation-based foundation models.

The benchmark reveals several consistent findings. Specifically, for natural hazard monitoring:

\begin{itemize}

    \item \textbf{No single architecture or model scale is universally optimal.}
    Performance is strongly dataset- and task-dependent, even within the same hazard category, and increasing model capacity does not consistently improve performance. Small- or medium-sized models can match or outperform substantially larger variants.

    \item \textbf{The benefits of bi-temporal modelling and foundation-model pretraining depend on effective temporal interaction and downstream adaptation, respectively.}
    Explicit bi-temporal modelling is competitive but not universally superior, with its effectiveness determined largely by the quality of temporal interaction. Foundation models provide transferable representations but do not consistently outperform task-specific models, and their effectiveness depends on pretraining--task alignment and downstream adaptation.

    \item \textbf{Dataset difficulty and class separability strongly affect performance.}
    Data separability, class imbalance, Precision--Recall trade-offs, and error structure remain important determinants of monitoring performance.

\end{itemize}

For natural hazard forecasting:

\begin{itemize}

    \item \textbf{No single architecture is universally optimal; pretrained foundation models are particularly competitive in long autoregressive forecasting.}
    Task-specific models remain competitive for direct one-step prediction, whereas dynamics-based foundation models perform strongly on multi-step and long-horizon autoregressive tasks, although error accumulation remains a major limitation at longer horizons.

    \item \textbf{PDE foundation models are \blue{often} better aligned with process forecasting than observation-based foundation models, but pretraining does not guarantee improved cross-region transfer.}
    Cross-region transfer remains sensitive to architectural inductive biases, learned representations, and downstream hazard dynamics.

    \item \textbf{Richer temporal context \blue{may} benefit spatiotemporal foundation models, whereas additional modalities or greater model scale do not necessarily improve forecasting performance.}
    The value of richer inputs depends on their dynamical relevance and temporal organization, \blue{while the benefits of model scaling may depend on the alignment of model architectures and pretrained representations with the underlying hazard dynamics}.

    \item \textbf{Forecasting skill varies across hazard-depth regimes.}
    Robust forecasting therefore requires predictive skill across hazard-depth regimes and forecast horizons.

\end{itemize}

These results reveal no universally dominant architecture or model scale; instead, performance depends strongly on hazard characteristics, sensing configuration, temporal context, pretraining domain, and downstream adaptation. \blue{Computational efficiency also varies considerably across models in both hazard monitoring and forecasting.} These motivate HazardX-Agent as \blue{a perspective on the future development of modular hazard intelligence}, in which multimodal foundation models \blue{could} be selected and composed according to the available observations, hazard type, forecast horizon, and operational objective, linking monitoring, forecasting, verification, uncertainty assessment, and communication within a coherent workflow.

However, several limitations remain. HazardX currently focuses on floods, landslides, and wildfires, reflecting the comparatively mature data and modelling resources available for these hazards. Extending the framework to earthquakes, tsunamis, volcanic activity, droughts, and severe storms will require broader and more representative datasets, particularly for rare and extreme events. More general multimodal foundation models must also accommodate heterogeneous sensors, spatial and temporal resolutions, missing observations, and disparate physical variables while preserving modality-specific information~\cite{zhu2026foundations}. Beyond EO and physical variables, future systems should further integrate language-based information, including emergency bulletins, field reports, news, and georeferenced social-media observations, with remote-sensing and process data to support more comprehensive hazard understanding and decision support~\cite{li2024vision,wang2026disasterm3}. For forecasting, the continued reliance on simulation-derived data creates a persistent gap between numerical trajectories and real hazard evolution, motivating closer integration of EO-based state estimation, data assimilation, field observations, and process models. \blue{While HazardX-Bench does not quantitatively assess physical consistency or uncertainty calibration,} operational deployment will also require robust cross-region transfer, physically consistent predictions~\cite{xu2025physically}, calibrated uncertainty~\cite{price2025gencast}, transparent data and model provenance, and appropriate human oversight~\cite{ghamisi2025responsible}. Future progress should therefore be judged not only by benchmark accuracy, but by the reliability of the complete hazard-information chain under incomplete observations, distribution shifts, extreme events, and uncertain futures.



\section*{Appendix: Dataset and Experiment Setup} 

\subsection{Natural Hazard Monitoring}
\subsubsection{\textcolor{black}{Dataset Selection Criteria and Rationale}}
\label{subsubsec:Selection}

\textcolor{black}{To ensure a transparent, reproducible, and extensible benchmark design, we adopt a two-stage dataset selection strategy consisting of dataset-level eligibility screening and benchmark-level complementarity assessment.}

\textcolor{black}{Dataset-level eligibility. Candidate datasets are first screened according to five criteria: (C1) task relevance, requiring spatially explicit annotations suitable for disaster extent segmentation or event-induced change detection; (C2) public accessibility, requiring that the imagery and corresponding annotations can be obtained through publicly documented access channels; (C3) licensing and usage compatibility, requiring clearly documented conditions that permit academic benchmarking and publication of evaluation results; (C4) sample sufficiency, requiring at least 20 annotated training samples and an independent evaluation split, with smaller datasets explicitly treated as limited-data scenarios; and (C5) annotation and experimental reproducibility, requiring documented label definitions, image–annotation correspondence, and reproducible preprocessing and data partitioning.}

\textcolor{black}{Benchmark-level complementarity. Datasets satisfying the eligibility criteria are further assessed according to their complementary contributions to the benchmark. Specifically, we consider six dimensions: (i) hazard type, (ii) monitoring task, (iii) sensing modality, (iv) temporal configuration, (v) spatial resolution, and (vi) dataset scale. These dimensions are evaluated collectively rather than requiring each dataset to provide every sensing modality or task. This strategy aims to avoid unnecessary redundancy while retaining heterogeneous monitoring scenarios that reveal different model capabilities and limitations.}

\textcolor{black}{Following this framework, HazardX-Bench includes six monitoring datasets covering landslides, wildfires, and floods, with two datasets representing each hazard category.}
\textcolor{black}{Together, these datasets cover complementary observation conditions and prediction tasks, allowing systematic comparison of task-specific models, general-purpose vision foundation models, and EO foundation models under heterogeneous disaster-monitoring settings. Table~\ref{tab:monitoring_selection} summarizes the selection rationale and complementary role of each
monitoring dataset.  Importantly, the selected datasets are intended to form a representative and extensible evaluation suite rather than an exhaustive collection of all available disaster-monitoring datasets. Additional datasets can be incorporated through the same eligibility criteria when they introduce complementary hazard types, sensing modalities, temporal configurations, geographic conditions, or monitoring tasks.}

\begin{table*}[!t]
\centering
\caption{\textcolor{black}{Selection Rationale and Complementary Roles of the Six Monitoring Datasets in HazardX-Bench}}
\label{tab:monitoring_selection}
\renewcommand{\arraystretch}{1.15}
\setlength{\tabcolsep}{4pt}
\footnotesize
\begin{tabular}{p{2.0cm} p{1.2cm} p{2.0cm} p{11.2cm}}
\hline
Dataset &
Hazard &
Task &
Selection Rationale and Complementary Role \\
\hline

Landslide4Sense &
Landslide &
Semantic segmentation &
Provides a large-scale landslide segmentation benchmark
integrating Sentinel-2 multispectral imagery with elevation
and slope information, enabling evaluation of spectral--topographic
feature fusion and pixel-level landslide delineation. \\

\hline

LANDREF &
Landslide &
Change detection &
Introduces multitemporal optical, SAR, and topographic
observations for landslide change detection, complementing
Landslide4Sense in terms of task formulation, temporal
information, and cross-sensor fusion. \\

\hline

FLOGA &
Wildfire &
Change detection &
Provides a comparatively large wildfire monitoring benchmark
with burned-area annotations, supporting evaluation of
event-induced surface changes across diverse wildfire scenes. \\

\hline

S2-WCD &
Wildfire &
Change detection &
Offers a limited-data, bi-temporal Sentinel-2 change detection
scenario, complementing FLOGA by assessing model adaptability
and robustness under constrained training data availability. \\

\hline

CAU-Flood &
Flood &
Change detection &
Provides a large-scale cross-modal flood change detection
benchmark using pre-event Sentinel-2 optical imagery and
post-event Sentinel-1 SAR observations, enabling evaluation
of heterogeneous sensor alignment and cross-modal feature
fusion. \\

\hline

FloodPlanet &
Flood &
Semantic segmentation &
Provides high-resolution PlanetScope imagery with manually
delineated flood masks, complementing CAU-Flood through
fine-grained inundation mapping and a different monitoring
task and spatial resolution. \\

\hline
\end{tabular}
\end{table*}

\subsubsection{Dataset Splits}
\label{subsubsec:dataset_split}

To comprehensively evaluate model performance in remote sensing-based natural disaster mapping, we benchmarked 20 models on six representative datasets covering three major disaster categories: landslides (Landslide4Sense and LANDREF), wildfires (FLOGA and S2-WCD), and floods (CAU-Flood and FloodPlanet). These datasets vary considerably in sample size, sensing modality, temporal configuration, and task formulation. To ensure fair comparisons, all models evaluated on the same dataset use identical data splits, input data, and training and evaluation protocols; only the input channel organization is adjusted when required by different model architectures. The training, validation, and test splits, together with the corresponding input configurations, are summarized in Table~\ref{tab:dataset_setting}. This diverse benchmark enables a systematic evaluation of model applicability and generalization across semantic segmentation, bi-temporal change detection, and multimodal remote sensing scenarios.

\begin{table*}[t]
    \centering
    \caption{Dataset splits and input configurations for different disaster monitoring scenarios.}
    \label{tab:dataset_setting}
    \renewcommand{\arraystretch}{1.25}
    \setlength{\tabcolsep}{4.5pt}
    \begin{tabularx}{\textwidth}{
        >{\centering\arraybackslash}p{1.15cm}
        >{\centering\arraybackslash}p{2.0cm}
        >{\centering\arraybackslash}p{1.1cm}
        >{\centering\arraybackslash}p{1.1cm}
        >{\centering\arraybackslash}p{1.4cm}
        >{\centering\arraybackslash}p{2.65cm}
        >{\centering\arraybackslash}p{1.45cm}
        >{\centering\arraybackslash}X
    }
        \toprule
        Disaster &
        Dataset &
        Train &
        Val. &
        Test &
        Input Modality &
        Single-stream &
        Dual-stream \\
        \midrule

        Landslide &
        Landslide4Sense &
        3,799 &
        245 &
        800 &
        S2 + DEM + Slope &
        14 &
        -- \\

        Landslide &
        LANDREF &
        355 &
        88 &
        \makecell{76\blue{$^{a}$}\\(+44 Gen.)\blue{$^{b}$}} &
        S2 + S1 + DEM + Slope &
        34 &
        18 / 18 \\

        \midrule

        Wildfire &
        FLOGA &
        874 &
        304 &
        204 &
        S2 &
        18 &
        9 / 9 \\

        Wildfire &
        S2-WCD &
        28 &
        5 &
        8 &
        S2 &
        24 &
        12 / 12 \\

        \midrule

        Flood &
        CAU-Flood &
        15,231 &
        -- &
        3,071 &
        \makecell{Pre: S2\\Post: S1-VV} &
        5 &
        4 / 4 \\

        Flood &
        FloodPlanet &
        269 &
        50 &
        47 &
        PlanetScope &
        4 &
        -- \\

        \bottomrule
    \end{tabularx}

    \vspace{2pt}
    \footnotesize
    \raggedright
    Note: 
    ``Single-stream'' denotes the number of input channels after early
    fusion of bi-temporal observations.
    In ``Dual-stream'', $C_{\mathrm{pre}}/C_{\mathrm{post}}$ denotes
    the numbers of channels for the pre- and post-event branches,
    respectively. ``--'' indicates that the corresponding configuration
    is not applicable. \blue{VV denotes vertical transmit and vertical receive polarization.} \blue{For LANDREF, $^{a}$ denotes 76 spatially held-out patches from landslide events represented in the training set, and $^{b}$ denotes 44 patches from events that are spatially and temporally independent of the training data. Gen. denotes the generalization subset.}
\end{table*}

\subsubsection{Input Modalities and Channel Configuration}
\label{subsubsec:input_channels}

The six datasets differ substantially in sensing modality, spectral composition, and temporal configuration. The input data considered in this study include Sentinel-2 multispectral optical imagery, Sentinel-1 SAR observations, DEM, slope data, and PlanetScope multispectral imagery. Accordingly, the input channels are configured for each dataset to preserve the available remote sensing information while ensuring compatibility with both single-stream segmentation and dual-stream change detection models. 

For Sentinel-2 imagery, the spectral bands used in this study follow the order B01, B02, B03, B04, B05, B06, B07, B08, B8A, B09, B10, B11, and B12. These bands correspond to the coastal aerosol, blue, green, red, three vegetation red-edge, broad near-infrared, narrow near-infrared, water-vapor, cirrus, and two short-wave infrared bands, respectively. Dataset-specific subsets are selected according to the available data and experimental configuration.

Landslide4Sense is a single-temporal semantic segmentation dataset with 14 input channels, comprising 12 Sentinel-2 spectral bands and two terrain-related channels, DEM and slope. These channels are directly used as model input without temporal fusion.

LANDREF is a bi-temporal multimodal dataset for landslide change detection. For each temporal observation, we retain ten Sentinel-2 bands (B02, B03, B04, B05, B06, B07, B08, B8A, B11, and B12) and six Sentinel-1-derived SAR features (gVV, gVH, COHVV, ALPHA, ANISOTROPY, and ENTROPY). DEM and slope are additionally included as static terrain information. For single-stream models, each temporal observation contains 16 dynamic channels, consisting of ten Sentinel-2 bands and six SAR features. The pre- and post-event observations are concatenated along the channel dimension, while DEM and slope are appended only once because they represent static terrain variables. The resulting number of input channels is 34 channels. For dual-stream models, the pre- and post-event observations are processed separately. Each branch receives ten Sentinel-2 bands, six SAR features, DEM, and slope, resulting in 18 channels per branch.

FLOGA and S2-WCD are both based on bi-temporal Sentinel-2 multispectral imagery. For FLOGA, each temporal observation contains nine selected bands: B02, B03, B04, B05, B06, B07, B8A, B11, and B12. Single-stream models concatenate the two temporal observations to form an 18-channel input, whereas dual-stream models use 9 channels for each temporal branch. For S2-WCD, each temporal observation contains 12 Sentinel-2 spectral channels, resulting in 24 channels for the single-stream configuration and 12 channels per branch for the dual-stream configuration.

CAU-Flood contains heterogeneous cross-sensor bi-temporal observations. The pre-event image is derived from Sentinel-2 and contains four optical bands, B02, B03, B04, and B08, corresponding to blue, green, red, and near-infrared (NIR), respectively. The post-event image is acquired by Sentinel-1 SAR and contains a single VV-polarized channel. For single-stream models, the four pre-event optical channels are concatenated with the post-event VV channel, resulting in a five-channel input. For dual-stream models requiring identical input dimensions across temporal branches, the pre-event branch retains the four Sentinel-2 optical channels, whereas the post-event VV channel is replicated four times. Thus, both branches contain four input channels. This replication is performed solely for dimensional compatibility and does not introduce additional observational information.

FloodPlanet is a single-temporal semantic segmentation dataset based on PlanetScope multispectral imagery. The Red, Green, Blue, and NIR bands are directly used as input, resulting in a four-channel configuration without temporal pairing.

\subsubsection{Model Settings}
\label{subsubsec:optimization}

\begin{table*}[!t]
\centering
\caption{
Architecture and optimization settings for disaster monitoring models.
The datasets are grouped by hazard:
landslides (L4S: Landslide4Sense; LR: LANDREF),
wildfires (FG: FLOGA; S2: S2-WCD), and
floods (CF: CAU-Flood; FP: FloodPlanet).
All experiments use AdamW \cite{loshchilov2019decoupled}.
S denotes StepLR (step size 2000, $\gamma=0.8$),
P denotes iteration-wise warm-up polynomial decay (power 0.9),
and C denotes cosine annealing ($T_{\max}=100$).
The number following S/P/C is the number of training epochs.
}
\label{tab:disaster_mapping_model_settings}

\scriptsize
\setlength{\tabcolsep}{2.2pt}
\renewcommand{\arraystretch}{1.08}

\begin{tabularx}{\textwidth}{
@{}
p{1.55cm}
p{1.85cm}
Y
p{2.75cm}
p{2.35cm}
p{3.45cm}
@{}
}
\toprule
Family &
Model &
Architecture / Configuration (Depth) &
Learning rate &
Weight decay &
Schedule \\
\midrule

Gen. CNN &
U-Net &
4 encoder stages + bottleneck + 4 decoder stages;
dataset-specific input projection;
bi-temporal concatenation for wildfire. &
L4S/LR: $10^{-3}$;
FG/S2/CF/FP: $10^{-4}$ &
L4S/LR: $10^{-4}$;
CF: $5{\times}10^{-3}$;
FP: $10^{-2}$ &
L4S/LR: S--150;
FG/S2/FP: P--100;
CF: C--100 \\
\midrule

Gen. Trans. &
SegFormer &
MiT-B0--B5, four stages;
8/8/16/28/41/52 blocks for B0--B5;
dataset-specific patch embedding. &
L4S/LR:
B0/B3--B5 $10^{-3}$,
B1/B2 $5{\times}10^{-4}$;
others $10^{-4}$ &
L4S/LR: $10^{-4}$;
CF: $5{\times}10^{-3}$;
FP: $10^{-2}$ &
L4S/LR: S--150;
FG/S2/FP: P--100;
CF: C--100 \\
\midrule

\multirow{2}{*}{\shortstack[l]{Gen.\\Vision FM}}
&
SAM2 &
Hiera Tiny/Small/Base+/Large:
12/16/24/48 blocks;
adapted patch embedding;
\blue{feature pyramid network (FPN)} decoder (UPerNet-style on CF). &
L4S/LR: $5{\times}10^{-4}$;
FG/S2/CF: $10^{-4}$;
FP: $5{\times}10^{-5}$ &
L4S/LR: $10^{-4}$;
CF: $5{\times}10^{-3}$;
FP: $10^{-2}$ &
L4S/LR: S--150;
FG/S2/FP: P--100;
CF: C--100 \\

&
DINOv3 &
ViT-B/16 or ViT-L/16:
12/24 blocks; \blue{dense prediction Transformer (DPT)} decoder with taps
$[2,5,8,11]$/$[5,11,17,23]$. &
L4S/LR: $10^{-3}$;
FG/S2/CF: $10^{-4}$;
FP: $5{\times}10^{-5}$ &
L4S/LR/FP: $10^{-2}$;
CF: $5{\times}10^{-3}$ &
L4S/LR: S--150;
FG/S2/FP: P--100;
CF: C--100 \\
\midrule

\multirow{11}{*}{\shortstack[l]{Native\\EO FM}}
&
Prithvi-EO-2.0 &
300M encoder, 24 blocks;
adapted input projection;
256-channel decoder/head; &
L4S/LR/FP: $5{\times}10^{-5}$;
FG/S2: $10^{-4}$ &
L4S/LR: $10^{-4}$;
FP: $10^{-2}$ &
L4S/LR: S--150;
FG/S2/FP: P--100 \\

&
SatMAE &
ViT-Base, 12 blocks, patch 16;
adapted input projection;
DPT/task decoder. &
L4S/LR/FP: $5{\times}10^{-5}$;
FG/S2/CF: $10^{-4}$ &
L4S/LR: $10^{-4}$;
CF: $5{\times}10^{-3}$;
FP: $10^{-2}$ &
L4S/LR: S--150;
FG/S2/FP: P--100;
CF: C--100 \\

&
SpectralGPT &
ViT-Base, 12 blocks;
spectral bands represented as frames;
binary decoder. &
L4S/LR/FP: $5{\times}10^{-5}$;
FG/S2/CF: $10^{-4}$ &
L4S/LR: $5{\times}10^{-2}$;
CF: $5{\times}10^{-3}$;
FP: $10^{-2}$ &
L4S/LR: S--150;
FG/S2/FP: P--100;
CF: C--100 \\

&
DOFA+ &
ViT-Base, 12 blocks;
wavelength-aware patch embedding;
256-channel decoder/head;&
L4S/LR/FP: $5{\times}10^{-5}$;
FG/S2: $10^{-4}$ &
L4S/LR: $5{\times}10^{-2}$;
FP: $10^{-2}$ &
L4S/LR: S--150;
FG/S2/FP: P--100 \\

&
AnySat &
Base, 6 Transformer blocks;
patch 10, scale 1;
256-channel decoder;&
L4S/LR/FP: $5{\times}10^{-5}$;
FG/S2: $10^{-4}$ &
L4S/LR: $5{\times}10^{-2}$;
FP: $10^{-2}$ &
L4S/LR: S--150;
FG/S2/FP: P--100 \\

&
SkySense++ &
High-resolution encoder,
depth $[2,2,18,2]$ (24 blocks);
binary head;&
L4S/LR/FP: $5{\times}10^{-5}$;
FG/S2: $10^{-4}$ &
L4S/LR/FP: $10^{-2}$ &
L4S/LR: S--150;
FG/S2/FP: P--100 \\

&
TerraMind &
Base, 12 Transformer blocks;
taps $[2,5,8,11]$;
256-channel decoder/head;&
L4S/LR/FP: $5{\times}10^{-5}$;
FG/S2: $10^{-4}$ &
L4S/LR: $10^{-4}$;
FP: $10^{-2}$ &
L4S/LR: S--150;
FG/S2/FP: P--100 \\

&
Galileo &
Nano, 4 Transformer blocks;
patch 8; 256-channel decoder/head;
native-band mapping;&
L4S/LR/FP: $5{\times}10^{-5}$;
FG/S2: $10^{-4}$ &
L4S/LR: $10^{-4}$;
FP: $10^{-2}$ &
L4S/LR: S--150;
FG/S2/FP: P--100 \\

&
Clay &
Large, 24 Transformer blocks;
patch 8; 64-channel decoder;&
L4S/LR/FP: $5{\times}10^{-5}$;
FG/S2: $10^{-4}$ &
L4S/LR: $10^{-4}$;
FP: $10^{-2}$ &
L4S/LR: S--150;
FG/S2/FP: P--100 \\

&
OlmoEarth &
Nano, 4 Transformer blocks;
pyramid decoder (256, $[1,2,3,6]$);
native-band projection/early fusion;&
L4S: dec. $10^{-3}$,
enc. $5{\times}10^{-5}$;
LR/FG/FP: dec. $10^{-4}$,
enc. $10^{-5}$;
S2: dec. $5{\times}10^{-5}$,
enc. $5{\times}10^{-6}$ &
L4S: $10^{-4}$;
LR/FG/S2/FP: $10^{-2}$ &
L4S: S--150;
LR: P--150;
FG/S2/FP: P--100;
S2: +224 warm-up iters. \\

&
SatlasPretrain &
SwinV2-Tiny,
depth $[2,2,6,2]$ (12 blocks);
nine-band projection;&
L4S: $5{\times}10^{-5}$;
LR/FG/S2/FP:
dec. $10^{-4}$, enc. $10^{-5}$ &
L4S: $10^{-4}$;
LR/FG/S2/FP: $10^{-2}$ &
L4S: S--150;
LR: P--150;
FG/S2/FP: P--100 \\
\midrule

\multirow{5}{*}{\shortstack[l]{Bi-temporal\\CD}}
&
SiamCRNN &
Pseudo-Siamese ResNet-50
(50 layers; $[3,4,6,3]$);
FG/S2/CF only. &
LR/FG/S2/CF: $10^{-4}$ &
LR/FG/S2/CF: $5{\times}10^{-3}$ &
FG/S2: P--100;
CF: C--100 \\

&
DSIFN &
Pseudo-Siamese VGG-16
(13 conv. layers, 5 stages);
FG/S2/CF only. &
LR/FG/S2/CF: $10^{-4}$ &
LR/FG/S2/CF: $5{\times}10^{-3}$ &
FG/S2: P--100;
CF: C--100 \\

&
BIT-CD &
ResNet-50
(50 layers; $[3,4,6,3]$)
with bi-temporal Transformer;
FG/S2/CF only. &
LR/FG/S2/CF: $10^{-4}$ &
LR/FG/S2/CF: $5{\times}10^{-3}$ &
FG/S2: P--100;
CF: C--100 \\

&
ChangeMamba &
VSSM-Tiny,
depth $[2,2,9,2]$ (15 VSS blocks);
FG/S2/CF only. &
LR/FG/S2/CF: $10^{-4}$ &
LR/FG/S2/CF: $5{\times}10^{-3}$ &
FG/S2: P--100;
CF: C--100 \\

&
ChangeOS &
Shared ResNet-50
(50 layers; $[3,4,6,3]$);
FG/S2/CF only. &
LR/FG/S2/CF: $10^{-4}$ &
LR/FG/S2/CF: $5{\times}10^{-3}$ &
FG/S2: P--100;
CF: C--100 \\

\bottomrule
\end{tabularx}
\end{table*}

\textcolor{black}{All quantitative results reported for natural hazard monitoring were obtained through our own model training, fine-tuning, and evaluation experiments; no performance values were directly taken from prior publications. We adopted publicly released model implementations and pretrained checkpoints when applicable, preserving the original architectural components while introducing only necessary task-specific adaptations. Models without external pretraining were trained from random initialization, whereas pretrained foundation models were adapted to the corresponding downstream tasks. All applicable methods were evaluated using consistent dataset partitions, input information, target definitions, and evaluation metrics.} 
All experiments were conducted on an NVIDIA A6000 GPU using the PyTorch framework. We evaluate five families of disaster-mapping models: a general CNN, a general Transformer, general vision foundation models, EO foundation models, and dedicated bi-temporal change-detection models. 
\textcolor{black}{U-Net and SegFormer serve as non-foundation-model baselines, while SiamCRNN, DSIFN, BIT-CD, ChangeMamba, and ChangeOS are included as dedicated bi-temporal change detection models. All seven methods are trained from scratch with random initialization. In contrast, SAM2 and DINOv3 represent general-purpose vision foundation models, whereas the EO foundation-model group comprises Prithvi-EO-2.0, SatMAE, SpectralGPT, DOFA+, AnySat, SkySense++, TerraMind, Galileo, Clay, OlmoEarth, and SatlasPretrain. All foundation models are initialized from their publicly released pretrained checkpoints and subsequently fine-tuned end-to-end on the corresponding downstream monitoring tasks.}
The benchmark spans three hazard types: landslides using Landslide4Sense (L4S) and LANDREF (LR), wildfires using FLOGA (FG) and S2-WCD (S2), and floods using CAU-Flood (CF) and FloodPlanet (FP). The complete architectural and optimization settings are summarized in Table~\ref{tab:disaster_mapping_model_settings}.

Foundation models are initialized from released pretrained checkpoints and adapted to binary segmentation or change-detection tasks. We retain the original backbone whenever possible and modify only components required by the downstream input or output space. Depending on the architecture, these modifications include adapting the input projection or patch embedding, remapping spectral bands, introducing wavelength-aware embeddings, applying early fusion to pre- and post-event observations, and zero-initializing unavailable bands. Task-specific decoders or prediction heads are added when necessary. The dedicated bi-temporal models retain their original Siamese, pseudo-Siamese, Transformer, or state-space formulations.

All models are optimized with AdamW \cite{loshchilov2019decoupled}. Rather than imposing a single hyperparameter setting across architectures with different pretraining schemes and model scales, we retain model- and dataset-specific optimization configurations. Conventional segmentation models generally use larger learning rates, whereas pretrained EO foundation models are fine-tuned with smaller values, typically on the order of $10^{-5}-10^{-4}$. OlmoEarth and SatlasPretrain use separate encoder and decoder learning rates on several datasets, with a lower rate assigned to the pretrained encoder. The dedicated bi-temporal change-detection models use a learning rate of $10^{-4}$. This protocol preserves optimization settings appropriate to different model families while maintaining a consistent experimental framework across hazard types.

The learning-rate schedule is mainly dataset dependent. L4S and LR are typically trained for 150 epochs with StepLR using a step size of 2000 and a decay factor of 0.8. FG, S2, and FP are typically trained for 100 epochs with iteration-wise warm-up polynomial decay using a power of 0.9, whereas CF uses cosine annealing over 100 epochs. OlmoEarth and SatlasPretrain are the main exceptions: both use polynomial decay for 150 epochs on LR, while OlmoEarth additionally uses 224 warm-up iterations on S2. Weight decay is also adjusted by model and dataset. 

\begin{table*}[t]
\caption{\textcolor{black}{Documented pretraining-data provenance and potential spatial--temporal overlap with the six HazardX-Bench monitoring datasets. Potential overlap indicates shared sensors, geographic coverage, temporal coverage, or related source data.}}
\label{tab:m11-integrated-provenance-overlap}
\centering
\tiny
\setlength{\tabcolsep}{2.8pt}
\renewcommand{\arraystretch}{1.12}
\begin{tabularx}{\textwidth}{@{}p{1.75cm} p{3.55cm} p{2.35cm} p{2.65cm} X@{}}
\toprule
Model &
Reported pretraining data &
Geographic coverage &
Temporal coverage / metadata &
Potential overlap with HazardX-Bench monitoring datasets \\
\midrule

SAM2 &
SA-V, including approximately 51K videos and 643K spatio-temporal masklets, together with additional image/video data &
Diverse countries and environments &
Scene-level acquisition dates are not fully supplied in the available data-card summary &
No direct correspondence with the six benchmark datasets is established by the examined documentation. Geographic or event-level exposure remains unverified. \\

DINOv3 &
LVD-1689M for generic vision pretraining; SAT-493M for satellite-oriented pretraining &
Web-scale imagery and satellite imagery &
Acquisition dates and checkpoint-specific scene provenance are not fully documented &
Potential overlap with optical benchmark imagery cannot be excluded, but direct sensor-, scene-, and event-level correspondence with the six benchmarks is not established. \\

Prithvi-EO-2.0 &
NASA HLS V2; approximately 4.2M global samples from harmonized Landsat--Sentinel-2 time series &
Global, with broad ecological and land-cover diversity &
Multi-year coverage; exact checkpoint-specific scene inventory requires verification &
Potential Sentinel-2/HLS overlap with Landslide4Sense, FLOGA, S2-WCD, CAU-Flood, and FloodPlanet. Geographic or source-data overlap with LANDREF cannot be excluded. \\

SatMAE &
fMoW, fMoW-Sentinel, and fMoW-Temporal; multispectral and temporal Sentinel-2 data &
Multiple global regions &
Acquisition metadata may be recoverable from released datasets, but complete checkpoint-level matching is not established &
Potential Sentinel-2 scene or regional overlap with Landslide4Sense, FLOGA, S2-WCD, CAU-Flood, and FloodPlanet. Event-level overlap remains unverifiable. \\

SpectralGPT &
Large multi-source spectral remote-sensing corpus; approximately one million images, including Sentinel-2-related data &
Multiple regions; heterogeneous dataset composition &
Dataset-dependent temporal coverage; exact checkpoint-specific intervals are not fully consolidated publicly &
Potential overlap with Landslide4Sense, FLOGA, S2-WCD, CAU-Flood, and FloodPlanet through shared Sentinel-2 regions or source imagery. \\

DOFA+ &
Multi-source data including Sentinel-1, Sentinel-2, NAIP, Gaofen, and other wavelength-diverse EO data &
Global, including region-specific sources from the United States and China &
Exact temporal ranges and complete scene-level provenance are not fully documented &
Potential Sentinel-2 overlap with Landslide4Sense, FLOGA, S2-WCD, CAU-Flood, and FloodPlanet, and potential Sentinel-1 overlap with LANDREF and CAU-Flood. \\

AnySat &
GeoPlex, comprising five multimodal datasets and eleven sensor types &
Multiple regions, with substantial Northern Hemisphere coverage &
Dataset-dependent temporal coverage; checkpoint-level scene matching remains incomplete &
GeoPlex includes Sentinel-1/2 and land-cover data. Spatial or source-data overlap with Landslide4Sense, LANDREF, S2-WCD, CAU-Flood, and FloodPlanet cannot be excluded. \\

SkySense++ &
Large-scale multimodal optical, SAR, temporal, and semantic remote-sensing data; approximately 27M images &
Multiple regions and sensing conditions &
Pretraining-data lists are provided, but direct matching to all benchmark scenes is incomplete &
Potential optical/SAR, geographic, and event-period overlap with all six benchmark datasets. The disaster-management relevance of the pretraining corpus warrants particular caution. \\

TerraMind  &
TerraMesh; approximately 9M spatially and temporally aligned multimodal samples including Sentinel-1, Sentinel-2, DEM, and LULC &
Global &
Exact temporal range and checkpoint-specific scene inventory require further verification &
Potential Sentinel-1/2 and DEM overlap with Landslide4Sense, LANDREF, S2-WCD, CAU-Flood, and FloodPlanet. Related flood-mapping data chains also require inspection. \\

Galileo  &
Globally sampled multimodal EO data using optical, SAR, DEM, and other inputs &
Global &
Exact temporal range and complete checkpoint-specific sampling records are not fully documented &
Potential overlap with all six benchmark datasets through shared Sentinel-1/2, DEM, or geographic coverage. Exact scene-level correspondence is unverifiable. \\

Clay  &
Multi-sensor EO corpus; approximately 70M globally distributed chips from satellite, aerial, and drone sources, including Sentinel-1, Sentinel-2, Landsat, NAIP, and Planet &
Global &
Sensor-dependent temporal coverage; public sampling information is available, but complete checkpoint-level matching is not established &
Potential overlap with all six benchmark datasets, with particular relevance to FloodPlanet, FLOGA, and S2-WCD because of shared Planet/Sentinel-type imagery and event-related observations. \\

OlmoEarth &
Approximately 285,288 multimodal samples organized on documented spatial grids &
Global or globally distributed grid cells &
Records span approximately 2016--2024; some records represent 30-day composites rather than exact acquisitions &
Potential geographic overlap with FloodPlanet based on the public spatial grid. A candidate region was identified, but subsequent temporal inspection did not find overlap with the corresponding FloodPlanet acquisition time. \\

SatlasPretrain &
Sentinel-2, NAIP, and other sensor-specific resources &
Global or region-dependent, depending on the source dataset &
Dataset-dependent temporal coverage; complete checkpoint-specific provenance is not fully documented &
Potential optical overlap with Landslide4Sense, FLOGA, S2-WCD, CAU-Flood, and FloodPlanet. Exact geographic, temporal, and event-level overlap is not established. \\

\bottomrule
\end{tabularx}
\end{table*}

\subsubsection{\textcolor{black}{Pretraining Data Provenance and Contamination Assessment}}
\label{pretrainingdata}

\textcolor{black}{
Potential overlap between foundation model pretraining corpora and downstream benchmark datasets is an important consideration for the fairness and interpretation of pretrained-model evaluation. To investigate this issue, we conducted a documentation-based pretraining-data provenance audit for the 13 pretrained or generic pretrained models evaluated on the six HazardX-Bench monitoring datasets.
}
\textcolor{black}{
For each model, we reviewed the original publication, official repository, and available model cards to document the reported pretraining data sources, sensor modalities, geographic and temporal coverage, and availability of scene-level metadata. The findings are summarized in Table~\ref{tab:m11-integrated-provenance-overlap}. Notably, none of the six HazardX-Bench monitoring datasets is explicitly identified as a pretraining source in the examined model documentation.
}


\textcolor{black}{
To further investigate potential overlap, we compared benchmark test footprints and scene identifiers with publicly available pretraining sampling tiles, spatial grids, and metadata records, considering both pre-event and post-event observations for bi-temporal datasets. These checks were restricted to model--dataset pairs with sufficient public metadata, while cases lacking checkpoint-specific scene inventories remained unresolved.
}

\textcolor{black}{
The most informative results were obtained for Clay and OlmoEarth. For Clay, 16 of 47 FloodPlanet test footprints intersected a published Clay sampling tile, and 2 of 23 FLOGA test-image MGRS tiles matched the Clay sampling list. These results indicate candidate tile-level geographic overlap, but do not establish that the exact benchmark images were used during checkpoint pretraining. For OlmoEarth, one geographic candidate was identified for FloodPlanet. A subsequent scan of 3,380,450 available records retrieved 12 temporal intervals for the candidate region, but none overlapped the acquisition time of the corresponding FloodPlanet test sample. Thus, no temporal overlap was identified within the examined OlmoEarth records, although complete checkpoint-level independence cannot be established.
}

\blue{
These analyses provide a partial assessment of potential pretraining–benchmark contamination. However, the lack of complete checkpoint-specific training inventories for most models precludes definitive verification of their independence from benchmark scenes or events. Model comparisons should therefore be interpreted in light of this uncertainty. Future benchmark releases should incorporate comprehensive pretraining manifests, explicit scene- and event-level exclusion protocols, and verified geographic and temporal separation between pretraining and evaluation data.
}



\subsubsection{\textcolor{black}{Bootstrap Uncertainty on Small Test Sets}}
\label{sec:bootstrap_uncertainty}

\textcolor{black}{To quantify uncertainty associated with limited test-set sizes, we perform a nonparametric bootstrap on S2-WCD, FloodPlanet, and LANDREF, using 8, 47, and 44 original test samples, respectively. For each fixed model checkpoint, we conduct $B=10{,}000$ bootstrap replicates with a fixed random seed of 2026. Each replicate samples $N$ original test samples with replacement, where $N$ is the corresponding test-set size. We sum the confusion matrices of the sampled observations and recompute mIoU, foreground CSI, and foreground F1 from the aggregated pixel counts. When an original sample is partitioned into inference patches, the patch-level confusion matrices are first aggregated at the original-sample level. Thus, neither individual pixels nor inference patches are treated as independent bootstrap units.}

\textcolor{black}{For a metric $\theta$, the point estimate is computed on the complete original test set. The corresponding nominal 95\% percentile bootstrap confidence interval is defined by the 2.5th and 97.5th percentiles of the bootstrap estimates $\{\theta^{(b)}\}_{b=1}^{B}$. We additionally estimate the bootstrap variance as,}
\begin{equation}
\textcolor{black}{
\widehat{\mathrm{Var}}_{\mathrm{boot}}(\theta)
=
\frac{1}{B-1}
\sum_{b=1}^{B}
\left(
\theta^{(b)}-\bar{\theta}_{\mathrm{boot}}
\right)^2,
}
\end{equation}
\textcolor{black}{where
$\bar{\theta}_{\mathrm{boot}}
=B^{-1}\sum_{b=1}^{B}\theta^{(b)}$.}

\begin{figure*}
    \centering
    \includegraphics[width=\linewidth]{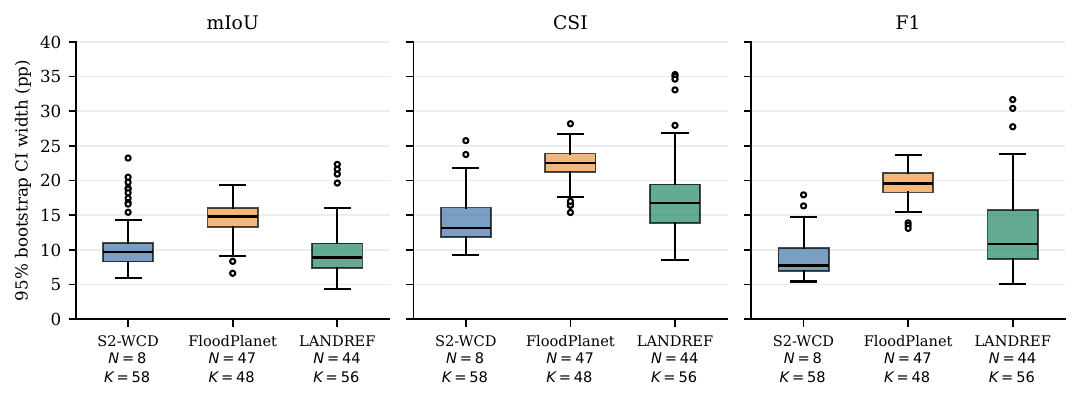}
    \caption{\textcolor{black}{Distributions of 95\% bootstrap confidence interval widths for mIoU, CSI, and F1 across fitted checkpoints on S2-WCD, FloodPlanet, and LANDREF. Each interval is estimated using 10,000 bootstrap replicates at the original-test-sample level. Boxes indicate the interquartile range, horizontal lines denote medians, whiskers extend to the most extreme observations within 1.5 interquartile ranges, and circles indicate observations beyond the whiskers. Widths are expressed in percentage points. $N$ denotes the number of original test samples, and $K$ denotes the number of evaluated checkpoints, with training seeds represented separately.}}
    \label{fig:bootstrap_ci_widths}
\end{figure*}

\textcolor{black}{Table~\ref{tab:bootstrap_uncertainty} and Fig.~\ref{fig:bootstrap_ci_widths} summarize test-set sampling uncertainty across the evaluated checkpoints. Table~\ref{tab:bootstrap_uncertainty} reports the median and interquartile range of the 95\% confidence interval widths, together with the median bootstrap variance, while Fig.~\ref{fig:bootstrap_ci_widths} visualizes the distributions of interval widths. For mIoU, CSI, and F1, respectively, the median interval widths are 9.70, 13.15, and 7.76 percentage points on S2-WCD; 14.79, 22.50, and 19.54 on FloodPlanet; and 8.93, 16.75, and 10.87 on LANDREF. These results reveal substantial sampling uncertainty and motivate treating these small test sets as diagnostic evidence rather than as a basis for definitive model rankings. The intervals are conditional on each fitted checkpoint and do not quantify training-seed variability or uncertainty from unobserved events. Original-sample resampling also does not account for potential dependence between samples from the same event or geographic area. In particular, increasing the number of bootstrap replicates does not increase the number of independent test observations; the nominal 95\% intervals should therefore be interpreted cautiously, especially for S2-WCD.}
\textcolor{black}{Accordingly, these small test sets should be regarded as diagnostic evidence rather than as a basis for definitive model rankings.}

\begin{table*}[t]
\centering
\caption{\textcolor{black}{Bootstrap uncertainty on small test sets. $N$ is the number of original test samples and $K$ the number of fitted checkpoints. Confidence interval (CI) widths are in percentage points; Q1 and Q3 denote the 25th and 75th percentiles across checkpoints. Variances use the original $[0,1]$ metric scale. These are descriptive summaries across checkpoints, not confidence intervals for an average model or statistical comparisons between models.}}
\label{tab:bootstrap_uncertainty}
\small
\begin{tabular}{lrrlrrr}
\toprule
Dataset & $N$ & $K$ & Metric & Median CI width (pp) & Q1--Q3 (pp) & Median variance ($\times10^{-3}$) \\
\midrule
S2-WCD & 8 & 58 & mIoU & 9.70 & 8.32--10.95 & 0.634 \\
 &  &  & CSI & 13.15 & 11.82--16.10 & 1.162 \\
 &  &  & F1 & 7.76 & 7.00--10.24 & 0.403 \\
\midrule
FloodPlanet & 47 & 48 & mIoU & 14.79 & 13.28--16.01 & 1.428 \\
 &  &  & CSI & 22.50 & 21.26--23.89 & 3.286 \\
 &  &  & F1 & 19.54 & 18.30--21.10 & 2.474 \\
\midrule
LANDREF & 44 & 56 & mIoU & 8.93 & 7.36--10.94 & 0.527 \\
 &  &  & CSI & 16.75 & 13.92--19.44 & 1.854 \\
 &  &  & F1 & 10.87 & 8.66--15.74 & 0.791 \\
\bottomrule
\end{tabular}
\end{table*}

\subsection{Natural Hazard Forecasting}
\subsubsection{\blue{Dataset Selection Criteria and Rationale}}
\label{subsubsec:forecast_selection}

\textcolor{black}{We adopt a two-stage dataset selection framework for natural hazard forecasting.}

\textcolor{black}{\textit{Dataset-level eligibility.}
Candidate datasets are screened according to six criteria:
(C1) forecasting task relevance, requiring temporally ordered, spatially explicit targets for predicting future hazard states from initial conditions, historical observations, or external forcings;
(C2) public accessibility, requiring documented access to input data, forecast targets, and associated metadata;
(C3) licensing and usage compatibility, requiring usage terms that permit academic benchmarking and publication of evaluation results;
(C4) spatiotemporal sample sufficiency, requiring at least
three distinct hazard events or simulation scenarios,
sufficient temporal coverage for forecasting,
and clearly defined validation and test partitions;
(C5) input modality suitability, requiring both static spatial attributes and dynamic process information, represented by initial states, temporal observations, or external forcings;
and (C6) experimental reproducibility, requiring documented target variables, temporal alignment, forecast lead times, preprocessing procedures, and dataset splits.}

\textcolor{black}{\textit{Benchmark-level complementarity.}
Eligible datasets are further assessed across seven dimensions:
(i) representation of distinct spatiotemporal natural hazard processes;
(ii) diversity of forecasting tasks and prediction strategies;
(iii) variation in hazard magnitude, such as different
flow-depth ranges for floods and landslides;
(iv) coverage of short- and long-term forecast horizons;
(v) diversity of spatial and temporal resolutions;
(vi) diversity of predicted physical variables, such as flow depth and velocity;
and (vii) generalization across different events, geographic regions, and terrain configurations.
These dimensions are considered collectively to ensure complementary forecasting scenarios rather than requiring each dataset to cover every aspect.}

\textcolor{black}{Following these criteria, HazardX-Bench includes four forecasting datasets covering landslides, wildfires, and floods.
LandslideCast~\cite{chen2024fno_landslide} supports direct multi-horizon prediction of landslide flow depth and velocity from simulated runout trajectories.
WildfireSpreadTS~\cite{Gerard2023WildfireSpreadTS} enables next-day active-fire prediction using multi-day satellite-derived observations and environmental variables.
FloodCastBench~\cite{xu2025floodcastbench} supports long-horizon autoregressive flood-depth forecasting across regional flood events and spatial resolutions, whereas FloodSimBench~\cite{li2026floodsimbench} extends this evaluation to metre-scale urban inundation forecasting and cross-city generalization.
Together, these datasets cover distinct hazard dynamics, target variables, input modalities, forecast horizons, spatial resolutions, and generalization settings.
They provide complementary testbeds for evaluating task-specific models, neural operators, spatiotemporal Transformers, PDE foundation models, and Earth observation foundation models under heterogeneous forecasting conditions.
Table~\ref{tab:forecasting_selection} summarizes the selection rationale and complementary role of each dataset.}

\begin{table*}[!t]
\centering
\caption{\textcolor{black}{Selection Rationale and Complementary Roles of the Four Forecasting Datasets in HazardX-Bench}}
\label{tab:forecasting_selection}
\renewcommand{\arraystretch}{1.15}
\setlength{\tabcolsep}{4pt}
\footnotesize
\begin{tabularx}{\textwidth}{
@{}
>{\raggedright\arraybackslash}p{3.0cm}
>{\raggedright\arraybackslash}p{1.30cm}
>{\raggedright\arraybackslash}p{2.85cm}
>{\raggedright\arraybackslash}X
@{}
}
\hline
Dataset &
Hazard &
Task &
Selection Rationale and Complementary Role \\
\hline

LandslideCast &
Landslide &
Spatiotemporal landslide forecasting &
Uses simulated landslide runout trajectories to directly
predict flow depth and velocity at multiple future time
steps from initial conditions. This setting evaluates
short-horizon prediction of rapidly evolving post-failure
dynamics, forecasting of multiple physical variables
across varying magnitudes, and generalization to
unseen simulation scenarios. \\
\hline

WildfireSpreadTS &
Wildfire &
Next-day wildfire spread forecasting &
Uses five days of satellite-derived observations and
environmental variables to predict the next-day
active-fire distribution. This setting evaluates
short-horizon spatiotemporal forecasting from multimodal
observations, the integration of evolving environmental
forcings and static landscape attributes, and
generalization to wildfire events in held-out years. \\
\hline

FloodCastBench &
Flood &
Autoregressive flood-depth forecasting &
Uses a single water-depth state, rainfall forcing,
and terrain elevation for autoregressive flood
forecasting across regional events and spatial
resolutions. This setting evaluates long-horizon
forecasting stability under limited temporal context,
prediction across different inundation-depth ranges
and spatial resolutions, and zero-shot geographic
generalization. \\
\hline

FloodSimBench &
Flood &
Autoregressive urban flood-depth forecasting &
Uses five preceding water-depth states, rainfall
forcings, and high-resolution terrain to predict
urban flood evolution autoregressively. This setting
evaluates the use of richer temporal context,
long-horizon forecasting across varying inundation
depths, and generalization to unseen urban
topographies. \\
\hline
\end{tabularx}

\end{table*}

\subsubsection{Dataset Splits}
For natural hazard forecasting, the four datasets cover distinct temporal settings: LandslideCast uses direct multi-horizon prediction; WildfireSpreadTS uses next-day forecasting; and FloodSimBench and FloodCastBench use long-horizon autoregressive forecasting. \blue{Table~\ref{tab:forecasting_dataset_config} summarizes the dataset splits, input modalities, input dimensions, and spatial and temporal resolutions of the four forecasting datasets used in HazardX-Bench.}

\begin{table*}[!t]
\centering
\caption{\textcolor{black}{Dataset splits and input configurations for different disaster forecasting scenarios.}}
\label{tab:forecasting_dataset_config}
\renewcommand{\arraystretch}{1.22}
\setlength{\tabcolsep}{3pt}
\footnotesize

\begin{tabularx}{\textwidth}{
@{}
>{\raggedright\arraybackslash}p{2.12cm}
*{3}{>{\centering\arraybackslash}p{1.07cm}}
>{\raggedright\arraybackslash}X
>{\centering\arraybackslash}p{2.42cm}
>{\centering\arraybackslash}p{2.18cm}
>{\centering\arraybackslash}p{1.43cm}
@{}
}
\hline
Dataset &
Train &
Val. &
Test &
Input Modality &
\makecell[c]{Input Size\\[-1pt]
$(T\times C\times H\times W)$} &
\makecell[c]{Spatial\\Resolution} &
\makecell[c]{Temporal\\Interval} \\
\hline

FloodCastBench &
90,118 &
36,162 &
36,162 &
Current water depth, rainfall, and DEM &
\makecell[c]{$1\times3\times$\\$128\times128$} &
$30/60/480\,\mathrm{m}$ &
5\,min \\
\hline

FloodSimBench &
8,174 &
7,504 &
6,432 &
Six rainfall fields, DEM, and five preceding
water-depth fields &
\makecell[c]{$1\times12\times$\\$1024\times1024$} &
1\,m &
5\,min \\
\hline

LandslideCast &
80,000 &
8,000 &
8,000 &
Basal friction parameter, terrain elevation,
and initial flow depth &
\makecell[c]{$9\times3\times$\\$200\times200$} &
12.5\,m &
10\,s \\
\hline

WildfireSpreadTS &
3,948 &
3,287 &
3,337 &
Multispectral observations, vegetation,
meteorology, topography, drought, land cover,
and active-fire history &
\makecell[c]{$5\times40\times$\\$128\times128$} &
375\,m &
24\,h \\
\hline
\end{tabularx}

\vspace{1mm}
\begin{minipage}{0.98\textwidth}
\footnotesize
\raggedright
\textit{Note:}
Train, Val., and Test report the numbers of
\emph{single-step-equivalent samples}.
$T$, $C$, $H$, and $W$ denote temporal positions,
input feature channels, height, and width, respectively;
model-specific coordinate augmentation and spatial
padding are excluded.
\end{minipage}
\end{table*}

For LandslideCast, the 12,000 independent scenarios are split consecutively into 10,000/1,000/1,000 training, validation and test scenarios. Each scenario contains the friction angle $\phi$, terrain elevation $z$, flow depth $h$, and velocity $u$ at $t=0s,10s,\ldots,80s$. 
 Only $\phi$, $z$ and the initial depth $h_0$ are used as inputs; future $h/u$ states are used exclusively as supervision.

For WildfireSpreadTS, we follow the official year-wise fold~\cite{Gerard2023WildfireSpreadTS}, using 2018--2019, 2020 and 2021 for training, validation and testing, respectively. A valid sample comprises six consecutive days from the same wildfire event, with the first five days forming the input and the sixth-day active-fire mask defining the target.

FloodCastBench uses the predefined scene-trajectory split, combining flood simulations from Australia (60\,m), Pakistan (480\,m), and the UK (30\,m) for model development. To accommodate their different spatial extents, all scenes are processed using a unified $128\times128$ input size. During training, each scene is partitioned into non-overlapping $128\times128$ tiles, with one tile selected per scene in each epoch and retained consistently across all temporal transitions to preserve the integrity of the trajectory. Tile selection follows a deterministic without-replacement cycle, ensuring that all candidate spatial regions from every training scene are progressively exposed to the model over successive epochs. Validation and testing also operate on $128\times128$ windows, but predictions from overlapping windows are stitched to reconstruct the full spatial field before being recursively fed back for autoregressive forecasting. Mozambique (480\,m) is withheld entirely from model development and used exclusively to evaluate zero-shot geographic generalization.

Following the official FloodSimBench configuration~\cite{li2026floodsimbench}, we adopt a city-level split to evaluate generalization to unseen urban topographies. The training set comprises HOU, DAL, OKC, NYC, ATL, and ORL, the validation set includes AUS and MIA, and LA and SF are reserved for testing, with no city overlap across the three splits. Each rainfall simulation contains 72 water-depth states and yields 67 forecast transitions. During training, one rainfall scenario is sampled from each training domain, and a deterministic $1024\times1024$ crop is applied consistently across its full temporal sequence. Validation and testing are initialized from the first five observed water-depth states and evaluated using a 67-step autoregressive rollout.

\subsubsection{Input Modalities and Channel Configuration}

All models within each dataset receive the same physical information, while spatial and temporal coordinates are represented according to the native design of each architecture.

For LandslideCast, the inputs comprise terrain elevation $z$, friction angle $\phi$, and initial flow depth $h_0$. Terrain elevation is normalized per scenario, $h_0$ is uniformly scaled, and $\phi$ is retained in its original scale. U-Net, FNO and ConvLSTM use 3D formulations with explicit normalized spatial and temporal coordinates, while DPOT augments the physical inputs with its native spatiotemporal grid. EarthFormer, PDE-T, Poseidon, GPhyT and Prithvi-EO-2.0 instead use native positional encodings or temporal conditioning. All nine models directly predict $h$ and $u$ at eight future times from $t=10$ to $80$\,s in the original physical scale.

For WildfireSpreadTS, each input sample comprises five consecutive days of 23 variables spanning multispectral observations, vegetation indices, meteorological and forecast forcings, topography, drought conditions, land cover, and active-fire observations. Continuous variables are standardized using statistics estimated exclusively from the training years, directional variables are mapped to their sine representation, and remaining missing values are set to zero. The land-cover channel is expanded into 17 one-hot channels, and a binary active-fire indicator is appended, yielding 40 channels per day. The resulting five-day sequence is used to predict the active-fire distribution on the following day.

For FloodCastBench, the inputs comprise current water depth $h_t$, rainfall $r_t$, and static terrain elevation $z$. Water depth and rainfall are standardized using statistics derived from the Australia, Pakistan, and UK training scenes, while the DEM is centred by region and scaled using a common factor estimated from the training regions. All models predict the next water-depth field $h_{t+5\,\mathrm{min}}$. During evaluation, predictions are constrained to be non-negative and recursively fed back as the water-depth input, while the corresponding rainfall forcing and static terrain elevation are provided at each step, yielding a 287-step autoregressive rollout.

For FloodSimBench, all models use a common 12-channel physical input consisting of six rainfall states, one DEM field and five preceding water-depth states,
to predict the next water-depth field. Water depth and rainfall are standardized using the mean and standard deviation estimated from the training set. To account for differences in absolute elevation between cities, each DEM is centred using the mean elevation of its terrain domain and scaled by a common factor estimated exclusively from the training domains. Invalid or NoData pixels are masked throughout training and evaluation. During validation and testing, predicted water depth is transformed back to physical units, constrained to be non-negative, with depths below 1 mm set to zero, and then recursively inserted into the historical context for the subsequent forecast step. This procedure produces a 67-step autoregressive rollout without teacher forcing.

\subsubsection{Model Settings}

\begin{table*}[!t]
\centering
\caption{
Architecture and optimization settings for the forecasting models.
}
\label{tab:forecast_model_settings}

\scriptsize
\setlength{\tabcolsep}{3.0pt}
\renewcommand{\arraystretch}{1.12}

\resizebox{\textwidth}{!}{
\begin{tabular}{
    l
    p{11.5cm}
    l
    l
    c
    p{4.8cm}
}
\toprule
Model &
Architecture / Configuration &
Optimizer &
Learning rate &
Weight decay &
Schedule \\
\midrule

U-Net &
Four-level encoder--decoder with skip connections and channel widths 32/64/128/256.
LandslideCast uses a 3D formulation, whereas the other tasks use the corresponding 2D architecture. &
Adam &
$1\times10^{-4}$ &
$1\times10^{-4}$ &
Cosine annealing \\

FNO &
Four Fourier operator blocks.
LandslideCast uses a 3D FNO over space and time; the other tasks use a 2D FNO with width 20 and $12\times12$ spatial Fourier modes. &
Adam &
$1\times10^{-4}$ &
$1\times10^{-4}$ &
Cosine annealing \\

ConvLSTM &
Four recurrent convolutional layers with hidden width 128 and $5\times5$ kernels; hidden and cell states are initialized independently for each sample. &
Adam &
$1\times10^{-4}$ &
0 &
OneCycle, 30\% warm-up + cosine decay \\

EarthFormer &
CuboidTransformer with base dimension 128, encoder/decoder depths $[1,1]$, four attention heads, eight global vectors, and axial spatiotemporal attention. &
AdamW &
$3\times10^{-4}$ &
0 &
Linear warm-up + cosine decay \\

U-TAE &
Temporal attention encoder--decoder for WildfireSpreadTS with grouped temporal attention and explicit day-of-year information. &
Adam &
$1\times10^{-4}$ &
$1\times10^{-4}$ &
Cosine annealing \\

PDE-Transformer &
PDE-Transformer with patch size 4, hidden dimension 96, four attention heads, hierarchical depths $[2,5,8,5,2]$, and separate-channel physical-variable representation. &
AdamW &
$4\times10^{-5}$ &
0 &
Constant \\

DPOT-S &
AFNO-based architecture with patch size 8, embedding dimension 1024, eight blocks, and 32 Fourier modes; input projections and prediction heads are adapted to the downstream variables. &
Adam &
$3\times10^{-5}$ &
0 &
OneCycle, 20\% warm-up + cosine decay \\

Poseidon-T &
ScOT architecture with patch size 4, four hierarchical stages, windowed attention, and temporal conditioning; task-specific input and recovery layers are adapted to the target variables. &
AdamW &
$5\times10^{-5}$ &
$1\times10^{-6}$ &
Cosine annealing \\

GPhyT-S &
GPT-S with hidden dimension 192, 12 Transformer blocks, three attention heads, and patch size $(1,16,16)$.
Euler integration is used. &
AdamW &
$1\times10^{-4}$ &
$1\times10^{-4}$ &
Linear warm-up + cosine decay \\

VideoMAEv2 &
ViT-B video encoder for WildfireSpreadTS with tubelet size 2, spatial patch size 16, and a task-specific next-day prediction head. &
AdamW &
$1\times10^{-4}$ &
$1\times10^{-2}$ &
5-epoch warm-up + cosine decay \\

Prithvi-EO-2.0 &
24-layer ViT with embedding dimension 1024, 16 attention heads, and patch size $(1,16,16)$; the input projection and output recovery head are adapted to each downstream task. &
AdamW &
$5\times10^{-5}$ &
0.05 &
Cosine annealing \\

\bottomrule
\end{tabular}
}
\end{table*}

\begin{table*}[htp!]
\caption{\textcolor{black}{Reported pretraining data provenance and potential overlap with the four HazardX-Bench forecasting datasets.}}
\label{tab:m11-forecasting-provenance-overlap}
\centering
\tiny
\setlength{\tabcolsep}{2.8pt}
\renewcommand{\arraystretch}{1.12}
\begin{tabularx}{\textwidth}{@{}p{1.75cm} p{3.55cm} p{2.35cm} p{2.65cm} X@{}}
\toprule
Model &
Reported pretraining data &
Geographic coverage / simulation domain &
Temporal coverage / metadata &
Potential overlap with HazardX-Bench forecasting datasets \\
\midrule

PDE-Transformer &
Sixteen APEBench PDE datasets spanning diffusion, Burgers, reaction--diffusion, and Navier--Stokes dynamics. &
Idealized two-dimensional domains without geographic references. &
Simulation-relative time; 600 trajectories of 30 steps per dataset before data splitting. &
None of the four forecasting datasets is listed among the pretraining sources. Shared PDE dynamics do not establish reuse of benchmark trajectories. \\

DPOT &
Twelve PDE datasets from FNO, PDEBench, PDEArena, and CFDBench, covering fluid dynamics, diffusion--reaction, and shallow-water simulations. &
Synthetic physical and engineering domains without geographic sampling. &
Simulation-relative time with dataset-specific temporal discretization. &
None of the four forecasting datasets is explicitly identified in the reported pretraining sources. Trajectory-level overlap remains unverified. \\

Poseidon &
Six fluid-dynamics datasets (NS-Sines, NS-Gauss, CE-RP, CE-CRP, CE-KH, and CE-Gauss), comprising incompressible Navier--Stokes and compressible Euler simulations. &
Idealized two-dimensional fluid domains on $128\times128$ grids. &
Simulation-relative time; initial conditions and trajectory configurations are documented. &
The reported pretraining datasets differ from the four forecasting benchmarks. No trajectory reuse is documented, although sample-level independence remains unverified. \\

GPhyT &
Seven fluid and thermal simulation datasets (three from The Well and four custom datasets), comprising approximately 2.4M snapshots (1.8 TB). &
Fluid, thermal, obstacle-flow, and porous-media simulation domains without geographic references. &
Simulation-relative time with dataset-specific sampling intervals and trajectory lengths. &
None of the four forecasting datasets is identified in the reported pretraining corpus. \\

VideoMAEv2 &
ViT-B initialization trained on Kinetics-710; the official model zoo also provides ViT-B weights distilled from a giant teacher pretrained on UnlabeledHybrid. &
Natural-video datasets without georeferenced sampling. &
Video-frame timestamps; pretraining provenance depends on the specific checkpoint. &
No WildfireSpreadTS observations or labels are identified in the reported video datasets. Additional pretraining exposure requires checkpoint-specific verification. \\

Prithvi-EO-2.0 &
Approximately 4.2M global time-series samples of six-band NASA HLS imagery, used for masked-autoencoder pretraining. &
Global HLS coverage, potentially including regions represented in the forecasting benchmarks. &
2014--2023; four observations per sequence. Event-level overlap remains unverified. &
Geographic or temporal overlap with WildfireSpreadTS observations is possible. No reuse of benchmark targets or simulated trajectories is documented. \\

\bottomrule
\end{tabularx}
\end{table*}
\textcolor{black}{
All quantitative results for natural hazard forecasting
were obtained from our own training, fine-tuning, and
evaluation experiments, with no performance values
taken directly from prior publications.
We used publicly available model implementations and
pretrained checkpoints where applicable, retaining
the original architectures with only necessary
task-specific adaptations. Within each dataset, all applicable models were evaluated
using consistent data splits, input information,
prediction targets, and evaluation metrics.}

We compare task-specific neural networks, neural operators, spatiotemporal Transformers, PDE  foundation models, and observation-based foundation models. U-Net, FNO, ConvLSTM, EarthFormer, and U-TAE are trained from scratch. PDE-Transformer, DPOT-S, Poseidon-T, GPhyT-S, VideoMAEv2, and Prithvi-EO-2.0 are initialized from released pretrained checkpoints and then fine-tuned end-to-end. For instance, VideoMAEv2 is initialized from Kinetics-710-pretrained ViT-B weights and fully fine-tuned on WildfireSpreadTS.
Where the pretrained input or output dimensionality is incompatible with the downstream task, only the corresponding input projections or prediction heads are replaced or adapted.

To ensure a comparable training budget, all experiments use an effective batch size of 8 and are trained for 100 epochs. The detailed architecture and optimization settings are summarized in Table~\ref{tab:forecast_model_settings}. Rather than imposing a single optimizer on architectures with substantially different training characteristics, we adopt a fixed architecture-specific optimization protocol based on simple hyperparameter tuning and compatibility with the corresponding official implementations. For each model, the optimizer, learning rate, weight decay, and learning-rate schedule are kept fixed across all applicable datasets, without dataset-specific hyperparameter tuning.
This design provides a consistent comparison across hazards while preserving optimization settings appropriate to each architecture.

Following the loss formulations adopted in the corresponding official implementations, we use dataset-specific objectives. LandslideCast uses a weighted relative-error objective in which the loss terms for flow depth and velocity, $\mathcal{L}_h$ and $\mathcal{L}_u$, are combined with a weight ratio of $7{:}1$ and evaluated jointly over all eight forecast times~\cite{chen2024fno_landslide}. WildfireSpreadTS uses a binary Dice loss for the active-fire class~\cite{Gerard2023WildfireSpreadTS}. FloodSimBench uses masked mean squared error in normalized water-depth space~\cite{li2026floodsimbench}.  FloodCastBench uses a masked Huber loss with a physical transition threshold of 1\,m to improve training stability by reducing the influence of large residuals associated with locally extreme water depths~\cite{xu2025floodcastbench,giladi2021physics}. For both flood datasets, models are trained on one-step transitions but evaluated using full autoregressive rollouts, thereby assessing long-horizon stability.
\subsubsection{\blue{Pretraining Data Provenance and Contamination Assessment}}
\textcolor{black}{
We assessed the pretraining data provenance of the six forecasting models based on their original publications, official repositories, and available model cards. As summarized in Table~\ref{tab:m11-forecasting-provenance-overlap}, PDE-Transformer, DPOT, Poseidon, and GPhyT were pretrained on numerical simulation datasets, VideoMAEv2 on natural-video datasets, and Prithvi-EO-2.0 on globally sampled HLS imagery. For simulation-based models, similarities in governing equations do not constitute evidence of benchmark trajectory reuse. Similarly, potential geographic or temporal overlap in Prithvi-EO-2.0 pretraining data does not establish exposure to benchmark forecast targets. None of the four HazardX-Bench forecasting datasets is explicitly identified as a pretraining source in the reviewed documentation.
}

\bibliographystyle{IEEEbib}
\bibliography{refs}
\end{document}